\documentclass[twoside]{article}
\usepackage[letterpaper, left=3.5cm, right=3.5cm, top=4cm, bottom=2.5cm]{geometry}
\usepackage{graphicx}
\usepackage{amsmath,amssymb,amsthm}
\usepackage{authblk}
\usepackage[utf8]{inputenc}
\usepackage{microtype}
\usepackage{mathrsfs} 
\usepackage{enumitem}
\usepackage{calc}
\usepackage{esint}
\usepackage{fancyhdr}
\usepackage{xcolor}
\usepackage[labelfont = bf]{caption}
\usepackage{doi}
\usepackage{subfigure}
\usepackage[numbers]{natbib}
\usepackage{float}
\usepackage{stmaryrd}
\usepackage{mathtools}
\usepackage{booktabs}
\usepackage{colortbl}
\usepackage{tabulary}
\usepackage{diagbox}
\usepackage{caption} 

\DeclareMathAlphabet{\mathbbold}{U}{bbold}{m}{n}
\newcommand{\mathbbone}{\mathbbold{1}}

\usepackage{physics} 
\usepackage{tikz}
\usetikzlibrary{positioning,arrows.meta}
\usepackage{mathdots}
\usepackage{yhmath}
\usepackage{cancel}
\usepackage{color}
\usepackage{siunitx}
\usepackage{array}
\usepackage{multirow}
\usepackage{amssymb}
\usepackage{gensymb}
\usepackage{tabularx}
\usepackage{extarrows}
\usepackage{booktabs}
\usetikzlibrary{fadings}
\usetikzlibrary{patterns}
\usetikzlibrary{shadows.blur}
\usetikzlibrary{shapes}
\usepackage{pgfplots}
\pgfplotsset{compat=1.18}
\usepackage{orcidlink}
\usepackage{amsmath,amssymb,graphicx,tikz}
\usetikzlibrary{calc,intersections}

\newtheorem{theorem}{Theorem}[section]
\numberwithin{equation}{section}
\newtheorem{proposition}[theorem]{Proposition}

\newtheorem{corollary}[theorem]{Corollary}
\newtheorem{remark}[theorem]{Remark}
\newtheorem{lemma}[theorem]{Lemma}

\usepackage{titlesec}
\titleformat{\section}{\normalfont\scshape\centering}{\thesection.}{0.5em}{}
\titleformat*{\subsection}{\itshape}
\titleformat*{\subsubsection}{\itshape}

\providecommand{\keywords}[1]
{
	{\small\emph{Keywords:} #1}
}

\providecommand{\MSC}[1]
{
	{\small\emph{AMS MSC (2020):~~} #1}
}

\definecolor{denim}{rgb}{0.08, 0.38, 0.74}
\definecolor{byzantium}{rgb}{0.44, 0.16, 0.39} 
\definecolor{shamrockgreen}{rgb}{0.0, 0.62, 0.38} 
\definecolor{pgArmijo}{HTML}{1461BD}
\definecolor{pgCP}{HTML}{008F60}

\usepackage{hyperref}
\hypersetup{
	colorlinks=true,
	linkcolor=denim,
	citecolor = shamrockgreen,
	filecolor=magenta, 
	urlcolor=byzantium,
} 

\providecommand{\jumptmp}[2]{#1\llbracket{#2}#1\rrbracket}
\providecommand{\jump}[1]{\jumptmp{}{#1}}

\begin{document}
	\setlength{\abovedisplayskip}{5.5pt}
	\setlength{\belowdisplayskip}{5.5pt}
	\setlength{\abovedisplayshortskip}{5.5pt}
	\setlength{\belowdisplayshortskip}{5.5pt}

	\title{\vspace{-15mm}Duality-Based Neural Warm Starts for TV-Minimization%
    \thanks{Both authors acknowledge funding awarded by the Deutsche
Forschungsgemeinschaft (DFG, German Research Foundation) -- project
number~581203342 (DFG--NSFC project LenhTVHM). AK also
acknowledges support through the MATH+ project DOC-TWIN (AA-Tech-4),
funded by the DFG under Germany's Excellence Strategy -- EXC-2046/2
-- project number~390685689.}}
    \author[1]{Alex Kaltenbach\,\orcidlink{0000-0001-6478-7963}%
    \thanks{Email: \texttt{\href{mailto:kaltenbach@math.tu-berlin.de}{kaltenbach@math.tu-berlin.de}}}}
	\author[2]{Tatjana Schreiber\,\orcidlink{0009-0000-3779-8149}%
    \thanks{Email: \texttt{\href{mailto:tatjana.schreiber@mathematik.uni-freiburg.de}{tatjana.schreiber@mathematik.uni-freiburg.de}}}}
	\date{\today\vspace{-5mm}}
    \affil[1]{\small{Institute of Mathematics, Technical University of Berlin, Stra\ss e des 17.\ Juni 136, 10623 Berlin, GERMANY}}
	\affil[2]{\small{Department of Applied Mathematics, University of Freiburg, Hermann--Herder-Str.\ 10,  79104  Freiburg, GERMANY}\vspace{-2mm}}
	\maketitle

	\pagestyle{fancy}
	\fancyhf{}
	\fancyheadoffset{0cm}
	\addtolength{\headheight}{-0.25cm}
	\renewcommand{\headrulewidth}{0pt} 
	\renewcommand{\footrulewidth}{0pt}
	\fancyhead[CO]{\textsc{Duality-Based Neural Warm Starts for TV-Minimization}}
	\fancyhead[CE]{\textsc{A. Kaltenbach and T. Schreiber}}
	\fancyhead[R]{\thepage}
	\fancyfoot[R]{}
	
	\begin{abstract} 
        In this paper, we construct primal-dual neural warm starts for the
        nonsmooth total variation (TV) minimization problem. An edge-based  primal-dual graph neural network predicts admissible primal-dual pairs
        in the Crouzeix--Raviart/Raviart--Thomas finite element spaces,
        where a feasibility map preserves normal continuity of the dual flux
        while ensuring that its element-wise averages have norm at most one. Using discrete~strong~duality, we show that the unregularized discrete
        primal-dual gap equals the sum of the primal~and~dual~energy~\mbox{errors},
        both pointwise and in expectation. We train the edge-based primal-dual graph neural network without reference solutions by minimizing the empirical~mean~of~the~\mbox{normalized}~gaps.
        
        For the Huber-regularized problem, we bound the squared $L^2$-norm of
        the initial~residual~of a $\operatorname{prox}$-based semi-smooth Newton (SSN) method by the unregularized primal-dual gap and the Huber parameter, with a mesh-independent constant for~fixed~proximity~\mbox{parameters}. A
        two-triangle counterexample gives admissible primal-dual warm starts with arbitrarily
        small primal-dual gap and SSN residual for which the first~SSN~\mbox{update}~\mbox{direction}~does~not~\mbox{exist}.
        
        In our experiments, the learned primal-dual warm starts
        accelerate the Armijo-SSN method primarily by shortening
        its globalization phase. With network inference~time~\mbox{included},
        median paired speedups over a constant initialization range
        from $2.19$ to $3.78$ on instances for which both
        initializations yield convergence.
        For the Chambolle--Pock method, however, the same warm starts
        increase the median iteration count at all three tested
        resolutions.
	\end{abstract}
	

    \MSC{Primary: 49M29; Secondary: 65K10, 68T07, 49M15, 65N30, 68U10}
	
	\section{Introduction}\thispagestyle{empty}\enlargethispage{15mm}
    
    \hspace{5mm}Total variation (TV) regularization is used in variational
image processing to suppress noise while preserving edges. A prominent
example is the Rudin--Osher--Fatemi (ROF) image denoising problem
(\textit{cf.}~\cite{RudinOsherFatemi1992}), which for a given \emph{noisy image} $g\in L^2(\Omega)$, where $\Omega\subseteq\mathbb{R}^d$, $d\in\mathbb{N}$, is a bounded Lipschitz domain,
and a given \emph{fidelity parameter} $\alpha>0$, seeks a \emph{denoised image} $u\in BV(\Omega)\cap L^2(\Omega)$ minimizing the primal energy functional $I\colon  BV(\Omega)\cap L^2(\Omega)\to \mathbb{R}$, for every $v\in BV(\Omega)\cap L^2(\Omega)$ defined by
\begin{align}\label{intro:primal}
    I(v)\coloneqq \lvert\mathrm{D}v\rvert(\Omega)
    +\tfrac{\alpha}{2}\lVert v-g\rVert_{\Omega}^2 \,.
\end{align} 
Iterative schemes for this problem include, \textit{e.g.}, 
first-order methods
(\textit{cf.}~\cite{Chambolle2004,ChambollePock2011}), the semi-smooth
Newton \hspace{-0.1mm}(SSN) \hspace{-0.1mm}method~\hspace{-0.1mm}(\textit{cf.}~\hspace{-0.1mm}\cite{QiSun1993}) \hspace{-0.1mm}applied \hspace{-0.1mm}to \hspace{-0.1mm}the \hspace{-0.1mm}optimality \hspace{-0.1mm}condition \hspace{-0.1mm}of
\hspace{-0.1mm}the~\hspace{-0.1mm}\mbox{Huber-regularized}~\hspace{-0.1mm}\mbox{primal} problem
(\textit{cf.}~\cite{BartelsKaltenbach2026a}), and $\operatorname{prox}$-based
semi-smooth Newton methods~for~\mbox{TV-minimization}~(\textit{cf.}~\mbox{\cite{BartelsKaltenbach2026a,BartelsKaltenbach2026b}}).

In the present paper, we investigate whether learned warm starts can reduce the number of
iterations and the total computational time.

Neural networks have been used to approximate solution operators
(\textit{cf.}~\cite{kovachki2021}) and to initialize iterative solvers
(\textit{cf.}~\cite{SambharyaEtAl2024,Eshaghi2026}).
Let $\mathcal{P}$ denote the parameter space of discrete problem
instances. A \emph{(neural) warm-start operator} $\Phi_\theta\coloneqq(\xi\mapsto v_\theta(\xi))\colon \mathcal{P}\to \mathbb{X}$, where $(\mathbb{X},\|\cdot\|_{\mathbb{X}})$ is the (normed) solution vector space 
and $\theta\in\Theta$ a trainable parameter, assigns to each
$\xi\in\mathcal{P}$ an initial~guess~$v_\theta(\xi)\in \mathbb{X}$, called a \emph{(neural) warm start}.

Given a probability space $(\mathcal{P},\mathcal{A},\mathbb{P})$, a common training objective is the expected loss $\mathcal{L}\colon \Theta\to [0,+\infty]$, defined by 
$\mathcal{L}(\theta)\coloneqq\mathbb{E}_{\xi\sim\mathbb{P}}[\ell_\theta(\xi)]$ for all $\theta\in \Theta$, where
common choices for the $\mathcal{A}$-measurable point\-wise loss
$\ell_\theta\colon\mathcal{P}\to[0,+\infty)$, \textit{e.g.}, include the following:
\begin{itemize}[noitemsep,topsep=2pt,leftmargin=!,labelwidth=\widthof{(iii)},font=\itshape]
    \item[(i)] \emph{Regression loss.} Given a reference solution
    $u_{\mathtt{ref}}(\xi)\hspace{-0.15em}\in\hspace{-0.15em} \mathbb{X}$, let 
     ${\ell_\theta(\xi)\hspace{-0.15em}\coloneqq\hspace{-0.125em}\|v_\theta(\xi)\hspace{-0.15em}-\hspace{-0.15em}u_{\mathtt{ref}}(\xi)\|_\mathbb{X}^2}$~(\textit{cf.}~\cite{li2021});
    \item[(ii)] \emph{Residual loss.} Given a residual operator
    $R_\xi\colon \mathbb{X}\to \mathbb{Y}$ associated with the governing~\mbox{equation}, where $(\mathbb{Y},\|\cdot\|_{\mathbb{Y}})$ is the (normed) residual vector space, let  $\ell_\theta(\xi)\coloneqq\| R_\xi(v_\theta(\xi))\|_\mathbb{Y}^2$
    (\textit{cf.}~\cite{WangWangPerdikaris2021});
    \item[(iii)] \emph{Loss after $K\hspace{-0.15em}\in \hspace{-0.15em}\mathbb{N}$ solver iterations.} Given a fixed-point operator $S_\xi\colon \hspace{-0.15em}\mathbb{M}\hspace{-0.15em}\subseteq\hspace{-0.15em} \mathbb{X}\hspace{-0.15em}\to\hspace{-0.15em} \mathbb{M}$~and~${v_\theta(\xi)\hspace{-0.15em}\in\hspace{-0.15em} \mathbb{M}}$, setting $v^{(K)}\coloneqq  (S_\xi\circ\smash[t]{\overset{\scriptscriptstyle K\text{ times}}{\ldots}}\circ S_\xi)(v_\theta(\xi))\in \mathbb{M}$,  
    let  
    $\ell_\theta(\xi)\coloneqq \| v^{(K)}-u_{\mathtt{ref}}(\xi)\|_\mathbb{X}^2$, where $u_{\mathtt{ref}}(\xi)\in \mathbb{M}$ is a reference solution,
    or 
    $\ell_\theta(\xi)\coloneqq\| S_\xi(v^{(K)})-v^{(K)}\|_\mathbb{X}^2$
    (\textit{cf.}~\cite{SambharyaEtAl2024}).
\end{itemize}
In addition, regression and residual losses have been combined to learn
warm starts~(\textit{cf}.~\cite{AghiliEtAl2025}). 

Other training objectives include the primal energy in the \textsf{Deep Ritz}
method~(\textit{cf}.~\cite{EYu2018},~see~also \cite{KaltenbachZeinhofer2026} for parametric problems),
a weighted sum of energy and data terms in variational
\textsf{DeepONets} (\textit{cf}.~\cite{GoswamiEtAl2022}), functional \textit{a posteriori}
error bounds for learning elliptic solution operators~(\textit{cf}.~\cite{FanaskovEtAl2024}),
and the primal-dual gap used in independent, concurrent work~\cite{Chen2026} to learn warm~starts~with~\textsf{GraphPDHG}, a graph neural network based on
the primal-dual~hybrid~gradient~method.

In the Crouzeix--Raviart/Raviart--Thomas discretization
of the ROF problem for $d=2$ (\textit{cf}.\ \cite{ChambollePock2020,Bartels2021,BartelsKaltenbach2022,BartelsKaltenbach2024}), both the primal
and dual finite element spaces have edge-based degrees~of~freedom.
Therefore, we realize the primal-dual neural warm-start operator by
an edge-based graph neural network (\textit{cf}.\ \cite{battaglia2018}) with one vertex per mesh edge, where
two vertices exchange messages if their edges \hspace{-0.1mm}belong \hspace{-0.1mm}to \hspace{-0.1mm}a \hspace{-0.1mm}common
\hspace{-0.1mm}triangle \hspace{-0.1mm}(\textit{cf}.\ \hspace{-0.1mm}\cite{GilmerSchoenholz2017,pfaff2021,brandstetter2023}
\hspace{-0.1mm}for~\hspace{-0.1mm}\mbox{message-passing}~\hspace{-0.1mm}\mbox{approaches}).~\hspace{-0.1mm}\mbox{Given}~\hspace{-0.1mm}the~\hspace{-0.1mm}\mbox{noisy}  image, the fidelity
parameter, and the triangulation, the edge-based graph neural network predicts a primal finite element function and, by means of a
feasibility map, an admissible dual flux.

For each discrete problem instance $\xi\in \mathcal{P}$, let $(v_\theta(\xi),y_\theta(\xi))\coloneqq \Phi_\theta(\xi)\in U_h\times Z_{h,0}$ denote the predicted admissible pair, where $U_h$ denotes the Crouzeix--Raviart finite element space (\textit{cf}.\ \cite{Crouzeix1973}) and $Z_{h,0}$ the Raviart--Thomas finite element space (\textit{cf}.\ \cite{raviart1977}) with vanishing normal~trace~on~$\partial\Omega$, and let $I_h(\cdot;\xi)$ and $D_h(\cdot;\xi)$ denote the corresponding
unregularized discrete primal and dual energy functionals, respectively. Then, we employ as the pointwise loss the
discrete~\mbox{primal-dual}~gap\linebreak $\ell_\theta(\xi)\hspace{-0.15em}\coloneqq \hspace{-0.15em}I_h(v_\theta(\xi);\xi)-D_h(y_\theta(\xi);\xi)$, \hspace{-0.15mm}so \hspace{-0.15mm}that, \hspace{-0.15mm}due \hspace{-0.15mm}to \hspace{-0.15mm}discrete~\hspace{-0.15mm}strong~\hspace{-0.15mm}duality~\hspace{-0.15mm}$I_h(u_h(\xi);\xi)\hspace{-0.15em}=\hspace{-0.15em}D_h(z_h(\xi);\xi)$, where $u_h(\xi)\in U_h$ is a primal and $z_h(\xi)\in Z_{h,0}$ a dual solution, taking the expectation over $\xi\sim\mathbb{P}$, for every trainable parameter $\theta\in \Theta$, we find that\vspace{-0.5mm}
\begin{align*}
    \mathcal{L}_{\mathrm{gap}}(\theta)
    \coloneqq \mathbb{E}_{\xi\sim \mathbb{P}}\bigl[\ell_\theta(\xi)\bigr]
    = 
        \underbrace{\mathbb{E}_{\xi\sim \mathbb{P}}\bigl[I_h(v_\theta(\xi);\xi)-I_h(u_h(\xi);\xi)\bigr] }_{\fcolorbox{black}{gray!20}{\text{\scriptsize expected primal energy error}}}
        +\underbrace{\mathbb{E}_{\xi\sim \mathbb{P}}\bigl[D_h(z_h(\xi);\xi)-D_h(y_\theta(\xi);\xi)\bigr] }_{\fcolorbox{black}{gray!20}{\text{\scriptsize expected dual energy error}}} \,.\\[-6.5mm]\notag
\end{align*} 
For each prediction, the discrete primal-dual gap yields the
exact sum of the two energy errors without the reference solution
in~\textit{(i)} or a stability estimate relating the residual
in~\textit{(ii)}~to~the~error.

Our choice of loss is further motivated by the following estimate.
For the Huber-regularized discrete TV-minimization problem
($\varepsilon>0$), we prove that, for every discrete problem instance $\xi\in \mathcal{P}$ and trainable parameter $\theta\in \Theta$, the initial residual of the
$\operatorname{prox}$-based~SSN~method~in~\mbox{\cite{BartelsKaltenbach2026a,BartelsKaltenbach2026b}}~satisfies\vspace{-0.5mm}
\begin{align*}
    \smash{\|\mathtt{F}_h^\varepsilon(\Phi_\theta(\xi))\|_{\Omega}^2
    \leq C_{\mathtt{SSN}}
    \bigl(\ell_\theta(\xi)+\tfrac{\varepsilon}{2}\lvert\Omega\rvert\bigr)\,,}\\[-6mm]\notag
\end{align*}
where $C_{\mathtt{SSN}}>0$ is mesh-independent for fixed proximity parameters.\enlargethispage{6mm}

\textit{The paper is organized as follows.} Section~\ref{sec:problem_formulation} presents the
continuous and discrete TV-minimiza\-tion problems and their primal-dual gap identities.
Section~\ref{sec:learning_warm_starts} introduces the primal-dual gap loss~for learning primal-dual warm starts and
Section~\ref{sec:edge_gnn} the edge-based primal-dual neural warm-start
operator. Section~\ref{sec:gap_newton_residual} relates the primal-dual gap loss to the SSN residual and gives
the two-triangle counterexample. Section~\ref{sec:numerical-experiments} presents the numerical experiments,
and Section~\ref{sec:conclusion} summarizes the main findings.
Appendix~\ref{app:newton_regularity} provides a regularity criterion~for~the~Newton~derivative.\newpage

\section{Problem formulation}\label{sec:problem_formulation}

    \subsection{TV-minimization problem}\label{subsec:tv-min}

    \hspace{5mm}In this subsection, we consider the \emph{Rudin--Osher--Fatemi (ROF)
    image~denoising problem} (\textit{cf}.~\cite{RudinOsherFatemi1992}),
    which we also refer to as the \emph{TV-minimization problem}.
    It consists in minimizing an energy functional composed of a total
    variation (TV) regularization term and a quadratic $L^2$-data fidelity
    term. While the former penalizes oscillations without precluding
jump discontinuities representing sharp edges, the latter
controls the deviation of the denoised~image~from~the~noisy~\mbox{image}.

    \subsubsection{Primal and dual formulations}

    \hspace{5mm}Let $\Omega\subseteq\mathbb{R}^d$, $d\in\mathbb{N}$, be a bounded
    Lipschitz domain. For scalar- and vector-valued functions, we denote the
    $L^2$-inner product over $\Omega$ and the induced norm by
    $(\cdot,\cdot)_\Omega$ and $\|\cdot\|_\Omega$, respectively. 

    Then, for a given \emph{noisy image} $g\in L^2(\Omega)$ and a
    \emph{fidelity parameter} $\alpha>0$, the TV-minimization problem (with homogeneous Neumann boundary conditions) characterizes the \emph{denoised image} $u\in BV(\Omega)\cap L^2(\Omega)$ as the minimizer of the primal
    energy functional $I\colon BV(\Omega)\cap L^2(\Omega)\to\mathbb{R}$, for every $v\in BV(\Omega)\cap L^2(\Omega)$ defined by 
    \begin{align}\label{eq:rof_primal}
        I(v)\coloneqq \vert\mathrm{D}v\vert(\Omega)
        +\tfrac{\alpha}{2}\|v-g\|_\Omega^2\,.
    \end{align}
   Here, the functional $\vert\mathrm{D}(\cdot)\vert(\Omega)\colon
    L^1_{\textup{loc}}(\Omega)\to[0,+\infty]$, for every
    $v\in L^1_{\textup{loc}}(\Omega)$ defined by
    \begin{align}\label{def:total_variation}
    \vert\mathrm{D}v\vert(\Omega)\coloneqq
    \sup_{y\in (C^\infty_{\mathrm{c}}(\Omega))^d\,:\,
                    \|y\|_{\infty,\Omega}\leq 1}
    \big\{-(v,\operatorname{div}y)_{\Omega}\big\}\,,
    \end{align}
    denotes the \emph{total variation   functional} and
    $BV(\Omega)\coloneqq\{v\in L^1(\Omega)\mid
    \vert\mathrm{D}v\vert(\Omega)<+\infty\}$ the \emph{space of functions
    of bounded variation}. By \cite[Thms.~10.5 \& 10.6]{Bartels2015},
    the primal energy functional~\eqref{eq:rof_primal} admits a unique
    minimizer $u\in BV(\Omega)\cap L^2(\Omega)$, hereafter referred to as the \emph{primal solution}.

    A key observation in the derivation of the dual problem
    (\textit{cf.}~\cite[Sec.~2]{HintermuellerKunisch2004} for the
    anisotropic~case) is that, if $v\in BV(\Omega)\cap L^2(\Omega)$,
    the supremum in \eqref{def:total_variation}
    remains unchanged if $(C^\infty_{\mathrm{c}}(\Omega))^d$~is~\mbox{replaced}~by 
    \begin{align*}
    W^2_0(\operatorname{div};\Omega)\coloneqq
    \big\{y\in (L^2(\Omega))^d\mid
    \operatorname{div}y\in L^2(\Omega),\ y\cdot n=0
    \text{ on }\partial\Omega\big\}\,,
\end{align*}
    where $n$ denotes the outward unit normal to $\partial\Omega$ and
    the boundary condition is understood in the sense \hspace{-0.1mm}of \hspace{-0.1mm}normal \hspace{-0.1mm}traces.
    \hspace{-0.1mm}This \hspace{-0.1mm}is \hspace{-0.1mm}a \hspace{-0.1mm}direct \hspace{-0.1mm}consequence \hspace{-0.1mm}of \hspace{-0.1mm}the \hspace{-0.1mm}density \hspace{-0.1mm}result~\hspace{-0.1mm}\mbox{established}~\hspace{-0.1mm}in~\hspace{-0.1mm}\mbox{\cite[\hspace{-0.1mm}Thm.~\hspace{-0.1mm}1]{HintermuellerRautenberg2015}}.

    Based on this representation of the total variation functional,
    a (Fenchel) dual problem (in the sense of
    \cite[Rem.~4.2, pp.~60--61]{ET99}) to the minimization
    of~\eqref{eq:rof_primal} is given by the maximization of the dual
    energy functional $D\colon  W^2_0(\operatorname{div};\Omega)
    \to\mathbb{R}\cup\{-\infty\}$, for every
    $y\in W^2_0(\operatorname{div};\Omega)$ defined by
    \begin{align}\label{eq:rof_dual}
     D(y)\coloneqq -I_{K_1(0)}^\Omega(y)
    -\tfrac{1}{2\alpha}\|\operatorname{div}y+\alpha g\|_\Omega^2
    +\tfrac{\alpha}{2}\|g\|_\Omega^2\,.
    \end{align}
    Here, the indicator functional $\smash{I_{K_1(0)}^\Omega}\colon (L^1(\Omega))^d
    \to\mathbb{R}\cup\{+\infty\}$, for every
    $\widehat{y}\in (L^1(\Omega))^d$, is~defined~by
    \begin{align*}
    I_{K_1(0)}^\Omega(\widehat{y})\coloneqq
    \begin{cases}
        0 & \text{if }\vert\widehat{y}\vert\leq 1
        \text{ a.e.\ in }\Omega\,,\\
        +\infty & \text{else}\,.
    \end{cases}
    \end{align*} 
    In what follows, we call a vector field $y\in W^2_0(\operatorname{div};\Omega)$
    an \emph{admissible (dual) flux} if $\vert y\vert\leq 1$~a.e.~in~$\Omega$.
    By \cite[Prop.~10.3]{Bartels2015}, the dual energy functional
    \eqref{eq:rof_dual} admits a (not necessarily unique) maximizer
    $z\in W^2_0(\operatorname{div};\Omega)$, hereafter referred to as
    a \emph{dual solution}, and the primal and dual solutions satisfy the
    \emph{strong duality relation}\vspace{-0.5mm}
    \begin{align}\label{eq:rof_strong_duality}
        I(u)=D(z)\,.
    \end{align}
    The latter is equivalent to the
    \emph{convex optimality relations}
    (\textit{cf.}~\cite[Prop.~10.4]{Bartels2015})
    \begin{subequations}\label{eq:rof_optimality}
    \begin{align}
        \vert\mathrm{D}u\vert(\Omega)
        &=-(u,\operatorname{div}z)_\Omega\,,
        \label{eq:rof_optimality.1}\\
        \operatorname{div}z
        &=\alpha(u-g)\quad\text{a.e.\ in }\Omega\,.
        \label{eq:rof_optimality.2}
    \end{align}
    \end{subequations}

    \subsubsection{Primal-dual gap identity}

\hspace{5mm}In this subsection, we recall the primal-dual gap
identity (\textit{cf}.\ \cite[Thm.~4.1(i)]{BartelsKaltenbach2024}),
which allows us to evaluate the sum of the primal and dual
energy errors without knowledge~of~the~exact~primal and dual solutions.

For every $v\in BV(\Omega)\cap L^2(\Omega)$ and 
$y\in W^2_0(\operatorname{div};\Omega)$, from the optimality~of~$u\in BV(\Omega)\cap L^2(\Omega)$ and $z\in W^2_0(\operatorname{div};\Omega)$
and the strong duality relation \eqref{eq:rof_strong_duality}, it follows that
\begin{align*}
    D(y)\leq D(z)=I(u)\leq I(v)\,.
\end{align*}
In particular, the \emph{primal-dual gap estimator} $\eta_{\textup{gap}}^2\colon (BV(\Omega)\cap L^2(\Omega))\times W^2_0(\operatorname{div};\Omega)\to [0,+\infty]$, for every $v\in BV(\Omega)\cap L^2(\Omega)$ and 
$y\in W^2_0(\operatorname{div};\Omega)$ defined by
\begin{align}\label{def:eta_gap}
    \eta_{\textup{gap}}^2(v,y)\coloneqq I(v)-D(y)\,,
\end{align}
is non-negative and vanishes if and only if $v=u$ and $y$ is a
dual solution.

More precisely, the primal-dual gap estimator \eqref{def:eta_gap} admits a decomposition
into two non-nega\-tive contributions corresponding to the convex
optimality relations~\eqref{eq:rof_optimality.1}
and~\eqref{eq:rof_optimality.2},~\mbox{respectively}.

    \begin{lemma}[Representation of the primal-dual gap estimator]\label{lem:rof_gap_representation}
        For every $v\in BV(\Omega)\cap L^2(\Omega)$ and admissible flux $y\in W^2_0(\textup{div};\Omega)$, we have that
        \begin{align*}
            \eta_{\textup{gap}}^2(v,y)= \vert \mathrm{D}v\vert (\Omega)+(v,\operatorname{div}y)_{\Omega}+\tfrac{1}{2\alpha}\|\operatorname{div}y-\alpha (v-g)\|_{\Omega}^2\,.
        \end{align*}
    \end{lemma}

    \begin{proof}
        See \cite[Thm.\ 4.1(ii)]{BartelsKaltenbach2024}.
    \end{proof}

    By virtue of the strong duality relation \eqref{eq:rof_strong_duality}, the
primal-dual gap estimator \eqref{def:eta_gap} coincides with the sum of two natural
error measures, namely the \emph{primal energy error} $\rho_I^2\colon BV(\Omega)\cap L^2(\Omega)\to [0,+\infty]$ and the
\emph{dual energy error} $\rho_{-D}^2\colon W^2_0(\textup{div};\Omega)\to [0,+\infty]$, for every $v\in BV(\Omega)\cap L^2(\Omega)$
and $y\in W^2_0(\textup{div};\Omega)$ defined by
\begin{subequations}\label{eq:rof_energy_errors}
    \begin{align}
        \rho_I^2(v)&\coloneqq I(v)-I(u)\,,
        \label{eq:rof_energy_errors.1}\\
        \rho_{-D}^2(y)&\coloneqq D(z)-D(y)\,,
        \label{eq:rof_energy_errors.2}
    \end{align}
\end{subequations}
respectively. Note that \eqref{eq:rof_energy_errors.1}
and~\eqref{eq:rof_energy_errors.2} can equivalently be interpreted
as \emph{generalized Bregman distances} induced by $I$ and $-D$
with respect to the subgradients $0\in\partial I(u)$ and
$0\in\partial(-D)(z)$, respectively (\textit{cf.}~\cite{BurgerOsher2004}).

The following representations of the primal and dual energy errors \eqref{eq:rof_energy_errors.1}--\eqref{eq:rof_energy_errors.2}
reveal that they control the $L^2$-errors in the primal solution
and in the divergence of the dual solution, respectively.\enlargethispage{1mm}
    
        \begin{lemma}[Representations \hspace{-0.1mm}of \hspace{-0.1mm}the \hspace{-0.1mm}primal \hspace{-0.1mm}and \hspace{-0.1mm}dual \hspace{-0.1mm}energy \hspace{-0.1mm}errors]
\label{lem:convexity_measures_representations}
    \hspace{-0.1mm}The \hspace{-0.1mm}following~\hspace{-0.1mm}\mbox{statements}~\hspace{-0.1mm}hold:\vspace{-4mm}
    \begin{subequations}\label{lem:convexity_measures_representations.0}
        \begin{itemize}[noitemsep,topsep=2pt,leftmargin=!,
                       labelwidth=\widthof{(ii)}]
            \item[(i)] \hypertarget{lem:convexity_measures_representations.i}{}
            For every $v\in BV(\Omega)\cap L^2(\Omega)$, we have that
            \begin{align}
                \rho_I^2(v)
                =\vert\mathrm{D}v\vert(\Omega)
                +(v,\operatorname{div}z)_\Omega
                +\tfrac{\alpha}{2}\|v-u\|_\Omega^2\,;
                \label{lem:convexity_measures_representations.0.1}
            \end{align}
            \item[(ii)] \hypertarget{lem:convexity_measures_representations.ii}{}
            For every admissible flux $y\in W^2_0(\textup{div};\Omega)$, we have that
            \begin{align}
                \rho_{-D}^2(y)
                =\vert\mathrm{D}u\vert(\Omega)
                +(u,\operatorname{div}y)_\Omega
                +\tfrac{1}{2\alpha}
                \|\operatorname{div}(y-z)\|_\Omega^2\,.
                \label{lem:convexity_measures_representations.0.2}
            \end{align}
        \end{itemize}
    \end{subequations}
\end{lemma}
 
\begin{proof}
    \textit{ad~(\hyperlink{lem:convexity_measures_representations.i}{i}).}
    For every $v\in BV(\Omega)\cap L^2(\Omega)$, using the strong
    duality relation \eqref{eq:rof_strong_duality}, Lemma~\ref{lem:rof_gap_representation}
    (applied to $(v,z)$), and the convex optimality
    relation~\eqref{eq:rof_optimality.2}, we find that
    \begin{align*}
        \rho_I^2(v)
        &=I(v)-I(u)=I(v)-D(z)=\eta_{\textup{gap}}^2(v,z)\\
        &=\vert\mathrm{D}v\vert(\Omega)
        +(v,\operatorname{div}z)_\Omega
        +\tfrac{1}{2\alpha}
        \|\operatorname{div}z-\alpha(v-g)\|_\Omega^2\\
        &=\vert\mathrm{D}v\vert(\Omega)
        +(v,\operatorname{div}z)_\Omega
        +\tfrac{1}{2\alpha}
        \|\alpha(u-g)-\alpha(v-g)\|_\Omega^2\,,
    \end{align*}
    which is the claimed representation
    \eqref{lem:convexity_measures_representations.0.1}.

    \textit{ad~(\hyperlink{lem:convexity_measures_representations.ii}{ii}).}
    For every admissible flux $y\in W^2_0(\textup{div};\Omega)$, using the strong
    duality relation \eqref{eq:rof_strong_duality}, Lemma~\ref{lem:rof_gap_representation}
    (applied to $(u,y)$), and the convex optimality
    relation~\eqref{eq:rof_optimality.2},~we~find~that
    \begin{align*}
        \rho_{-D}^2(y)
        &=D(z)-D(y)=I(u)-D(y)=\eta_{\textup{gap}}^2(u,y)\\
        &=\vert\mathrm{D}u\vert(\Omega)
        +(u,\operatorname{div}y)_\Omega
        +\tfrac{1}{2\alpha}
        \|\operatorname{div}y-\alpha(u-g)\|_\Omega^2\\
        &=\vert\mathrm{D}u\vert(\Omega)
        +(u,\operatorname{div}y)_\Omega
        +\tfrac{1}{2\alpha}
        \|\operatorname{div}(y-z)\|_\Omega^2\,,
    \end{align*}
    which is the claimed representation
    \eqref{lem:convexity_measures_representations.0.2}.
\end{proof}

     The discrete analogue of the following identity gives the sum of the
primal and dual energy errors for a predicted primal-dual warm start without
requiring a reference primal-dual solution.

    \begin{theorem}[Primal-dual gap identity]\label{thm:primal-dual_gap_identity}
    For every $v\in BV(\Omega)\cap L^2(\Omega)$ and $y\in W^2_0(\textup{div};\Omega)$, we have that
    \begin{align}\label{thm:primal-dual_gap_identity.1}
        \rho_I^2(v)+\rho_{-D}^2(y)
        =\eta_{\textup{gap}}^2(v,y)\,.
    \end{align}
\end{theorem}

    \begin{proof}
    In view of the strong duality relation \eqref{eq:rof_strong_duality}, the assertion
    follows upon adding~\eqref{eq:rof_energy_errors.1}
    and~\eqref{eq:rof_energy_errors.2}.
\end{proof}

In particular, for every $v\in BV(\Omega)\cap L^2(\Omega)$ and  admissible flux $y\in W^2_0(\textup{div};\Omega)$,~Lemma~\ref{lem:convexity_measures_representations}
and Theorem~\ref{thm:primal-dual_gap_identity} yield the
\emph{a posteriori error estimate}
(\textit{cf.}~\cite[Rem.~3.3(iv) \& Thm.~4.1(i)]{BartelsKaltenbach2024})
\begin{align}\label{eq:rof_a_posteriori}
    \tfrac{\alpha}{2}\|v-u\|_\Omega^2
    +\tfrac{1}{2\alpha}\|\operatorname{div}(y-z)\|_\Omega^2
    \leq\eta_{\textup{gap}}^2(v,y)\,.
\end{align}

\subsection{The discrete problem}\vspace{-0.5mm}\label{subsec:discrete_tv-min}

\hspace{5mm}In this subsection, we introduce a finite element discretization
of the TV-minimization~problem (\textit{cf}.\ Subsection~\ref{subsec:tv-min}) based on the Crouzeix--Raviart
and the lowest-order Raviart--Thomas elements and derive a
discrete counterpart of the primal-dual gap
identity~\eqref{thm:primal-dual_gap_identity.1}.\vspace{-1.5mm}

\subsubsection{Finite element spaces and operators}\vspace{-0.5mm}

\hspace{5mm}In what follows, we assume that $\Omega$
is polyhedral. Let $\mathcal{T}_h$ be a conforming, shape-regular triangulation of
$\Omega$ with maximum mesh size $h\coloneqq\max_{T\in\mathcal{T}_h}\{h_T\coloneqq\operatorname{diam}(T)\}$,
edge set $\mathcal{E}_h$, and interior edge set $\mathcal{E}_h^{\textup{int}}$.\footnote{In view of our focus on the case $d=2$, we refer to
the $(d-1)$-dimensional faces of the simplices in $\mathcal{T}_h$
as \emph{edges} throughout.} For every $M\in\mathcal{T}_h\cup\mathcal{E}_h$, we denote by
$(\cdot,\cdot)_M$ the inner product in $L^2(M)$. For $k\in\{0,1\}$, we denote by $\mathcal{L}^k(\mathcal{T}_h)$
the space of element-wise polynomials~of~total~degree~at~most~$k$~on~$\mathcal{T}_h$.~Then,\linebreak the \emph{(local) $L^2$-projection}
$\Pi_h\colon L^2(\Omega)\to\mathcal{L}^0(\mathcal{T}_h)$, for every $v\in L^2(\Omega)$,~is~defined~by
\begin{align*}
    (\Pi_h v)|_T\coloneqq\tfrac{1}{\vert T\vert}(v,1)_T\quad\text{ for all }T\in \mathcal{T}_h\,.
\end{align*}
For vector-valued functions, $\Pi_h$ is understood component-wise.\enlargethispage{10mm}

For the approximation of the denoised image, we employ the
\emph{Crouzeix--Raviart finite element~space}
(\textit{cf.}~\cite[Sec.~5, Ex.~4]{Crouzeix1973})
\begin{align*}
    U_h\coloneqq\mathcal{S}^{1,\mathrm{cr}}(\mathcal{T}_h)
    =\big\{v_h\in\mathcal{L}^1(\mathcal{T}_h)\mid
    (\jump{v_h},1)_E=0\ \text{for all }E\in\mathcal{E}_h^{\textup{int}}\big\}\,.
\end{align*}
Here, by $\jump{v_h}\colon\bigcup\mathcal{E}_h^{\textup{int}}\to\mathbb{R}$
we denote the \emph{jump} of $v_h\in\mathcal{L}^k(\mathcal{T}_h)$, $k\in \{0,1\}$ across interior edges, for every $E\in\mathcal{E}_h^{\textup{int}}$ with adjacent
elements $T^+,T^-\in\mathcal{T}_h$ defined by
$\jump{v_h}|_E\coloneqq(v_h|_{T^+})|_E-(v_h|_{T^-})|_E$.

Moreover, we denote by
$\nabla_h\colon U_h\to(\mathcal{L}^0(\mathcal{T}_h))^d$
the \emph{element-wise gradient},  for every
$v_h\in U_h$ defined by
$(\nabla_h v_h)|_T\coloneqq\nabla(v_h|_T)$ for all $T\in\mathcal{T}_h$ .

For the approximation of the dual flux, we employ the
\emph{lowest-order Raviart--Thomas finite element space}
(\textit{cf.}~\cite{raviart1977}) 
\begin{align*}
    Z_h\coloneqq\mathcal{RT}^0(\mathcal{T}_h)
    =\left\{y_h\in W^2(\operatorname{div};\Omega)\;\middle|\;
    \begin{aligned}
        &\text{for each }T\in\mathcal{T}_h\text{ there exist }
          a_T\in\mathbb{R}^d\text{ and }b_T\in\mathbb{R}\\
        &\text{such that }y_h(x)=a_T+b_T x
          \text{ for a.e.\ }x\in T
    \end{aligned}
    \right\}\,.
\end{align*}
To account for the homogeneous normal boundary condition, we set $Z_{h,0}\coloneqq Z_h\cap W^2_0(\operatorname{div};\Omega)$.\newpage

Each mesh edge carries one degree of freedom in each space, namely
the barycenter value in $U_h$ and the constant normal component in $Z_h$.
The subspace $Z_{h,0}$ is obtained from $Z_h$ by setting the degrees
of freedom associated with boundary edges to zero. For every $v_h\in U_h$ and $y_h\in Z_{h,0}$, the \emph{discrete
integration-by-parts formula}
(\textit{cf.}~\cite[Eqs.~(4) and~(5)]{BartelsWang2021}), thus, reduces to
\begin{align}\label{eq:discrete_integration_by_parts}
    (\nabla_h v_h,\Pi_h y_h)_\Omega
    =-(\Pi_h v_h,\operatorname{div}y_h)_\Omega\,.
\end{align}

\subsubsection{Primal and dual formulations}\label{subsec:discrete_primal_dual}

\hspace{5mm}In this subsection, we give a common primal-dual formulation of the discrete
TV-minimization problem (\textit{cf}.\ Subsection~\ref{subsec:tv-min}) and its \emph{Huber regularization} (\textit{cf}.\ \cite{Huber1964}). To this end, for a fixed \emph{Huber parameter} $\varepsilon\geq0$, let
$\phi_\varepsilon\colon\mathbb{R}^d\to[0,+\infty)$,
for every $t\in\mathbb{R}^d$, be defined by
\begin{align}\label{eq:huber_density}
    \phi_\varepsilon(t)
    \coloneqq
    \max_{s\in\mathbb{R}^d\,:\, \vert s\vert\leq1}
    \bigl\{t\cdot s-\tfrac{\varepsilon}{2}\vert s\vert^2\bigr\}
    =
    \begin{cases}
        \tfrac{\vert t\vert^2}{2\varepsilon}
            & \text{ if }\vert t\vert<\varepsilon\,,\\
        \vert t\vert-\tfrac{\varepsilon}{2}
            & \text{ else}\,,
    \end{cases}
\end{align}
where $\phi_0=\vert \cdot\vert$, so that $\varepsilon=0$
corresponds to the TV-minimization problem used for training.

Then, for a given \emph{discrete noisy image}
$g_h\in\mathcal{L}^0(\mathcal{T}_h)$ and a \emph{fidelity parameter}
$\alpha>0$, the \emph{Huber-regularized discrete TV-minimization problem} (with homogeneous
Neumann~boundary~conditions) characterizes a \emph{discrete denoised image} $u_h^\varepsilon\in U_h$ as a minimizer of the discrete primal energy functional $I_h^\varepsilon\colon U_h\to\mathbb{R}$, for every $v_h\in U_h$ defined by
\begin{align}\label{eq:rof_primal_h}
    I_h^\varepsilon(v_h)
    \coloneqq \|\phi_\varepsilon(\nabla_h v_h)\|_{1,\Omega}
    +\tfrac{\alpha}{2}\|\Pi_h v_h-g_h\|_\Omega^2\,.
\end{align}
For the noisy image $g\in L^2(\Omega)$ in~\eqref{eq:rof_primal}, we take $g_h\coloneqq \Pi_h g\in \mathcal{L}^0(\mathcal{T}_h)$.
By the direct method in the calculus of variations, the discrete primal energy functional \eqref{eq:rof_primal_h} admits a minimizer~$u_h^\varepsilon\in U_h$,\linebreak hereafter referred to as the \emph{discrete primal solution},  which
need not be~unique.~Since~the~fidelity term is strictly convex in $\Pi_h v_h$,
all minimizers have the same element-wise $L^2$-projection
$\Pi_h u_h^\varepsilon$.

As in the continuous setting, the total variation term at any
discrete primal solution $u_h^\varepsilon\in U_h$ admits a representation in
terms of flux divergences
(\textit{cf.}~\cite[Prop.~2.2 \& Rem.~2.3]{Bartels2021})
\begin{align}\label{eq:rof_conjugation_h}
    \|\phi_\varepsilon(\nabla_h u_h^\varepsilon)\|_{1,\Omega}
    =\sup_{y_h\in Z_{h,0}\,:\,
                     \|\Pi_h y_h\|_{\infty,\Omega}\leq1}
    \bigl\{-(\Pi_h u_h^\varepsilon,\operatorname{div}y_h)_\Omega
           -\tfrac{\varepsilon}{2}\|\Pi_h y_h\|_\Omega^2\bigr\}\,.
\end{align}
Based on the representation \eqref{eq:rof_conjugation_h} of the discrete regularized total variation functional,~a~(Fenchel) dual problem (in the sense of
    \cite[Rem.~4.2, pp.~60--61]{ET99}) to the minimization
    of~\eqref{eq:rof_primal_h} is given by the maximization of the discrete dual energy functional $D_h^\varepsilon\colon Z_{h,0}\to\mathbb{R}\cup\{-\infty\}$,~for~\mbox{every}~${y_h\in Z_{h,0}}$ defined by 
\begin{align}\label{eq:rof_dual_h}
    D_h^\varepsilon(y_h)
    \coloneqq -I_{K_1(0)}^\Omega(\Pi_h y_h)
    -\tfrac{\varepsilon}{2}\|\Pi_h y_h\|_\Omega^2
    -\tfrac{1}{2\alpha}\|\operatorname{div}y_h+\alpha g_h\|_\Omega^2
    +\tfrac{\alpha}{2}\|g_h\|_\Omega^2\,.
\end{align}
In what follows, we call a vector field $y_h\in Z_{h,0}$ an \emph{admissible discrete (dual) flux} if
$\vert\Pi_h y_h\vert\leq 1$ a.e.\ in $\Omega$ and, in the case $\varepsilon=0$, we write 
\begin{align*}
    I_h\coloneqq I_h^0\,,\qquad D_h\coloneqq D_h^0\,,\qquad u_h\coloneqq u_h^0\,,\qquad z_h\coloneqq z_h^0\,.
\end{align*}
By \cite[Prop.~3.4(i) \& Thm.~4.8(ii)--(iii)]{BartelsKaltenbach2024}, the discrete dual energy
functional~\eqref{eq:rof_dual_h} admits a (not necessarily unique)
maximizer $z_h^\varepsilon\in Z_{h,0}$, hereafter referred to as a \emph{discrete
dual solution}, and the discrete primal and dual solutions satisfy the
\emph{discrete strong duality relation}
\begin{align}\label{eq:rof_strong_duality_h}
    I_h^\varepsilon(u_h^\varepsilon)=D_h^\varepsilon(z_h^\varepsilon)\,.
\end{align}
The latter is equivalent to the \emph{discrete convex optimality relations} (\textit{cf.}~\cite[Eqs.~(3.17)--(3.19)]{BartelsKaltenbach2024})
\begin{subequations}\label{eq:rof_optimality_h}
    \begin{align}
        \|\phi_\varepsilon(\nabla_h u_h^\varepsilon)\|_{1,\Omega}
        +\tfrac{\varepsilon}{2}\|\Pi_h z_h^\varepsilon\|_\Omega^2
        &=-(\Pi_h u_h^\varepsilon,\operatorname{div}z_h^\varepsilon)_\Omega
\,,
        \label{eq:rof_optimality_h.1}\\
        \operatorname{div}z_h^\varepsilon
        &=\alpha(\Pi_h u_h^\varepsilon-g_h)
          \quad\text{a.e.\ in }\Omega\,.
        \label{eq:rof_optimality_h.2}
    \end{align}
\end{subequations}
In particular, since $\Pi_h u_h^\varepsilon$ is unique, \eqref{eq:rof_optimality_h.2} determines the divergence of every discrete~dual solution.

\subsubsection{Discrete primal-dual gap identity}
\label{sec:discrete_primal-dual_gap_identity}

\hspace{5mm}As in the continuous case, the discrete strong duality
relation \eqref{eq:rof_strong_duality_h} allows us to evaluate the sum of the primal and dual energy errors
without computing a reference solution.

For every $v_h\in U_h$ and
$y_h\in Z_{h,0}$, from the optimality of
$u_h^\varepsilon\in U_h$ and $z_h^\varepsilon\in Z_{h,0}$
and the discrete strong duality relation~\eqref{eq:rof_strong_duality_h}, it follows
that
\begin{align*}
    D_h^\varepsilon(y_h)
    \leq D_h^\varepsilon(z_h^\varepsilon)
    = I_h^\varepsilon(u_h^\varepsilon)
    \leq I_h^\varepsilon(v_h)\,.
\end{align*}
In particular, the \emph{(Huber-regularized) discrete primal-dual gap estimator}
$\eta_{\textup{gap},h,\varepsilon}^2
\colon U_h\times Z_{h,0}\to[0,+\infty]$,  for every
$v_h\in U_h$ and
$y_h\in Z_{h,0}$ defined by
\begin{align}\label{eq:rof_gap_h}
    \eta_{\textup{gap},h,\varepsilon}^2(v_h,y_h)
    \coloneqq I_h^\varepsilon(v_h)-D_h^\varepsilon(y_h)\,,
\end{align}
is non-negative and vanishes if and only if $v_h$ is a discrete
primal solution and $y_h$ is a discrete dual solution.
In the case $\varepsilon=0$, we write
\begin{align*}
    \eta_{\textup{gap},h}^2\coloneqq\eta_{\textup{gap},h,0}^2\,.
\end{align*}

More precisely, the discrete primal-dual gap \eqref{eq:rof_gap_h} splits into two
non-negative contributions corresponding to the discrete convex
optimality relations~\eqref{eq:rof_optimality_h.1}
and~\eqref{eq:rof_optimality_h.2}, respectively.

\begin{lemma}[Representation of the discrete primal-dual gap estimator]
\label{lem:rof_gap_representation_h}
For every $v_h\in U_h$ and admissible discrete flux
$y_h\in Z_{h,0}$, we have that
\begin{align}\label{eq:rof_gap_representation_h}
    \begin{aligned}
       \eta_{\textup{gap},h,\varepsilon}^2(v_h,y_h)
    &=\|\phi_\varepsilon(\nabla_h v_h)\|_{1,\Omega}
      +\tfrac{\varepsilon}{2}\|\Pi_h y_h\|_\Omega^2
      +(\Pi_h v_h,\operatorname{div}y_h)_\Omega\\
    &\quad+\tfrac{1}{2\alpha}
      \|\operatorname{div}y_h-\alpha(\Pi_h v_h-g_h)\|_\Omega^2\,. 
    \end{aligned} 
\end{align}
\end{lemma}

\begin{proof}
For every $v_h\in U_h$ and admissible discrete flux
$y_h\in Z_{h,0}$, substituting~\eqref{eq:rof_primal_h} and~\eqref{eq:rof_dual_h}
into~\eqref{eq:rof_gap_h}, using $I_{K_1(0)}^\Omega(\Pi_h y_h)=0$, and completing the square, we find that
\begin{align*}
    \eta_{\textup{gap},h,\varepsilon}^2(v_h,y_h)
    &- \|\phi_\varepsilon(\nabla_h v_h)\|_{1,\Omega}
     -\tfrac{\varepsilon}{2}\|\Pi_h y_h\|_\Omega^2\\
    &=\tfrac{\alpha}{2}\|\Pi_h v_h-g_h\|_\Omega^2
     +\tfrac{1}{2\alpha}\|\operatorname{div}y_h+\alpha g_h\|_\Omega^2
     -\tfrac{\alpha}{2}\|g_h\|_\Omega^2\\ 
    &=(\Pi_h v_h,\operatorname{div}y_h)_\Omega
     +\tfrac{1}{2\alpha}
      \|\operatorname{div}y_h-\alpha(\Pi_h v_h-g_h)\|_\Omega^2\,,
\end{align*} 
    which is the claimed representation~\eqref{eq:rof_gap_representation_h}.
\end{proof}

By virtue of the discrete strong duality relation~\eqref{eq:rof_strong_duality_h},
the discrete primal-dual~gap~\mbox{estimator} \eqref{eq:rof_gap_h} coincides
with the sum of two natural error measures, namely the \emph{discrete
primal~energy error} $\rho_{I_h^\varepsilon}^2\colon U_h\to[0,+\infty)$
and the \emph{discrete dual energy error}
$\rho_{-D_h^\varepsilon}^2\colon Z_{h,0}\to[0,+\infty]$, for every $v_h\in U_h$ and $y_h\in Z_{h,0}$ defined by
\begin{subequations}\label{eq:rof_energy_errors_h}
    \begin{align}
        \rho_{I_h^\varepsilon}^2(v_h)
        &\coloneqq I_h^\varepsilon(v_h)-I_h^\varepsilon(u_h^\varepsilon)\,,
        \label{eq:rof_energy_errors_h.1}\\
        \rho_{-D_h^\varepsilon}^2(y_h)
        &\coloneqq D_h^\varepsilon(z_h^\varepsilon)-D_h^\varepsilon(y_h)\,,
        \label{eq:rof_energy_errors_h.2}
    \end{align}
\end{subequations}
respectively. As in the continuous case,
\eqref{eq:rof_energy_errors_h.1} and~\eqref{eq:rof_energy_errors_h.2}
can equivalently be interpreted as \emph{generalized Bregman distances}
induced by $I_h^\varepsilon$ and $-D_h^\varepsilon$ with respect
to the subgradients~${0\in\partial I_h^\varepsilon(u_h^\varepsilon)}$ and
$0\in\partial(-D_h^\varepsilon)(z_h^\varepsilon)$, respectively
(\textit{cf.}~\cite{BurgerOsher2004}).

The following representations of the discrete primal and dual energy
errors reveal that they control the $L^2$-errors in the projected
primal solution $\Pi_h u_h^\varepsilon$ and in the flux divergence
$\operatorname{div}z_h^\varepsilon$, respectively. 

\begin{lemma}[Representations of the discrete primal and dual energy errors]
\label{lem:convexity_measures_representations_h} The following statements hold:
\begin{subequations}\label{eq:rof_energy_error_representations_h}
    \begin{itemize}[noitemsep,topsep=2pt,leftmargin=!,
                   labelwidth=\widthof{(ii)}]
        \item[(i)] \hypertarget{lem:convexity_measures_representations_h.i}{}
        For every $v_h\in U_h$, we have that
        \begin{align}
            \rho_{I_h^\varepsilon}^2(v_h)
            =\|\phi_\varepsilon(\nabla_h v_h)\|_{1,\Omega}
              +\tfrac{\varepsilon}{2}\|\Pi_h z_h^\varepsilon\|_\Omega^2
              +(\Pi_h v_h,\operatorname{div}z_h^\varepsilon)_\Omega +\tfrac{\alpha}{2}
              \|\Pi_h(v_h-u_h^\varepsilon)\|_\Omega^2\,;
            \label{eq:rof_energy_error_representations_h.1}
        \end{align}

        \item[(ii)] \hypertarget{lem:convexity_measures_representations_h.ii}{}
        For every admissible discrete flux $y_h\in Z_{h,0}$, we have that
        \begin{align}
            \hspace{-2.5mm}\rho_{-D_h^\varepsilon}^2(y_h)
            =\|\phi_\varepsilon(\nabla_h u_h^\varepsilon)\|_{1,\Omega}
              +\tfrac{\varepsilon}{2}\|\Pi_h y_h\|_\Omega^2
              +(\Pi_h u_h^\varepsilon,\operatorname{div}y_h)_\Omega +\tfrac{1}{2\alpha}
              \|\operatorname{div}(y_h-z_h^\varepsilon)\|_\Omega^2\,.
            \label{eq:rof_energy_error_representations_h.2}
        \end{align}
    \end{itemize}
\end{subequations}
\end{lemma}

\begin{proof}
    \textit{ad~(\hyperlink{lem:convexity_measures_representations_h.i}{i}).}
    For every $v_h\in U_h$, using the discrete strong duality
    relation~\eqref{eq:rof_strong_duality_h},
    Lemma~\ref{lem:rof_gap_representation_h} (applied to $(v_h,z_h^\varepsilon)$),
    and the discrete convex optimality relation~\eqref{eq:rof_optimality_h.2},
    we find that
    \begin{align*}
        \rho_{I_h^\varepsilon}^2(v_h)
        &= I_h^\varepsilon(v_h)-I_h^\varepsilon(u_h^\varepsilon)= I_h^\varepsilon(v_h)-D_h^\varepsilon(z_h^\varepsilon)
         = \eta_{\textup{gap},h,\varepsilon}^2(v_h,z_h^\varepsilon)\\
        &= \|\phi_\varepsilon(\nabla_h v_h)\|_{1,\Omega}
         + \tfrac{\varepsilon}{2}\|\Pi_h z_h^\varepsilon\|_\Omega^2
         + (\Pi_h v_h,\operatorname{div}z_h^\varepsilon)_\Omega
         + \tfrac{1}{2\alpha}
           \|\operatorname{div}z_h^\varepsilon-\alpha(\Pi_h v_h-g_h)\|_\Omega^2\\
        &= \|\phi_\varepsilon(\nabla_h v_h)\|_{1,\Omega}
         + \tfrac{\varepsilon}{2}\|\Pi_h z_h^\varepsilon\|_\Omega^2
         + (\Pi_h v_h,\operatorname{div}z_h^\varepsilon)_\Omega
         + \tfrac{\alpha}{2}\|\Pi_h(v_h-u_h^\varepsilon)\|_\Omega^2\,,
    \end{align*}
    which is the claimed representation~\eqref{eq:rof_energy_error_representations_h.1}.

    \textit{ad~(\hyperlink{lem:convexity_measures_representations_h.ii}{ii}).}
    For every admissible discrete flux $y_h\in Z_{h,0}$, using the
    discrete strong duality~relation~\eqref{eq:rof_strong_duality_h},
    Lemma~\ref{lem:rof_gap_representation_h} (applied to $(u_h^\varepsilon,y_h)$),
    and the discrete convex optimality relation~\eqref{eq:rof_optimality_h.2},
we find that
    \begin{align*}
        \rho_{-D_h^\varepsilon}^2(y_h)
        &= D_h^\varepsilon(z_h^\varepsilon)-D_h^\varepsilon(y_h)= I_h^\varepsilon(u_h^\varepsilon)-D_h^\varepsilon(y_h)
         = \eta_{\textup{gap},h,\varepsilon}^2(u_h^\varepsilon,y_h)\\
        &= \|\phi_\varepsilon(\nabla_h u_h^\varepsilon)\|_{1,\Omega}
         + \tfrac{\varepsilon}{2}\|\Pi_h y_h\|_\Omega^2
         + (\Pi_h u_h^\varepsilon,\operatorname{div}y_h)_\Omega
         + \tfrac{1}{2\alpha}
           \|\operatorname{div}y_h-\alpha(\Pi_h u_h^\varepsilon-g_h)\|_\Omega^2\\
        &= \|\phi_\varepsilon(\nabla_h u_h^\varepsilon)\|_{1,\Omega}
         + \tfrac{\varepsilon}{2}\|\Pi_h y_h\|_\Omega^2
         + (\Pi_h u_h^\varepsilon,\operatorname{div}y_h)_\Omega
         + \tfrac{1}{2\alpha}\|\operatorname{div}(y_h-z_h^\varepsilon)\|_\Omega^2\,,
    \end{align*}
    which is the claimed representation~\eqref{eq:rof_energy_error_representations_h.2}.
\end{proof}

The following \emph{constant-free error identity} is the
discrete counterpart of Theorem~\ref{thm:primal-dual_gap_identity}.

\begin{theorem}[Discrete primal-dual gap identity]
\label{thm:discrete_primal-dual_gap_identity}
    For every $v_h\in U_h$ and 
    $y_h\in Z_{h,0}$,~we~have~that
    \begin{align}\label{thm:discrete_primal-dual_gap_identity.1}
        \rho_{I_h^\varepsilon}^2(v_h)
        +\rho_{-D_h^\varepsilon}^2(y_h)
        =\eta_{\textup{gap},h,\varepsilon}^2(v_h,y_h)\,.
    \end{align}
\end{theorem}

\begin{proof}
    In view of the discrete strong duality
    relation~\eqref{eq:rof_strong_duality_h}, the assertion follows
    upon adding \eqref{eq:rof_energy_errors_h.1}
    and \eqref{eq:rof_energy_errors_h.2}.
\end{proof}

In particular, for every $v_h\in U_h$ and admissible discrete flux
$y_h\in Z_{h,0}$, convexity and optimality allow us to retain only
the quadratic remainders in Lemma~\ref{lem:convexity_measures_representations_h},
so that Theorem~\ref{thm:discrete_primal-dual_gap_identity}~yields the
\emph{discrete a posteriori error estimate}
\begin{align}\label{eq:rof_a_posteriori_h}
    \tfrac{\alpha}{2}\|\Pi_h(v_h-u_h^\varepsilon)\|_\Omega^2
    +\tfrac{1}{2\alpha}\|\operatorname{div}(y_h-z_h^\varepsilon)\|_\Omega^2
    +\tfrac{\varepsilon}{2}\|\Pi_h(y_h-z_h^\varepsilon)\|_\Omega^2
    \leq \eta_{\textup{gap},h,\varepsilon}^2(v_h,y_h)\,,
\end{align} 
which controls the discrete
optimization error $\|\Pi_h(v_h-u_h^\varepsilon)\|_\Omega$. To compare
$\Pi_h v_h\in \mathcal{L}^0(\mathcal{T}_h)$ with the primal solution $u\in BV(\Omega)$, we also account
for the combined discretization~and~regularization error
$\|u-\Pi_h u_h^\varepsilon\|_\Omega$.\enlargethispage{2.5mm}
 
\begin{corollary}[Error bound with respect to the continuous solution]
\label{cor:rof_continuous_error_h}
    Let $\varepsilon\ge 0$ and $g_h=\Pi_h g\in \mathcal{L}^0(\mathcal{T}_h)$. 
    Then, for every $v_h\in U_h$ and admissible discrete flux
    $y_h\in Z_{h,0}$, we have that
    \begin{align}\label{eq:continuous_proximity_general}
        \|u-\Pi_h v_h\|_\Omega
        \leq \big(\tfrac{2}{\alpha}\,
        \eta_{\textup{gap},h,\varepsilon}^2(v_h,y_h)\big)^{\frac{1}{2}}
        +\|u-\Pi_h u_h^\varepsilon\|_\Omega\,.
    \end{align}
    If, in addition, $g\in L^\infty(\Omega)$, 
    $\sup_{h>0}\max_{T\in\mathcal{T}_h}{\{\|\nabla( z|_T)\|_{\infty,T}\}}<\infty$, and $\{\mathcal{T}_h\}_{h>0}$
    is uniformly shape-regular, then,
    for fixed $\alpha>0$, we have that
    \begin{align*}
        \|u-\Pi_h u_h^\varepsilon\|_\Omega
        =\mathcal{O}((h+\varepsilon)^{\frac{1}{2}})\,.
    \end{align*}
\end{corollary}

\begin{proof}
    The first estimate~\eqref{eq:continuous_proximity_general} follows
    from the triangle inequality and the estimate~\eqref{eq:rof_a_posteriori_h}.
    Moreover, owing to $I_h^\varepsilon(v_h)\leq I_h(v_h)$ for all  $v_h\in U_h$  and the
    discrete strong duality~relation~\eqref{eq:rof_strong_duality_h}, applying~\eqref{eq:rof_a_posteriori_h}
    to $(u_h,z_h)$ yields
    \begin{align*}
        \tfrac{\alpha}{2}\|\Pi_h(u_h-u_h^\varepsilon)\|_\Omega^2
        \leq \eta_{\textup{gap},h,\varepsilon}^2(u_h,z_h)
        \leq I_h(u_h)-D_h^\varepsilon(z_h)
        =\tfrac{\varepsilon}{2}\|\Pi_h z_h\|_\Omega^2
        \leq\tfrac{\varepsilon}{2}|\Omega|\,.
    \end{align*}
    Under the additional assumptions, the convex optimality
    relation~\eqref{eq:rof_optimality.2} yields
    $u=g+\frac{1}{\alpha}\operatorname{div}z\in L^\infty(\Omega)$,
    so that the asserted convergence rate follows from the
    triangle inequality and~\cite[Thm.~4.5]{BartelsKaltenbach2022}
    (see also~\cite[Sec.~5.1.1]{ChambollePock2020}
    and~\cite[Prop.~4.2]{Bartels2021} for globally Lipschitz
    continuous dual solutions).
\end{proof}
\color{black}

\section{Learning primal-dual warm starts}
\label{sec:learning_warm_starts}\vspace{-0.5mm}

\hspace{5mm}We seek to learn an operator that assigns an admissible primal-dual
warm start to each discrete TV-minimization problem. Our training
criterion is based on the discrete primal-dual~gap~\eqref{eq:rof_gap_h}, which, by
Theorem~\ref{thm:discrete_primal-dual_gap_identity}, equals the sum
of the primal and dual energy errors of the predicted~pair.\vspace{-1.5mm}\enlargethispage{7.5mm}

\subsection{Parameter space of discrete problem instances}
\label{sec:problem_instances}\vspace{-0.5mm}

\hspace{5mm}Let $\mathbb{T}$ be a family of conforming, shape-regular
triangulations of $\Omega$ with numbered vertices and elements.
For each $\mathcal{T}_h\in\mathbb{T}$, discrete noisy image
$g_h\in\mathcal{L}^0(\mathcal{T}_h)$, and  fidelity parameter
$\alpha>0$, we determine a discrete problem instance
$\xi=(g_h,\alpha,\mathcal{T}_h)$. The corresponding
\emph{parameter space} is
\begin{align}\label{eq:problem_parameter_space}
    \mathcal{P}\coloneqq
    \bigcup_{\mathcal{T}_h\in\mathbb{T}}
    \big(\mathcal{L}^0(\mathcal{T}_h)\times(0,\infty)
    \times\{\mathcal{T}_h\}\big)\,.
\end{align}

\begin{figure}[H]
    \centering
    \resizebox{\linewidth}{!}{%
        \input{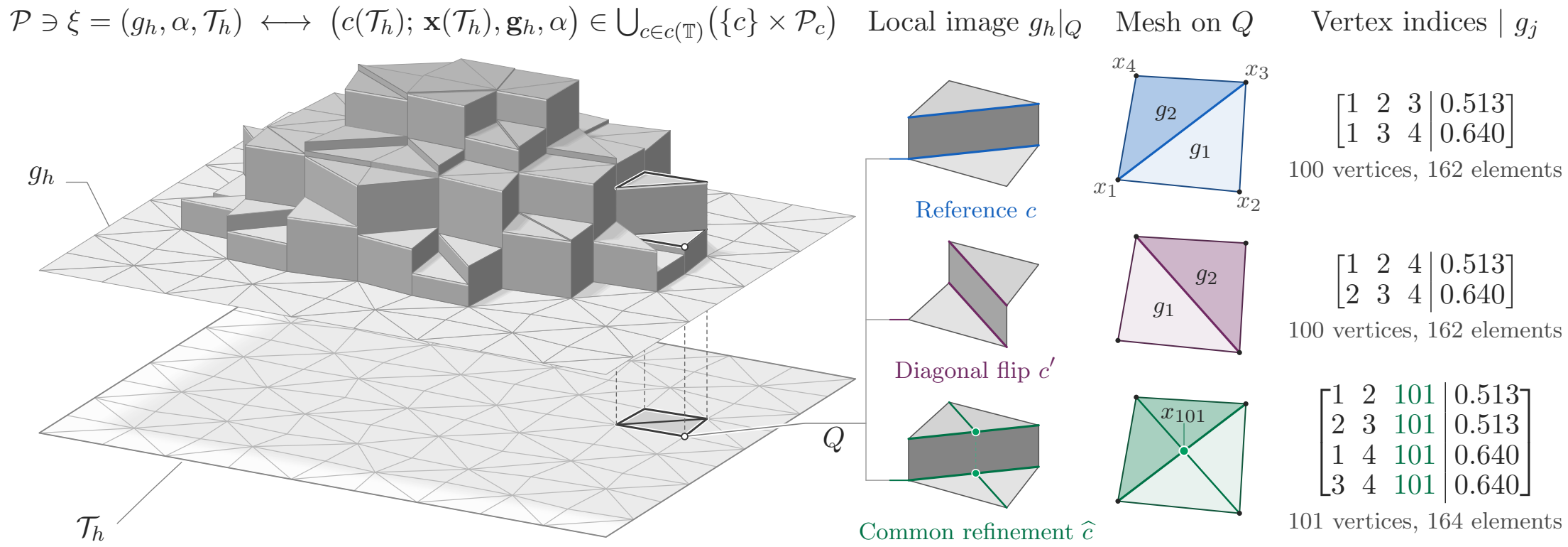}}\vspace{-1.5mm}
    \caption{For $d=2$, the diagonal flip $c\to c'$ on $Q$ moves
    the jump in $g_h$ from $[x_1,x_3]$ to $[x_2,x_4]$ while leaving
    the vertex positions and the image vector $\mathbf{g}_h$
    unchanged. The common refinement with connectivity
    $\widehat c$ represents the reference image exactly.}\vspace{-1.75mm}
    \label{fig:parameter_space}
\end{figure}

To describe the distribution of discrete problem instances, we group the
triangulations~in~$\mathbb{T}$ by their \emph{connectivity} (\textit{cf.}~\cite[Sec.~8.3]{ErnGuermond2021I} and Figure~\ref{fig:parameter_space}).
For a triangulation $\mathcal{T}_h\in \mathbb{T}$ with $n\in \mathbb{N}$ vertices and $m\in \mathbb{N}$~elements, its connectivity is the matrix
$c=c(\mathcal{T}_h)\in\{1,\ldots,n\}^{m\times (d+1)}$, whose $j$th row
lists the indices of the $d+1$ vertices of the $j$th element in
increasing order. Then, we denote the set of connectivities occurring in $\mathbb{T}$ by
$c(\mathbb{T})\coloneqq\{c(\mathcal{T}_h)\mid
\mathcal{T}_h\in\mathbb{T}\}$. For~a~given~connectivity $c\in c(\mathbb{T})$, we write $n_c=n\in \mathbb{N}$ and $m_c=m\in \mathbb{N}$ for
the corresponding numbers of vertices~and~elements. Each triangulation $\mathcal{T}_h\in\mathbb{T}$ is uniquely
determined by its connectivity $c=c(\mathcal{T}_h)$ and the~ordered~tuple $\mathbf{x}(\mathcal{T}_h)\coloneqq
(x_1,\ldots,x_{n_c})\in(\overline{\Omega})^{n_c}$
of its vertex positions. We assume that, for each $c\in c(\mathbb{T})$,~the~set
\begin{align*}
    \smash{X_c\coloneqq
    \big\{\mathbf{x}(\mathcal{T}_h)\in(\overline{\Omega})^{n_c}\mid
    \mathcal{T}_h\in\mathbb{T}\,,\; c(\mathcal{T}_h)=c\big\}
    }
\end{align*}
is a Borel set.\footnote{This assumption holds, in particular, for finite mesh families and
for the vertex perturbations in Subsection~\ref{sec:experiment-setup},
where the admissible coordinates at fixed connectivity range over
a product of closed intervals.} On a triangulation $\mathcal{T}_h\in \mathbb{T}$, we represent
the noisy image $g_h\in\mathcal{L}^0(\mathcal{T}_h)$~by~the~vector
$\mathbf{g}_h\hspace{-0.12em}\coloneqq\hspace{-0.12em}(g_1,\ldots,g_{m_c})\hspace{-0.12em}\in\hspace{-0.12em}\mathbb{R}^{m_c}$, where $c\hspace{-0.12em}=\hspace{-0.12em}c(\mathcal{T}_h)$ and
 $g_j\hspace{-0.12em}\in\hspace{-0.12em} \mathbb{R}$ is the value of $g_h\hspace{-0.12em}\in\hspace{-0.12em}\mathcal{L}^0(\mathcal{T}_h)$~on~the~$j$th~\mbox{element}, so that discrete problem instances of connectivity $c\in c(\mathbb{T})$ can be identified with the points $(\mathbf{x}(\mathcal{T}_h),\mathbf{g}_h,\alpha)\in\mathcal{P}_c\coloneqq X_c\times\mathbb{R}^{m_c}\times(0,\infty)$.  Using these coordinates, we equip $\mathcal{P}$ with the
$\sigma$-algebra $\mathcal{A}$ of all subsets $A\subseteq\mathcal{P}$
such that, for every $c\in c(\mathbb{T})$, the set
\begin{align*}
    \smash{A_c\coloneqq
    \big\{(\mathbf{x}(\mathcal{T}_h),\mathbf{g}_h,\alpha)\in\mathcal{P}_c\mid
    (g_h,\alpha,\mathcal{T}_h)\in A\,,\;
    c(\mathcal{T}_h)=c\big\}}
\end{align*}
is a Borel set in $\mathcal{P}_c$.\vspace{0.25mm}\enlargethispage{5mm}

Since $c(\mathbb{T})$ is at most countable, the distribution of the
mesh connectivity is determined by the probabilities $p_c\geq 0$
assigned to the individual connectivities $c\in c(\mathbb{T})$,
with $\sum_{c\in c(\mathbb{T})}p_c=1$. Given a connectivity $c\hspace{-0.1em}\in\hspace{-0.1em} c(\mathbb{T})$
with $p_c\hspace{-0.1em}>\hspace{-0.1em}0$, we draw the vertex positions, the element values~of~${g_h\hspace{-0.1em}\in\hspace{-0.1em} \mathcal{L}^0(\mathcal{T}_h)}$, and the fidelity parameter jointly according to a Borel
probability measure $\mathbb{P}_c$~on~$\mathcal{P}_c$.\newpage 

\noindent For each $A\hspace{-0.1em}\in\hspace{-0.1em}\mathcal{A}$, averaging the conditional probabilities
$\mathbb{P}_c(A_c)$ over the possible~\mbox{connectivities}~gives\vspace{-0.75mm}
\begin{align*}
    \mathbb{P}(A)\coloneqq
    \sum_{c\in c(\mathbb{T})\,:\, p_c>0}
    p_c\mathbb{P}_c(A_c)\,.\\[-6.5mm]\notag
\end{align*}
This defines the \emph{probability space of discrete problem instances}
$(\mathcal{P},\mathcal{A},\mathbb{P})$.\vspace{-1.5mm}

\subsection{Primal-dual gap loss and neural warm-start operators}
\label{sec:warm_start_operators}\vspace{-0.5mm}

\hspace{5mm}Following the operator learning approach
(\textit{cf.}~\cite{kovachki2021,li2021}), we seek a
\emph{neural warm-start~operator}~$\Phi_\theta$ whose trainable parameters $\theta\in\Theta\subseteq\mathbb{R}^p$,
$p\in\mathbb{N}$, are shared across all triangulations in $\mathbb{T}$.~On~each
triangulation $\mathcal{T}_h\in\mathbb{T}$, we denote the \emph{set of admissible
discrete fluxes} by
\begin{align*}
\smash{K_h(0)\coloneqq
    \big\{y_h\in Z_{h,0}\mid
    \|\Pi_h y_h\|_{\infty,\Omega}\leq 1\big\}\,.}
\end{align*}
The primal-dual neural warm-start operator 
$\Phi_\theta\colon\mathcal{P}\to
\bigcup_{\mathcal{T}_h\in\mathbb{T}}(U_h\times K_h(0))$
assigns~to~each~discrete problem instance
$\xi=(g_h,\alpha,\mathcal{T}_h)\in\mathcal{P}$ an admissible
primal-dual pair on $\mathcal{T}_h$, given by
\begin{align}\label{eq:warm_start_operator}
    \smash{\Phi_\theta(\xi)
    \coloneqq (v_\theta(\xi),y_\theta(\xi))
    \in U_h\times K_h(0)\,.}
\end{align}
For fixed $\theta\in\Theta$ and $c\in c(\mathbb{T})$, we assume
that the edge coefficients of the predicted pair, with respect
to a fixed numbering and orientation of the edges, are Borel
measurable functions on $\mathcal{P}_c$.

To assess the quality of the predicted warm start $\Phi_\theta(\xi)
    \hspace{-0.1em}\coloneqq\hspace{-0.1em} (v_\theta(\xi),y_\theta(\xi))
    \hspace{-0.1em}\in\hspace{-0.1em} U_h\hspace{-0.1em}\times\hspace{-0.1em} K_h(0)$, $\theta\in \Theta$, associated with a discrete problem instance $\xi=(g_h,\alpha,\mathcal{T}_h)\in \mathcal{P}$, we use the discrete primal-dual~gap \eqref{eq:rof_gap_h} with $\varepsilon\hspace{-0.1em}=\hspace{-0.1em}0$. More precisely, we use the \emph{pointwise
primal-dual gap loss}~$\ell_\theta\colon \hspace{-0.1em}\mathcal{P}\hspace{-0.1em}\to\hspace{-0.1em} [0,+\infty)$,~$\theta\hspace{-0.1em}\in\hspace{-0.1em}\Theta$,\linebreak for every 
 discrete problem instance $\xi=(g_h,\alpha,\mathcal{T}_h)\in \mathcal{P}$, writing
$I_h(\cdot;\xi)$ and $D_h(\cdot;\xi)$ for the corresponding
energies, defined by
\begin{align}\label{eq:pointwise_gap_loss}
    \smash{\ell_\theta(\xi)
    \coloneqq \eta_{\textup{gap},h}^2(\Phi_\theta(\xi);\xi)
    = I_h(v_\theta(\xi);\xi)
      -D_h(y_\theta(\xi);\xi)\,.}
\end{align}
Since $\ell_\theta\colon \mathcal{P}\to [0,+\infty)$ is
non-negative and $\mathcal{A}$-measurable for all $\theta\in \Theta$, its expectation under~$\mathbb{P}$ yields the \emph{primal-dual gap loss} (or \emph{expected primal-dual gap}) $\mathcal{L}_{\textup{gap}}\colon\Theta\to[0,+\infty]$, for every $\theta\in \Theta$ defined by\enlargethispage{5mm}\vspace{-1mm}
\begin{align}\label{eq:gap_loss}
    \mathcal{L}_{\textup{gap}}(\theta)
    \coloneqq
    \mathbb{E}_{\xi\sim\mathbb{P}}[\ell_\theta(\xi)]
    =\int_{\mathcal{P}}\ell_\theta(\xi)\,
    \mathrm{d}\mathbb{P}(\xi)\,.\\[-6.5mm]\notag
\end{align} 
For fixed connectivity, the optimal value is Borel measurable
as the infimum of $I_h(\cdot;\xi)$ over rational edge barycenter
values. Applying Theorem~\ref{thm:discrete_primal-dual_gap_identity} to
the predicted warm start $\Phi_\theta(\xi)\in U_h\times K_h(0)$ for each $\xi\in\mathcal{P}$ and taking expectations with respect to $\xi\sim\mathcal{P}$, for every $\theta\in\Theta$, we find that
\begin{align}
    \smash{\mathbb{E}_{\xi\sim\mathbb{P}}\!\left[
        \rho_{I_h}^2\big(v_\theta(\xi);\xi\big) 
    \right]+\mathbb{E}_{\xi\sim\mathbb{P}}\!\left[
        \rho_{-D_h}^2\big(y_\theta(\xi);\xi\big)
    \right]=\mathcal{L}_{\textup{gap}}(\theta)\,.}
    \label{eq:gap_loss}
\end{align}
More specifically, by Theorem~\ref{thm:discrete_primal-dual_gap_identity}, for every $\xi\in\mathcal{P}$, the pointwise gap loss~\eqref{eq:pointwise_gap_loss}  equals the sum of the two nonnegative
energy errors and, hence, bounds each of them from above.
Thus, it provides a computable \emph{a posteriori} error
certificate even for previously unseen~discrete~problem~instances.

For training, we normalize the pointwise primal-dual gap loss~\eqref{eq:pointwise_gap_loss}
by the primal-dual~gap~of~the constant initialization $(\bar g_h,0)\in U_h\times K_h(0)$,
where $\bar g_h\coloneqq\frac{1}{\vert\Omega\vert}(g_h,1)_\Omega$. This initialization minimizes the  primal-dual gap among all pairs
in $\mathbb{R}\times\{0\}$ and its primal-dual~gap, for every $\xi\in \mathcal{P}$,~is~given~via
\begin{align}\label{eq:cold_start_gap}
    \smash{\ell_{\textup{mean}}(\xi)
    \coloneqq \eta_{\textup{gap},h}^2(\bar g_h,0;\xi)
    =\tfrac{\alpha}{2}\|g_h-\bar g_h\|_\Omega^2\,.}
\end{align}
Then, assuming that $g_h\in \mathcal{L}^0(\mathcal{T}_h)$ is nonconstant for $\mathbb{P}$-a.e.\ 
instance $\xi\in \mathcal{P}$, the \emph{normalized primal-dual gap loss} $ \mathcal{L}_{\textup{norm}}\colon\Theta\to [0,+\infty]$, for every $\theta\in \Theta$, is defined by\enlargethispage{5mm}
\begin{align}\label{eq:normalized_gap_loss}
    \smash{\mathcal{L}_{\textup{norm}}(\theta)
    \coloneqq
    \mathbb{E}_{\xi\sim\mathbb{P}}\!\left[
        \tfrac{\ell_\theta(\xi)}{\ell_{\textup{mean}}(\xi)}
    \right]\,.}
\end{align} 
In other words, a normalized gap below one certifies that
$\Phi_\theta(\xi)$ has a smaller combined primal and dual
energy error than the constant initialization $(\bar g_h,0)$.

For training instances $\xi_1,\ldots,\xi_N\in\mathcal{P}$ with
nonconstant data, we minimize the empirical~counterpart
of the normalized primal-dual gap loss~\eqref{eq:normalized_gap_loss}, obtained by replacing $\mathbb{P}$
with the \emph{empirical probability measure}
$\smash{\mathbb{P}_N\coloneqq\frac{1}{N}\sum_{i=1}^N\delta_{\xi_i}\colon\mathcal{A}\to[0,1]}$.\footnote{Here, for $\xi\in \mathcal{P}$, $\delta_\xi\colon\mathcal{A}\to\{0,1\}$ denotes the \emph{Dirac
measure} at $\xi\in\mathcal{P}$.}\newpage

\section{Edge-based primal-dual neural warm-start operator}
\label{sec:edge_gnn}\vspace{-0.5mm}

\begin{figure}[H]
    \centering
    \resizebox{\linewidth}{!}{%
        \input{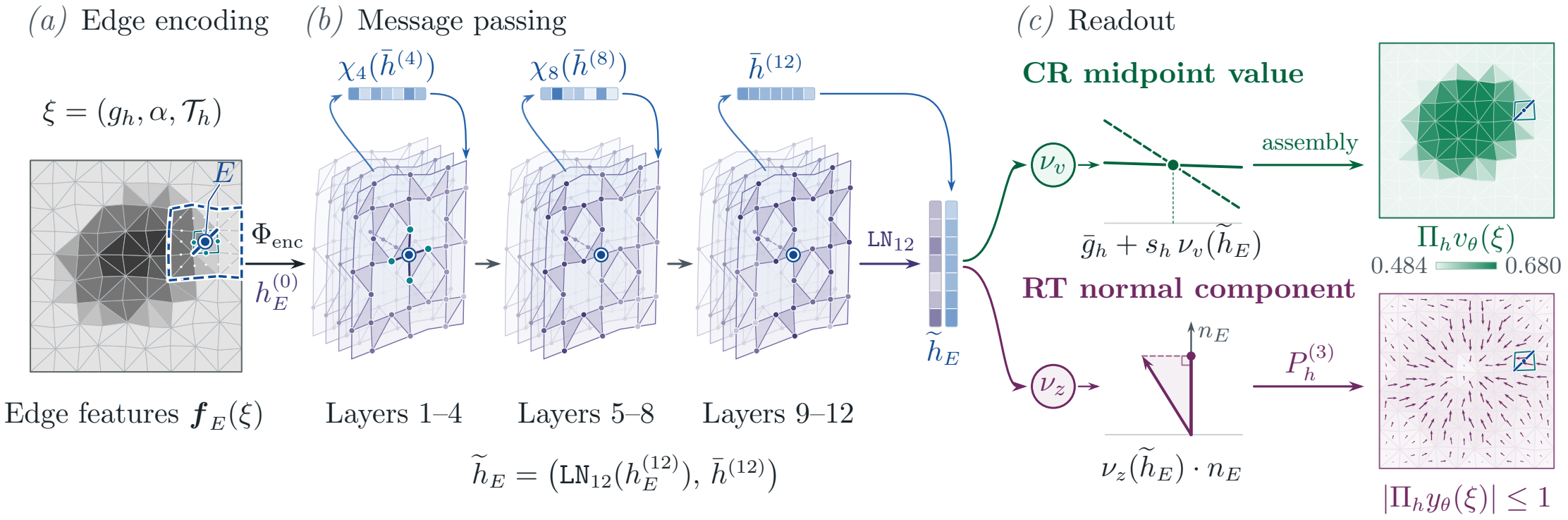}}\vspace{-2mm} 
    \caption[Edge-based primal-dual neural warm-start operator]{%
    \textit{Edge-based primal-dual neural warm-start operator}
    ($\alpha=100$, $L=12$, $K=3$). 
    The stacks in~\emph{(b)} show the patch outlined in~\emph{(a)},
    with front-layer nodes shaded by their first state component.
    On edge~$E$~(\textcolor[rgb]{.0616,.2926,.5698}{$\boldsymbol{\odot}$}),
    the readouts in~\emph{(c)} give the Crouzeix--Raviart~barycenter~value~(\textcolor[rgb]{0,.3906,.2394}{$\boldsymbol{\bullet}$})~and the raw
    Raviart--Thomas normal component. Darker gray and green cells
    indicate larger~image values. The
    arrows~(\textcolor[rgb]{.44,.16,.39}{$\boldsymbol{\rightarrow}$}) show the
    cell means~of~the~\mbox{admissible}~flux~on~all~\mbox{triangles}~at~a~\mbox{common}~scale.}\vspace{-2mm}
    \label{fig:primal-dual-gnn}
\end{figure}

\hspace{5mm}In this section, let $d=2$. For each discrete problem instance
$\xi=(g_h,\alpha,\mathcal{T}_h)\in\mathcal{P}$, the primal prediction
$v_\theta(\xi)\in U_h$ is determined by its edge barycenter values
and the dual prediction $y_\theta(\xi)\in K_h(0)$ by its normal
components on the edges. Therefore, we realize the
primal-dual neural warm-start operator $\Phi_\theta\colon\hspace{-0.1em}\mathcal{P}\hspace{-0.1em}\to\hspace{-0.1em}
\bigcup_{\mathcal{T}_h\in\mathbb{T}}(U_h\hspace{-0.15em}\times \hspace{-0.15em}K_h(0))$ by an edge-based~graph~neural~network (\textit{cf.}~\cite{battaglia2018} and Fig\-ure~\ref{fig:primal-dual-gnn}) with
one vertex per mesh edge, using the same~\mbox{parameters}~${\theta\in\Theta}$~for~all~\mbox{triangulations}~in~$\mathbb{T}$.\vspace{-2mm}

On each triangle $T\in\mathcal{T}_h$, the discrete gradient  and
divergence are determined by the primal and dual degrees of freedom
on its three edges, respectively. Accordingly, we associate with
$\mathcal{T}_h$ the \emph{edge graph}
$G_h\coloneqq(\mathcal{E}_h,\mathcal{A}_h)$ with adjacency set
\begin{align*}
    \smash{\mathcal{A}_h
    \coloneqq \big\{(E,E')\in\mathcal{E}_h\times\mathcal{E}_h
    \mid E\neq E'\,,\ E\cup E'\subseteq\partial T
    \text{ for some }T\in\mathcal{T}_h\big\}\,.}
\end{align*}
As in \texttt{MeshCNN}~(\textit{cf}.~\cite[Sec.~3]{HanockaEtAl2019}), the \emph{neighborhood}
$\mathcal{N}_h(E)\coloneqq
\{E'\in\mathcal{E}_h\mid (E,E')\in\mathcal{A}_h\}$
of a mesh edge $E\in\mathcal{E}_h$ contains four edges if $E$ is an interior edge and two if $E$ is
a boundary edge. 
If mesh edges are identified by their endpoint indices, then $G_h$
depends only on the~connectivity~$c(\mathcal{T}_h)$.\enlargethispage{5mm}

In addition, we  use the vertex numbering to fix a sign convention for the
normal fluxes. For each mesh edge $E=[x_i,x_j]\in\mathcal{E}_h$ with $i<j$,
we define its \emph{length} $\ell_E>0$, its \emph{unit~tangent}~${t_E\in \mathbb{R}^2}$,~and, on
interior edges, its \emph{unit normal} $n_E\in \mathbb{R}^2$ by
\begin{align*}
    \smash{\ell_E\coloneqq\vert x_j-x_i\vert\,,
    \qquad
    t_E\coloneqq\tfrac{1}{\ell_E}(x_j-x_i)\,,
    \qquad
    n_E\coloneqq(-t_{E,2},t_{E,1})\,.}
\end{align*}
On boundary edges, we take $n_E$ to be the outward unit normal $n|_E$
to $\Omega$.
For each $T\in\mathcal{T}_h$ with $E\subseteq\partial T$, let
$\sigma_{T,E}\in\{-1,1\}$ be the sign for which $\sigma_{T,E}n_E$
is the outward~unit~normal~to~$T$~on~$E$.

To each mesh edge $E\hspace{-0.1em}\in\hspace{-0.1em}\mathcal{E}_h$, we assign an \emph{input feature
vector}  $\boldsymbol{f}_E(\xi)\hspace{-0.1em}\in\hspace{-0.1em}\mathbb{R}^{d_{\mathtt{in}}}$,
where ${d_{\mathtt{in}}\hspace{-0.1em}\in\hspace{-0.1em} \mathbb{N}}$~is~inde\-pendent of the triangulation.
Its components include the scaled edge length, a boundary indicator,
and quantities derived from the normalized discrete noisy image
$\widetilde g_h\in\mathcal{L}^0(\mathcal{T}_h)$ and the rescaled
fidelity parameter $\beta>0$. For fixed $s_{\mathtt{min}}>0$, we set
\begin{align}\label{eq:gnn_input_scaling}
    \smash{s_h\coloneqq\max\!\left\{
        \tfrac{1}{\vert\Omega\vert^{1/2}}\|g_h-\bar g_h\|_\Omega,
        s_{\mathtt{min}}\right\}\,,
    \qquad
    \widetilde g_h\coloneqq\tfrac{1}{s_h}(g_h-\bar g_h)\,,
    \qquad
    \beta\coloneqq\alpha s_h\,.}
\end{align} 

For \hspace{-0.1mm}message \hspace{-0.1mm}passing, \hspace{-0.1mm}we \hspace{-0.1mm}assign \hspace{-0.1mm}an \hspace{-0.1mm}\emph{adjacency \hspace{-0.1mm}feature \hspace{-0.1mm}vector}
\hspace{-0.1mm}$\smash{\boldsymbol{a}_{E,E'}\hspace{-0.15em}\in\hspace{-0.15em}\mathbb{R}^{d_{\mathtt{adj}}}}$, \hspace{-0.1mm}where~\hspace{-0.1mm}${d_{\mathtt{adj}}\hspace{-0.15em}\in\hspace{-0.15em} \mathbb{N}}$,~\hspace{-0.1mm}to~\hspace{-0.1mm}each
ordered pair $(E,E')\in\mathcal{A}_h$, which  encodes the scaled displacement between~the~edge~\mbox{barycenters},
the inner product $(\sigma_{T,E}n_E)\cdot(\sigma_{T,E'}n_{E'})$
of the outward unit normals to their common triangle $T$
on $E$ and $E'$, and half the corresponding local
Crouzeix--Raviart stiffness matrix entry.

As shown in Figure~\ref{fig:primal-dual-gnn}\emph{(a)}, a \emph{shared encoder} $\Phi_{\mathtt{enc}}\colon\hspace{-0.1em}
\mathbb{R}^{d_{\mathtt{in}}}\hspace{-0.1em}\to\hspace{-0.1em}\mathbb{R}^{d_{\mathtt{hid}}}$, where $d_{\mathtt{hid}}\hspace{-0.1em}\in\hspace{-0.1em} \mathbb{N}$,~maps~the~feature vector $\boldsymbol{f}_E(\xi)\hspace{-0.1em}\in\hspace{-0.1em} \mathbb{R}^{d_{\mathtt{in}}}$ of each mesh edge $E\hspace{-0.1em}\in\hspace{-0.1em}\mathcal{E}_h$ to
its initial hidden state
$h_E^{(0)}\hspace{-0.1em}\coloneqq\hspace{-0.1em}\Phi_{\mathtt{enc}}(\boldsymbol{f}_E(\xi))\hspace{-0.1em}\in\hspace{-0.1em} \mathbb{R}^{d_{\mathtt{hid}}}$.\newpage

Then, we apply $L\in\mathbb{N}$ \emph{message-passing layers}
(\textit{cf.}~\cite[Sec.~2]{GilmerSchoenholz2017}):
for $\ell=0,\ldots,L-1$~and~$E\in\mathcal{E}_h$, the \emph{mean incoming
message} $m_E^{(\ell)}\in\mathbb{R}^{d_{\mathtt{hid}}}$ and the
\emph{resulting local state}
$\widehat h_E^{(\ell+1)}\in\mathbb{R}^{d_{\mathtt{hid}}}$ are given by
\begin{align*}
    m_E^{(\ell)}
    \coloneqq \frac{1}{\vert\mathcal{N}_h(E)\vert}
    \sum_{E'\in\mathcal{N}_h(E)}
    \mu_\ell\bigl(h_E^{(\ell)},h_{E'}^{(\ell)},
                   \boldsymbol{a}_{E,E'}\bigr)\,,\qquad
    \widehat h_E^{(\ell+1)}
    \coloneqq h_E^{(\ell)}
    +\psi_\ell\bigl(h_E^{(\ell)},m_E^{(\ell)}\bigr)\,,
\end{align*}
where $\mu_\ell\colon\smash{(\mathbb{R}^{d_{\mathtt{hid}}})^2}
\times\smash{\mathbb{R}^{d_{\mathtt{adj}}}}\to\smash{\mathbb{R}^{d_{\mathtt{hid}}}}$
and $\psi_\ell\colon(\mathbb{R}^{d_{\mathtt{hid}}})^2
\to\mathbb{R}^{d_{\mathtt{hid}}}$ are the learnable message and
update maps of layer $\ell+1$, respectively, whose parameters are
shared across all~edges~and~triangulations.

To incorporate information from the entire mesh, at every fourth
layer $k<L$, we apply a learnable map
$\chi_k\colon\mathbb{R}^{d_{\mathtt{hid}}}\to\mathbb{R}^{d_{\mathtt{hid}}}$
to the mean $\bar h^{(k)}\in\mathbb{R}^{d_{\mathtt{hid}}}$ of the
layer-normalized~local~states. With $\mathtt{LN}_k\colon\mathbb{R}^{d_{\mathrm{hid}}}
\to\mathbb{R}^{d_{\mathrm{hid}}}$ denoting \emph{layer normalization}
across the components of each edge state
(\textit{cf}.\ \cite[Sec.~3]{BaKirosHinton2016}),
this mean and the resulting state
$h_E^{(k)}\in\mathbb{R}^{d_{\mathrm{hid}}}$
of each edge $E\in\mathcal{E}_h$ are given by
\begin{align*}
    \bar h^{(k)}
    \coloneqq \frac{1}{\vert\mathcal{E}_h\vert}
    \sum_{E'\in\mathcal{E}_h}
    \operatorname{\mathtt{LN}}_k\bigl(\widehat h_{E'}^{(k)}\bigr)\,,\qquad
    h_E^{(k)}
    \coloneqq \widehat h_E^{(k)}+\chi_k\bigl(\bar h^{(k)}\bigr)\,.
\end{align*}
At all other layers $k\in\{1,\ldots,L\}$, we set
$\smash{h_E^{(k)}\coloneqq\widehat h_E^{(k)}}$ for all $E\in\mathcal{E}_h$. 

\begin{figure}[H]
    \centering
    \resizebox{\linewidth}{!}{%
        \input{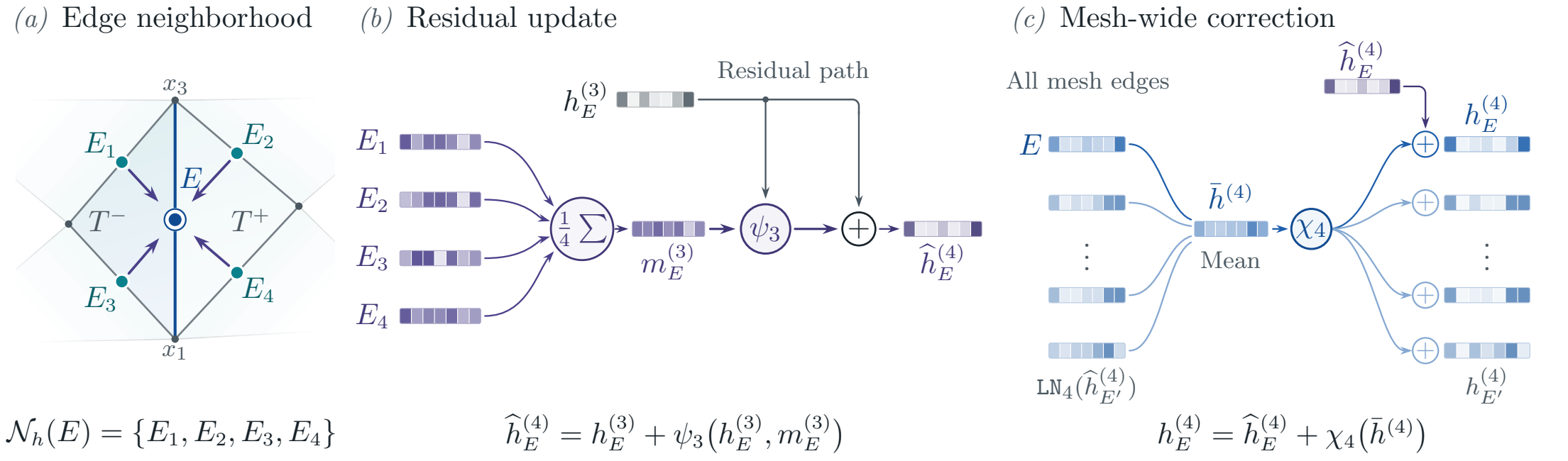}} 
    \caption{\textit{Fourth message-passing layer at the interior
edge~$E$~(\textcolor[rgb]{.0616,.2926,.5698}{$\boldsymbol{\odot}$}) in
Figure~\ref{fig:primal-dual-gnn}.}
The residual update in~\emph{(b)} uses the mean $m_E^{(3)}$ of the four
incoming messages in~\emph{(a)}. In~\emph{(c)}, every edge state receives the same
correction $\chi_4(\bar h^{(4)})$.
Strips show the first~seven~vector~components.}\vspace{-1.75mm}
    \label{fig:message-passing-gnn}
\end{figure}

Figure~\ref{fig:message-passing-gnn} illustrates~both~updates for $k=4$.\vspace{-1.75mm}

Before the final readout, we likewise form the mean
$\smash{\bar h^{(L)}\in\mathbb{R}^{d_{\mathtt{hid}}}}$ of the final edge
states after applying the layer normalization
$\operatorname{\mathtt{LN}}_L\colon\mathbb{R}^{d_{\mathtt{hid}}}
\to\mathbb{R}^{d_{\mathtt{hid}}}$ to each state.
For each mesh edge $E\in\mathcal{E}_h$, we concatenate its
normalized state with this mean to obtain the readout input
\begin{align*}
   \smash{ \widetilde h_E
    \coloneqq\bigl(\operatorname{\mathtt{LN}}_L(h_E^{(L)}),\bar h^{(L)}\bigr)
    \in\mathbb{R}^{2d_{\mathtt{hid}}}\,.}
\end{align*}

On each edge $E\in\mathcal{E}_h$, rescaling the output of the primal
readout $\nu_v\colon\smash{\mathbb{R}^{2d_{\mathtt{hid}}}}\to\mathbb{R}$
according to~\eqref{eq:gnn_input_scaling} gives the barycenter value
$\bar g_h+s_h\,\nu_v(\widetilde h_E)$ of $v_\theta(\xi)\in U_h$.
The dual readout
$\nu_z\colon\mathbb{R}^{2d_{\mathtt{hid}}}\to\mathbb{R}^2$
defines the raw flux $\widehat y_\theta(\xi)\in Z_{h,0}$ by prescribing
its normal component as $\nu_z(\smash{\widetilde h_E})\cdot n_E$ on interior
edges and zero on boundary edges.\enlargethispage{2mm}

Given a raw flux $\widehat y_h\hspace{-0.05em}\in\hspace{-0.05em} Z_{h,0}$, set
$y_h^{(0)}\hspace{-0.05em}\coloneqq\hspace{-0.05em}\widehat y_h$. For each edge $E\hspace{-0.05em}\in\hspace{-0.05em}\mathcal{E}_h$,
let $\omega_E\hspace{-0.05em}\coloneqq\hspace{-0.05em}\bigcup\{T\hspace{-0.05em}\in\hspace{-0.05em} \mathcal{T}_h\mid E\hspace{-0.05em}\subseteq\hspace{-0.05em} \partial T\}$\linebreak be the corresponding edge patch and write
$y_E^{(k)}\coloneqq(y_h^{(k)}\cdot n_E)|_E\in\mathbb{R}$.
For $K\in\mathbb{N}$,~the~mapping\linebreak $P_h^{\smash{(K)}}\colon \hspace{-0.1em}Z_{h,0}\hspace{-0.1em}\to\hspace{-0.1em} K_h(0)$
is defined by the local updates ($k\hspace{-0.1em}=\hspace{-0.1em}0,\ldots,K-1$)~
and~the~\mbox{final}~\mbox{global}~\mbox{rescaling}
\begin{align*}
    y_E^{(k+1)}
    \coloneqq \tfrac{1}{\max\{1,\|\Pi_h y_h^{(k)}\|_{\infty,\omega_E}\}}
    y_E^{(k)}\,,
    \qquad
    P_h^{\smash{(K)}}(\widehat y_h)
    \coloneqq \tfrac{1}{\max\{1,\|\Pi_h y_h^{(K)}\|_{\infty,\Omega}\}}
    y_h^{(K)}\,.
\end{align*}
Finally, setting $y_\theta(\xi)\coloneqq
\smash{P_h^{\smash{(K)}}(\widehat{y}_\theta(\xi))}\in K_h(0)$, we obtain an
admissible primal-dual neural~warm start
$\Phi_\theta(\xi)\coloneqq(v_\theta(\xi),y_\theta(\xi))
\in U_h\times K_h(0)$.
By~\eqref{eq:gnn_input_scaling} and the readout formulas,
adding a constant $c\in\mathbb{R}$ to $g_h$ shifts the primal
prediction $v_\theta(\xi)$ by $c$ and leaves the dual prediction~$y_\theta(\xi)$~unchanged, in agreement with the discrete convex
optimality relations~\eqref{eq:rof_optimality_h}. 

\section{From the primal-dual gap to the Newton residual}
\label{sec:gap_newton_residual}

\hspace{5mm}The prox-based semi-smooth Newton method (SSN) introduced
in~\cite{BartelsKaltenbach2026a,BartelsKaltenbach2026b} was formulated
for glo\-bally continuous element-wise affine primal functions and element-wise
constant~dual~\mbox{vector}~fields. Here, we apply the same proximal reformulation
to the discrete convex 
optimality relations \eqref{eq:rof_optimality_h} and use the resulting method
as a model solver for the  Huber-regularized discrete  TV-minimization problem (\textit{cf}.\ Subsection~\ref{subsec:discrete_primal_dual}).
For the predicted primal-dual~warm~start~${\Phi_\theta(\xi)\in U_h\times K_h(0)}$, for some $\xi\in \mathcal{P}$, we bound the squared
norm of the initial SSN residual in terms of the unregularized
pointwise primal-dual gap loss~\eqref{eq:pointwise_gap_loss} and the Huber
parameter $\varepsilon>0$.

For the following estimates, we fix a discrete problem instance
$\xi=(g_h,\alpha,\mathcal{T}_h)\in\mathcal{P}$ and a Huber parameter
$\varepsilon>0$. To compare the unregularized and the Huber-regularized primal-dual gaps,
we note that $\phi_\varepsilon\leq\vert \cdot\vert$ in 
$\mathbb{R}^d$ and, thus, for every $v_h\in U_h$ and $y_h\in K_h(0)$,
\eqref{eq:rof_primal_h}~and~\eqref{eq:rof_dual_h}~yield
\begin{align}\label{eq:gap_huber_comparison}
    \smash{\eta_{\textup{gap},h,\varepsilon}^2(v_h,y_h)
    \leq \eta_{\textup{gap},h}^2(v_h,y_h)
         +\tfrac{\varepsilon}{2}\|\Pi_h y_h\|_\Omega^2
    \leq \eta_{\textup{gap},h}^2(v_h,y_h)
         +\tfrac{\varepsilon}{2}\vert\Omega\vert\,.}
\end{align}
Combining~\eqref{eq:rof_a_posteriori_h}
and~\eqref{eq:gap_huber_comparison}, we find that the
unregularized pointwise loss \eqref{eq:pointwise_gap_loss} also controls the projected
primal error with respect to the Huber-regularized discrete
solution,~\textit{i.e.},~for~every~$\theta\in\Theta$,
\begin{align*}
   \smash{\|\Pi_h(v_\theta(\xi)-u_h^\varepsilon(\xi))\|_\Omega^2
    \leq \tfrac{2}{\alpha}
    \bigl(\ell_\theta(\xi)+\tfrac{\varepsilon}{2}|\Omega|\bigr)\,.}
\end{align*}

For fixed \emph{proximity parameters} $\gamma_1,\gamma_2>0$, a straightforward
adaptation of the argument in \cite[Eqs.~(3.7)--(3.8)]{BartelsKaltenbach2026a}
shows that a pair
$(u_h^\varepsilon,z_h^\varepsilon)\in U_h\times K_h(0)$~satisfies the discrete optimality
relations~\eqref{eq:rof_optimality_h} if and only if it is a zero
of the \emph{SSN residual}
$\mathtt{F}_h^\varepsilon\colon U_h\times Z_{h,0}\to
(\mathcal{L}^0(\mathcal{T}_h))^d\times\mathcal{L}^0(\mathcal{T}_h)$, for every $(v_h,y_h)\in U_h\times Z_{h,0}$
defined by
\begin{align}\label{eq:prox_newton_residual}
    \mathtt{F}_h^\varepsilon(v_h,y_h)
    \coloneqq
    \begin{bmatrix}
        \nabla_h v_h-
        \operatorname{prox}_{\gamma_1\phi_\varepsilon}
        (\nabla_h v_h+\gamma_1\Pi_h y_h)\\
        \tfrac{\gamma_2}{1+\alpha\gamma_2}
        (\alpha(\Pi_h v_h-g_h)-\operatorname{div}y_h)
    \end{bmatrix}\quad \text{ in }(\mathcal{L}^0(\mathcal{T}_h))^d\times \mathcal{L}^0(\mathcal{T}_h)\,.
\end{align}
Here, the \emph{proximity operator}  $\operatorname{prox}_{\gamma_1\phi_\varepsilon}\colon
\mathbb{R}^d\to\mathbb{R}^d$, for every
$t\in\mathbb{R}^d$, is given via\vspace{-1mm}
\begin{align}\label{eq:ssn_huber_prox}
    \smash{\operatorname{prox}_{\gamma_1\phi_\varepsilon}(t)
    =
   \bigl(1-\tfrac{\gamma_1}
{\max\{\varepsilon+\gamma_1,|t|\}}\bigr)t\,.}
\end{align}
The proximity operator of the fidelity term yields
the factor $\tfrac{\gamma_2}{1+\alpha\gamma_2}$~in~the~second~component.

The Huber-regularized discrete primal-dual gap
\eqref{eq:rof_gap_representation_h} controls the SSN residual~\eqref{eq:prox_newton_residual}.\enlargethispage{2.5mm}

\begin{proposition}[Primal-dual gap bound for the SSN residual]
\label{prop:ssn_residual_gap}
    For every $v_h\hspace{-0.15em}\in\hspace{-0.15em} U_h$~and~${y_h\hspace{-0.15em}\in \hspace{-0.15em}K_h(0)}$, we have that\vspace{-1mm}
    \begin{align}\label{eq:ssn_residual_gap}
        \|\mathtt{F}_h^\varepsilon(v_h,y_h)\|_{\Omega}^2
        \leq C_{\mathtt{SSN}}\,
             \eta_{\textup{gap},h,\varepsilon}^2(v_h,y_h)\,,
    \end{align}
    where
    $\smash{C_{\mathtt{SSN}}\coloneqq
    \max\{\gamma_1,\frac{2\alpha\gamma_2^2}{(1+\alpha\gamma_2)^2}\}
    \leq\max\{\gamma_1,\frac{\gamma_2}{2}\}}$.
\end{proposition}

\begin{proof}
    Using that 
    $\Pi_h y_h+\frac{1}{\gamma_1}(\nabla_h v_h-\operatorname{prox}_{\gamma_1\phi_\varepsilon}
    (\nabla_h v_h+\gamma_1\Pi_h y_h))\in\partial\phi_\varepsilon(\operatorname{prox}_{\gamma_1\phi_\varepsilon}
    (\nabla_h v_h+\gamma_1\Pi_h y_h))$ (\textit{cf.}~\hspace{-0.15mm}\cite[\hspace{-0.15mm}Chap.~\hspace{-0.15mm}II, \hspace{-0.15mm}Eq.~\hspace{-0.15mm}(2.13)]{ET99})
   \hspace{-0.15mm}and \hspace{-0.15mm}the \hspace{-0.15mm}Fenchel--Young \hspace{-0.15mm}inequality \hspace{-0.15mm}at \hspace{-0.15mm}$(\operatorname{prox}_{\gamma_1\phi_\varepsilon}
    (\nabla_h v_h+\gamma_1\Pi_h y_h),\Pi_h y_h)$ (\textit{cf.}~\cite[Chap.~I, proof of Cor.~5.1]{ET99}), we find that a.e.\ in $\Omega$
    \begin{align}\label{prop:ssn_residual_gap.1}
        \begin{aligned} 
        \tfrac{1}{\gamma_1}\vert \nabla_h v_h-\operatorname{prox}_{\gamma_1\phi_\varepsilon}
    (\nabla_h v_h+\gamma_1\Pi_h y_h)\vert^2
        &\leq \phi_\varepsilon(\nabla_h v_h)-\phi_\varepsilon(\operatorname{prox}_{\gamma_1\phi_\varepsilon}
    (\nabla_h v_h+\gamma_1\Pi_h y_h))
             \\&\quad -\Pi_h y_h\cdot(\nabla_h v_h-\operatorname{prox}_{\gamma_1\phi_\varepsilon}
    (\nabla_h v_h+\gamma_1\Pi_h y_h))\\
        &\leq \phi_\varepsilon(\nabla_h v_h)+\phi_\varepsilon^*(\Pi_h y_h)
              -\nabla_h v_h\cdot \Pi_h y_h\,.
              \end{aligned}
    \end{align}
    Finally, integrating~\eqref{prop:ssn_residual_gap.1} and using the discrete
integration-by-parts~formula~\eqref{eq:discrete_integration_by_parts}, by comparing the fidelity
terms in the squared residual norm and the discrete primal-dual gap estimator \eqref{eq:rof_gap_representation_h}, 
we obtain~\eqref{eq:ssn_residual_gap}, where  
the upper bound on $C_{\mathtt{SSN}}$ follows from
$(1+\alpha\gamma_2)^2\geq4\alpha\gamma_2$.
\end{proof}

Consequently, for the predicted primal-dual warm start $\Phi_\theta(\xi)\in U_h\times K_h(0)$, for some $\xi\in \mathcal{P}$, combining
\eqref{eq:ssn_residual_gap} with~\eqref{eq:gap_huber_comparison}, due to \eqref{eq:pointwise_gap_loss}, for~every~$\theta\in\Theta$, we infer that
\begin{align*}
    \smash{\|\mathtt{F}_h^\varepsilon(\Phi_\theta(\xi))\|_\Omega^2
    \leq C_{\mathtt{SSN}}
    \bigl(\ell_\theta(\xi)+\tfrac{\varepsilon}{2}\vert\Omega\vert\bigr)\,,}
\end{align*}
where the choice $(\gamma_1,\gamma_2)=(10,1)$ used in the numerical
experiments gives $C_{\mathtt{SSN}}=10$~for~all~$\alpha>0$.\newpage

To examine the solvability of the first SSN system, let
$(v_h,y_h)\in U_h\times Z_{h,0}$ be arbitrary and set $a_h\coloneqq \nabla_h v_h+\gamma_1\Pi_h y_h\in (\mathcal{L}^0(\mathcal{T}_h))^d$.
A Newton derivative of~\eqref{eq:prox_newton_residual}
(in the sense of~\cite[Def.~2.1]{ChenNashedQi2000}) acts on
$(\delta v_h,\delta y_h)\in U_h\times Z_{h,0}$ as
\begin{align}\label{eq:crrt-J}
    \mathtt{J}_{\mathtt{F}_h^\varepsilon}(v_h,y_h)
    (\delta v_h,\delta y_h)
    \coloneqq
    \begin{bmatrix}
        \nabla_h\delta v_h
        -\mathtt{J}_{\operatorname{prox}_{\gamma_1\phi_\varepsilon}}(a_h)
        (\nabla_h\delta v_h+\gamma_1\Pi_h\delta y_h)\\
        \tfrac{\gamma_2}{1+\alpha\gamma_2}
        (\alpha\Pi_h\delta v_h-\operatorname{div}\delta y_h)
    \end{bmatrix}\,,
\end{align}
where the Newton derivative $\mathtt{J}_{\smash{\operatorname{prox}_{\gamma_1\phi_\varepsilon}}}(a_h)\in (\mathcal{L}^0(\mathcal{T}_h))^{d\times d}$ is 
specified in~\eqref{eq:crrt-B} of Appendix~\ref{app:newton_regularity}.

The following two-dimensional example shows that the linear
system for the first (unstabilized) SSN update direction can
remain inconsistent along a sequence of admissible primal-dual
warm starts for which the unregularized discrete primal-dual
gap, the Huber-regularized discrete primal-dual gap, and the
SSN residual norm all tend to zero.\enlargethispage{5mm}

\begin{proposition}[A two-triangle counterexample]
\label{prop:gap-no-newton}
    Fix $\alpha,\varepsilon,\gamma_1,\gamma_2>0$ and let
$\mathcal{T}_h=\{T_-,T_+\}$ be the triangulation of
$\Omega=(0,1)^2$ with interior edge
$E\coloneqq\{(x_1,x_2)\in\overline{\Omega}\mid x_1=x_2\}$~and~$T_-$~below~$E$.\linebreak
Then, there exist a nonconstant discrete image
$g_h\hspace{-0.1em}\in\hspace{-0.1em}\mathcal{L}^0(\mathcal{T}_h)$, an admissible~discrete~flux~${z_h^\varepsilon\hspace{-0.1em}\in\hspace{-0.1em} K_h(0)}$, and a family
$\{v_h^\eta\}_{\eta>0}\subseteq U_h$ such that
    \begin{align}\label{eq:ssn_counterexample_limits}
        \eta_{\textup{gap},h}^2(v_h^\eta,z_h^\varepsilon)
        =\eta_{\textup{gap},h,\varepsilon}^2(v_h^\eta,z_h^\varepsilon)\to0\,,
        \qquad
        \|\mathtt{F}_h^\varepsilon(v_h^\eta,z_h^\varepsilon)\|_\Omega^2\to0
        \qquad(\eta\to0)\,.
    \end{align}
    For every $\eta>0$, the SSN residual $\mathtt{F}_h^\varepsilon\colon U_h\times Z_{h,0}\to (\mathcal{L}^0(\mathcal{T}_h))^2\times \mathcal{L}^0(\mathcal{T}_h) $ is
    differentiable~at~$(v_h^\eta,z_h^\varepsilon)$ and there exists no update direction $(\delta v_h,\delta y_h)\in U_h\times Z_{h,0}$ solving
    the SSN system
    \begin{align}\label{eq:ssn_counterexample_step}
        \mathtt{J}_{\mathtt{F}_h^\varepsilon}(v_h^\eta,z_h^\varepsilon)(\delta v_h,\delta y_h)
        =-\mathtt{F}_h^\varepsilon(v_h^\eta,z_h^\varepsilon)\quad \text{ in }(\mathcal{L}^0(\mathcal{T}_h))^2\times \mathcal{L}^0(\mathcal{T}_h)\,.
    \end{align} 
\end{proposition}

\begin{figure}[!htbp]
    \centering
    \setlength{\abovecaptionskip}{3pt}
\begingroup%
\providecommand{\TVPanelFont}{\normalfont\rmfamily\fontsize{9}{11}\selectfont}%
\ifdefined\TVPanelBox\else\newsavebox{\TVPanelBox}\fi%
\begin{lrbox}{\TVPanelBox}%
\begingroup%
\rmfamily%
\definecolor{ssnDenim}{rgb}{.08,.38,.74}%
\definecolor{ssnShamrock}{rgb}{0,.62,.38}%
\definecolor{ssnByzantium}{rgb}{.44,.16,.39}%
\definecolor{ssnInk}{rgb}{.12,.15,.17}%
\definecolor{ssnGrey}{rgb}{.35,.39,.41}%
\colorlet{ssnBlue}{ssnDenim!80!black}%
\colorlet{ssnGreen}{ssnShamrock!67!black}%
\colorlet{ssnPlum}{ssnByzantium!91!black}%
\colorlet{ssnGrid}{ssnGrey!23!white}%
\begin{tikzpicture}[
    x=1cm,y=1cm,line cap=round,line join=round,
    every node/.style={inner sep=0pt,outer sep=0pt,text=ssnInk,
        font=\rmfamily\fontsize{10}{12}\selectfont},
    small/.style={font=\rmfamily\fontsize{9}{11}\selectfont},
    number/.style={font=\rmfamily\fontsize{9}{11}\selectfont,text=ssnGrey},
    construction/.style={line width=.43pt,dash pattern=on 1.65pt off 1.85pt},
    axis/.style={draw=ssnGrey!80!white,line width=.56pt},
    axis arrow/.style={axis,-{Stealth[length=1.5mm,width=1.02mm]}},
    plus tangent/.style={draw=ssnBlue,line width=1.00pt},
    minus tangent/.style={draw=ssnPlum,line width=1.07pt}
]
    \path[use as bounding box] (0,0) rectangle (14.52,2.67);
    \newcommand{\ssnPlusPoint}[1]{%
        \filldraw[fill=ssnBlue,draw=white,line width=.54pt] (#1) circle[radius=2.24pt];}
    \newcommand{\ssnMinusPoint}[1]{%
        \path[draw=white,fill=ssnPlum,line width=.54pt]
            ($(#1)+(0,2.92pt)$)--($(#1)+(2.92pt,0)$)--%
            ($(#1)+(0,-2.92pt)$)--($(#1)+(-2.92pt,0)$)--cycle;}

    \coordinate (sw) at (.25,1.48);
    \coordinate (se) at ($(sw)+(2.36,-.64)$);
    \coordinate (nw) at ($(sw)+(1.60,.79)$);
    \coordinate (ne) at ($(se)+(1.60,.79)$);
    \coordinate (edgeMid) at ($(sw)!.5!(ne)$);
    \coordinate (low) at ($(sw)+(0,-.875)$);
    \coordinate (high) at ($(ne)+(0,.875)$);

    \path[fill=ssnGrey!5!white] (sw)--(se)--(ne)--(nw)--cycle;
    \draw[construction,ssnGrey!66!white] (sw)--(se)--(ne);
    \path[draw=ssnBlue!71!white,fill=ssnDenim!12!white,line width=.66pt]
        (sw)--(nw)--(ne)--cycle;
    \draw[ssnBlue,line width=.90pt] (sw)--(ne);
    \draw[construction,ssnGrey!62!white] (sw)--(low) (ne)--(high);

    \foreach \k in {0,...,15}{
        \pgfmathsetmacro{\ta}{\k/16}
        \pgfmathsetmacro{\tb}{(\k+1)/16}
        \pgfmathsetmacro{\shadeLow}{10+13*(\k+.5)/16}
        \pgfmathsetmacro{\shadeHigh}{23+23*(\k+.5)/16}
        \path[draw=ssnByzantium!\shadeLow!white,fill=ssnByzantium!\shadeLow!white,line width=.14pt]
            ($(low)!\ta!(edgeMid)$)--($(low)!\tb!(edgeMid)$)--
            ($(low)!\tb!(se)$)--($(low)!\ta!(se)$)--cycle;
        \path[draw=ssnByzantium!\shadeHigh!white,fill=ssnByzantium!\shadeHigh!white,line width=.14pt]
            ($(edgeMid)!\ta!(high)$)--($(edgeMid)!\tb!(high)$)--
            ($(se)!\tb!(high)$)--($(se)!\ta!(high)$)--cycle;
    }
    \foreach \u in {.25,.50,.75}{
        \draw[ssnPlum!37!white,line width=.32pt]
            ($(low)!\u!(edgeMid)$)--($(low)!\u!(se)$)
            ($(edgeMid)!\u!(high)$)--($(se)!\u!(high)$);
    }
    \draw[ssnPlum!51!white,line width=.47pt] (edgeMid)--(se);
    \draw[ssnPlum!82!white,line width=.75pt] (low)--(se)--(high);
    \draw[ssnPlum,line width=1.05pt] (low)--(high);
    \filldraw[fill=white,draw=ssnInk,line width=.70pt] (edgeMid) circle[radius=2.1pt];
    \node[text=ssnBlue] at (1.74,1.91) {$T_+$};
    \node[text=ssnPlum] at (2.74,1.43) {$T_-$};
    \node[small,text=ssnGrey,anchor=south] at (1.15,1.59) {$E$};
    \node[small,text=ssnPlum,anchor=base] at (.28,.14) {$-1$};
    \node[small,text=ssnPlum,anchor=west] at ($(high)+(.105,0)$) {$1$};
    \node[small,text=ssnGrey,anchor=base east] at (4.21,.14) {$v_h^\eta=u_h^\varepsilon+\eta r_h$};

    \def\ssnSample{.75}
    \pgfmathsetmacro{\ssnAngle}{atan(\ssnSample)}
    \pgfmathsetmacro{\ssnLength}{sqrt(1+\ssnSample*\ssnSample)}
    \coordinate (O) at (5.18,.58);
    \def\ssnRadius{2.015}
    \coordinate (Q) at ($(O)+(0:\ssnRadius)$);
    \coordinate (D) at ($(O)+(\ssnAngle:\ssnRadius)$);
    \coordinate (S) at ($(O)+(0:{\ssnRadius*\ssnLength})$);

    \path[fill=ssnDenim!4!white] (O)--(Q)
        arc[start angle=0,end angle=90,radius=\ssnRadius cm]--cycle;
    \draw[ssnGrey!65!white,line width=.74pt]
        (Q) arc[start angle=0,end angle=90,radius=\ssnRadius cm];
    \draw[ssnPlum!50!white,construction] (O)--(D);
    \draw[plus tangent] (Q)--($(Q)+(0,1.62)$);
    \draw[minus tangent] ($(D)+({\ssnAngle+90}:.515)$)--(S);
    \draw[ssnGrey!75!white,line width=.45pt]
        ($(D)+({\ssnAngle+180}:.16)$)--
        ($(D)+({\ssnAngle+180}:.16)+({\ssnAngle-90}:.16)$)--
        ($(D)+({\ssnAngle-90}:.16)$);
    \coordinate (crossing) at ($(Q)+(0,{\ssnRadius*\ssnSample/(1+\ssnLength)})$);
    \filldraw[fill=ssnInk,draw=white,line width=.54pt] (crossing) circle[radius=1.94pt];
    \draw[axis arrow] ($(O)+(-.11,0)$)--(9.17,.58);
    \draw[ssnShamrock!29!white,line width=2.55pt] (Q)--(S);
    \draw[ssnGreen,line width=.72pt] (Q)--(S);
    \fill[ssnGrey] (O) circle[radius=1.0pt];
    \filldraw[fill=white,draw=ssnPlum,line width=.78pt] (D) circle[radius=1.84pt];
    \ssnPlusPoint{Q}
    \ssnMinusPoint{S}
    \node[small,text=ssnPlum,anchor=east] at ($(D)+(-.425,.060)$)
        {$\left.\tfrac{a_h^\eta}{|a_h^\eta|}\right|_{T_-}$};
    \node[small,text=ssnBlue,anchor=south east] at ($(Q)+(-.18,.13)$) {$\Pi_h z_h^\varepsilon$};
    \node[small,text=ssnGrey,anchor=south east] at (9.16,.745)
        {$\mathbb R\,\Pi_h z_h^\varepsilon$};
    \node[small,text=ssnPlum,anchor=base] at (6.483,2.35) {$T_-$};
    \node[small,text=ssnBlue,anchor=base] at (7.195,2.35) {$T_+$};
    \node[small,text=ssnGreen,anchor=base] at (8.57,2.28) {$t=\tfrac{3}{4}$};
    \node[small,text=ssnBlue,anchor=base] at ($(Q)+(-.28,-.44)$) {$\tau=0$};
    \node[small,text=ssnPlum,anchor=base] at ($(S)+(.32,-.44)$) {$\tau=\tfrac{1}{4}$};

    \begin{scope}[shift={(10.16,.58)},x=2.55cm,y=1.99cm]
        \path[fill=ssnByzantium!5!white]
            (0,0)--plot[domain=0:1.5,samples=60,smooth]
            (\x,{sqrt(1+\x*\x)-1})--(1.5,0)--cycle;
        \foreach \y/\tick in {.25/{\tfrac{1}{4}},.50/{\tfrac{1}{2}},.75/{\tfrac{3}{4}}}{
            \draw[ssnGrid,line width=.34pt] (0,\y)--(1.50,\y);
            \node[number,anchor=east] at (-.049,\y) {$\tick$};
        }
        \draw[axis arrow] (0,-.036)--(0,1.018);
        \draw[axis arrow] (0,0)--(1.61,0);
        \node[small,anchor=east] at (-.05,.986) {$\tau$};
        \node[small,anchor=west] at (1.643,0) {$t$};
        \foreach \x/\tick in {0/{0},1.5/{\tfrac{3}{2}}}{
            \draw[axis] (\x,0)--(\x,-.032);
            \node[number,anchor=base] at (\x,-.221106) {$\tick$};
        }
        \draw[ssnPlum,line width=1.14pt]
            plot[domain=0:1.5,samples=60,smooth] (\x,{sqrt(1+\x*\x)-1});
        \draw[ssnBlue,line width=1.01pt] (0,0)--(1.50,0);
        \draw[ssnShamrock!29!white,line width=2.55pt] (\ssnSample,0)--(\ssnSample,{\ssnLength-1});
        \draw[ssnGreen,line width=.72pt] (\ssnSample,-.036)--(\ssnSample,{\ssnLength-1});
        \coordinate (samplePlus) at (\ssnSample,0);
        \coordinate (sampleMinus) at (\ssnSample,{\ssnLength-1});
        \ssnPlusPoint{samplePlus}
        \ssnMinusPoint{sampleMinus}
        \filldraw[draw=ssnInk,fill=white,line width=.64pt] (0,0) circle[radius=1.48pt];
        \node[small,text=ssnGreen,anchor=base] at (\ssnSample,-.221106) {$\tfrac{3}{4}$};
        \node[small,text=ssnBlue,anchor=south east] at (1.47,.049) {$T_+{:}\,\tau=0$};
        \node[small,text=ssnPlum,anchor=west] at (.045,.625) {$T_-{:}\,\tau=\sqrt{1+t^2}-1$};
        \node[small,text=ssnGrey,anchor=west] at (.061,.919)
            {$t=\tfrac{\sqrt{2}\,\eta}{\sqrt{2}\,m+\gamma_1}$};
    \end{scope}
\end{tikzpicture}%
\endgroup%
\end{lrbox}%
\begin{tikzpicture}[x=\linewidth,y=1pt,inner sep=0pt,outer sep=0pt,
    panel title/.style={anchor=base,font=\TVPanelFont,text=black!93}]
    \node[anchor=north west] at (0,0)
        {\makebox[\linewidth][c]{\resizebox{\linewidth}{!}{\usebox{\TVPanelBox}}}};
    \node[panel title] at (.1536,5.9)
        {{\color[RGB]{78,89,96}\itshape(a)}\hspace{.42em}Primal perturbation $r_h$};
    \node[panel title] at (.4862,5.9)
        {{\color[RGB]{78,89,96}\itshape(b)}\hspace{.42em}Tangent constraints};
    \node[panel title] at (.8313,5.9)
        {{\color[RGB]{78,89,96}\itshape(c)}\hspace{.42em}Required values of $\tau$};
\end{tikzpicture}%
\endgroup%
    \caption[Inconsistency of the first SSN system.]{%
    \textit{Inconsistency of the first SSN system.}
    Both tangents in~\emph{(b)} would have to contain
    $(1+\tau)\Pi_h z_h^\varepsilon$.
    As~\emph{(c)} shows, the values of $\tau$ required on
    $T_+$~(\tikz[baseline=-.5ex]{%
        \color[rgb]{.064,.304,.592}
        \fill (0,0) circle[radius=2pt];})
    and~$T_-$~(\tikz[baseline=-.5ex]{%
        \color[rgb]{.4004,.1456,.3549}
        \fill (0,2.6pt)--(2.6pt,0)--(0,-2.6pt)--(-2.6pt,0)--cycle;})
    differ for~$t>0$.}
    \label{fig:ssn_two_triangles}
\end{figure}
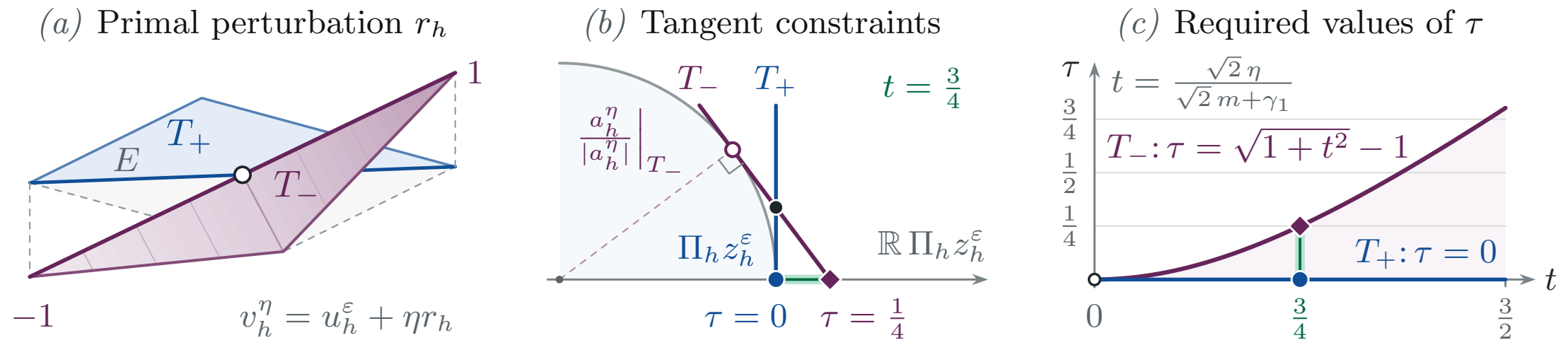

\begin{proof}
    To begin with, we choose
    $m>\smash{\frac{\varepsilon}{\sqrt{2}}}$.  
    Next, let $u_h^\varepsilon,r_h\in U_h$~and $z_h^\varepsilon\in  Z_{h,0}$, respectively,\linebreak for a.e.\ $x=(x_1,x_2)\in \Omega$, be defined by
    \begin{align*}
    u_h^\varepsilon(x)\coloneqq m(x_2\hspace{-0.1em}-\hspace{-0.1em}x_1)\,,\quad
        z_h^\varepsilon(x)\coloneqq\tfrac{3}{\sqrt{2}}\begin{cases}
            x\hspace{-0.1em}-\hspace{-0.1em}(1,0)&\text{if }x\in T_-\,,\\
            (0,1)\hspace{-0.1em}-\hspace{-0.1em}x&\text{if }x\in T_+\,,
        \end{cases}\quad
        r_h(x)\coloneqq
        \begin{cases}
            x_1\hspace{-0.1em}+\hspace{-0.1em}x_2\hspace{-0.1em}-\hspace{-0.1em}1&\text{if }x\in T_-\,,\\
            0&\text{if }x\in T_+\,,
        \end{cases}
    \end{align*} 
    and set $g_h\coloneqq\Pi_h u_h^\varepsilon-\frac{1}{\alpha}\operatorname{div}z_h^\varepsilon
\in\mathcal{L}^0(\mathcal{T}_h)$, \textit{i.e.},
$g_h=\pm(\tfrac{m}{3}+\tfrac{3\sqrt{2}}{\alpha})$ in $T_\pm$.
Since $\Pi_h z_h^\varepsilon=\smash{\frac{\nabla_h u_h^\varepsilon}{|\nabla_h u_h^\varepsilon|}}$~a.e.~in $\Omega$
and $|\nabla_h u_h^\varepsilon|\hspace{-0.1em}=\hspace{-0.1em}\sqrt{2}m\hspace{-0.1em}>\hspace{-0.1em}\varepsilon$ a.e.\ in $\Omega$, the discrete convex optimality
relations~\eqref{eq:rof_optimality_h} are satisfied by $(u_h^\varepsilon,z_h^\varepsilon)\in U_h\times K_h(0)$ both in the unregularized and the Huber-regularized case, \textit{i.e.}, we have that 
$\eta_{\textup{gap},h}^2(u_h^\varepsilon,z_h^\varepsilon)
=\eta_{\textup{gap},h,\varepsilon}^2(u_h^\varepsilon,z_h^\varepsilon)=0$. 
    Consequently, setting~$\{v_h^\eta\}_{\eta>0}\coloneqq \{u_h^\varepsilon+\eta r_h\}_{\eta>0}\subseteq U_h$,  since $|\Pi_h z_h^\varepsilon|=1$ a.e.\ in $\Omega$, $|\nabla_h v_h^\eta|\geq\sqrt{2}m>\varepsilon$  (as $\nabla_h u_h^\varepsilon\perp \nabla_h r_h$) a.e.\ in $\Omega$, and $v_h^\eta\to u_h^\varepsilon$~in~$U_h$~${(\eta\to 0)}$,\linebreak we obtain $\eta_{\textup{gap},h}^2(v_h^\eta,z_h^\varepsilon) \hspace{-0.15em}=\hspace{-0.15em}\eta_{\textup{gap},h,\varepsilon}^2(v_h^\eta,z_h^\varepsilon)\hspace{-0.15em}\to\hspace{-0.15em} 0$ $(\eta\hspace{-0.15em}\to\hspace{-0.15em} 0)$ and, due~to~\eqref{eq:ssn_residual_gap}, $\|\mathtt{F}_h^\varepsilon(v_h^\eta,z_h^\varepsilon)\|_\Omega^2\hspace{-0.15em}\to\hspace{-0.15em} 0$~${(\eta\hspace{-0.15em}\to\hspace{-0.15em} 0)}$.
    
    Next, we set $a_h^\eta\coloneqq\nabla_h v_h^\eta+\gamma_1\Pi_h z_h^\varepsilon\in (\mathcal{L}^0(\mathcal{T}_h))^2$. Since
$|a_h^\eta|\geq a_h^\eta\cdot\Pi_h z_h^\varepsilon=\sqrt{2}m+\gamma_1>\gamma_1+\varepsilon$~a.e.\ on $\Omega$, due to  \eqref{eq:ssn_huber_prox}, the SSN residual $\mathtt{F}_h^\varepsilon\colon U_h\times Z_{h,0}\to (\mathcal{L}^0(\mathcal{T}_h))^2\times \mathcal{L}^0(\mathcal{T}_h) $ is~differentiable~at~$(v_h^\eta,z_h^\varepsilon)$. Since $\mathcal{E}_h^{\mathrm{int}}=\{E\}$, any SSN update direction
satisfies $\delta y_h=\tau z_h^\varepsilon$ for some $\tau\in\mathbb R$. Testing the first SSN system with $a_h^\eta\in (\mathcal{L}^0(\mathcal{T}_h))^2$ and using that, by~\eqref{eq:crrt-B},
$\mathtt{J}_{\smash{\operatorname{prox}_{\gamma_1\phi_\varepsilon}}}
(a_h^\eta)$ is symmetric~and~fixes~$a_h^\eta$, we obtain $|a_h^\eta|=a_h^\eta\cdot\Pi_h(z_h^\varepsilon+\delta y_h)
=(1+\tau)(\sqrt{2}m+\gamma_1)$ a.e.\ in~$\Omega$. This is impossible for $\eta>0$, since the identity on $T_+$
forces $\tau=0$, whereas the orthogonal perturbation
$\eta(1,1)$~on~$T_-$~forces~$\tau>0$ 
(\textit{cf}.~Figure~\ref{fig:ssn_two_triangles}).
\end{proof}\vspace{-2.5mm}

\newpage

\section{Numerical experiments}
\label{sec:numerical-experiments}\vspace{-0.5mm}

\hspace{5mm}In this section, we train the edge-based graph neural
network from Section~\ref{sec:edge_gnn} by minimizing the empirical counterpart of
the normalized primal-dual gap loss~\eqref{eq:normalized_gap_loss} over~the~set~$\Theta\subseteq\mathbb{R}^p$,~$p\in \mathbb{N}$, of trainable parameters (\textit{cf.}~Subsection~\ref{sec:warm_start_operators}).
For the resulting trainable parameter $\theta\in\Theta$, we first assess the quality
of the predicted primal-dual warm starts
$\Phi_\theta(\xi)=(v_\theta(\xi),y_\theta(\xi))\in U_h\times K_h(0)$
for discrete test instances $\xi=(g_h,\alpha,\mathcal{T}_h)$ from
the parameter space $\mathcal{P}$ defined in~\eqref{eq:problem_parameter_space}.~Then,~we~test whether these primal-dual warm starts reduce the number
of iterations and the total~computation\-al time for solving the
Huber-regularized~\mbox{discrete}~\mbox{TV-minimization}~\mbox{problem}~(\textit{cf.}~\mbox{Subsection}~\ref{subsec:discrete_primal_dual}). 

In doing so, in all tables comparing initializations, boldface indicates
the lowest reported median primal-dual gap, solver iteration
count, or computation time~for~each~resolution~and~solver.\vspace{-1mm}

\subsection{Experimental setup}
\label{sec:experiment-setup}\vspace{-0.5mm}

\hspace{5mm}To begin with, we describe how we generate the discrete problem
instances $\xi=(g_h,\alpha,\mathcal{T}_h)\in\mathcal{P}$
(\textit{cf}.\ Subsection~\ref{sec:problem_instances}).
For each resolution $n\in\mathbb{N}$, we partition $\Omega=(0,1)^2$
into $n^2$ congruent squares of side length $\frac{1}{n}$.
For the \emph{structured triangulation} $\mathcal{T}_h$, we split
each square along the diagonal joining its lower left and upper
right vertices. For a \emph{perturbed triangulation} $\mathcal{T}_h$,
we choose the diagonal of each square independently and uniformly
at random. Then, we displace the interior
vertices by independent random vectors uniformly distributed
on $[-0.15\frac{1}{n},0.15\frac{1}{n}]^2$.~In~both~cases, $\mathcal{T}_h$ has $n_c=(n+1)^2$ vertices and
$m_c=2n^2$ elements, where $c=c(\mathcal{T}_h)$ denotes its
connectivity.

\begin{figure}[htbp]
    \centering
    \includegraphics[width=.24\linewidth]{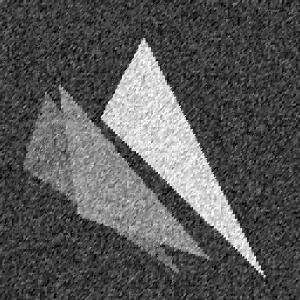}\qquad
    \includegraphics[width=.24\linewidth]{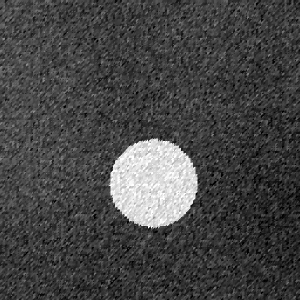}\qquad
    \includegraphics[width=.24\linewidth]{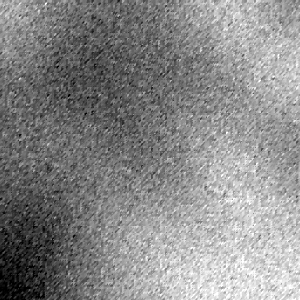}
    \caption{Noisy synthetic images generated from
$\widehat{g}_1$ \emph{(left)},
$\widehat{g}_1+w\widehat{g}_2$ \emph{(center)}, and
$\widehat{g}_2$ \emph{(right)} on the structured
triangulation with $n=128$.}\vspace{-1.5mm}
    \label{fig:noisy_img}
\end{figure}

For the noise-free image $\widehat{g}\in BV(\Omega)\cap L^\infty(\Omega)$,
we choose with equal probability $\widehat{g}_1$, $\widehat{g}_2$,~or~$\widehat{g}_1+w\widehat{g}_2$ in $BV(\Omega)\cap L^\infty(\Omega)$, where $w\sim\mathcal{U}([0.2,0.6])$.
Here, $\widehat{g}_1\colon\Omega\to[0,1]$ is a piecewise constant
image obtained by superimposing one to~five~disks,~rectangles,
or triangles on a constant background, and
$\widehat{g}_2\colon\Omega\to\mathbb{R}$ is a random cosine
polynomial of degree at most five~in~each~variable~(\textit{cf}.~Figure~\ref{fig:noisy_img}).

We independently draw the \emph{offset} $b\sim\mathcal{U}([-1,1])$,
the \emph{contrast} $a\sim\mathcal{U}([0.5,2])$, the \emph{noise parameter}
$\sigma\sim\mathcal{U}([0.02,0.2])$, and the fidelity parameter  $\alpha\sim\mathcal{U}_{\log}([50,500])$.~Then,~for~each~of~the above triangulations $\mathcal{T}_h$, 
the discrete noisy image $g_h\in\mathcal{L}^0(\mathcal{T}_h)$, for every $T\in \mathcal{T}_h$,~is~defined~by 
\[
    g_h|_T\coloneqq b+a(\widehat{g}(x_T)+\sigma Z_T)\,,
\]
where $x_T\in T$ denotes the barycenter of $T$ and 
$Z\coloneqq(Z_T)_{T\in\mathcal{T}_h}\sim\mathcal{N}(0,\mathbbone_{m_c})$ a noise vector.\vspace{-1mm}\enlargethispage{2mm}

On each triangulation $\mathcal{T}_h$ specified below, we draw
independent pairs $({g_h,\alpha)\hspace{-0.15em}\in\hspace{-0.15em}\mathcal{L}^0(\mathcal{T}_h)
\hspace{-0.15em}\times\hspace{-0.15em}[50,500]}$ as above. To exclude nearly constant images,
we redraw $(g_h,\alpha)\in \mathcal{L}^0(\mathcal{T}_h)
\times [50,500]$ if $s_h<10^{-3}$, with $s_h$ defined
in~\eqref{eq:gnn_input_scaling} for $s_{\mathtt{min}}=10^{-12}$.
We~use~the~following~three~data~sets:
\begin{itemize}[noitemsep,topsep=2pt,leftmargin=*]
    \item \emph{Training ($4\,000$ instances).}
    For each $n\in\{32,64\}$, we use $1\,000$ instances on the
    structured triangulation and $1\,000$ on a fixed perturbed
    triangulation.
    \item \emph{Validation ($600$ instances).}
    We use $200$ instances on each of the structured triangulations
    at $n=64,128$ and $200$ on a second perturbed triangulation
    at $n=64$.
    \item \emph{Testing ($800$ instances).}
    For each $n\in\{64,128\}$, we use $200$ instances on the
    structured triangulation and $200$ on a previously unused
    perturbed triangulation.
\end{itemize}

For the edge-based graph neural network $\Phi_\theta\colon\mathcal{P}\to
\bigcup_{\mathcal{T}_h\in\mathbb{T}}(U_h\times K_h(0))$ from Section~\ref{sec:edge_gnn},~we~use
$L=12$ message-passing layers and set
$(d_{\mathtt{in}},d_{\mathtt{adj}},d_{\mathtt{hid}})\coloneqq(15,4,64)$,
yielding $p=341\,507$ trainable parameters.
For the feasibility map $P_h^{\smash{(K)}}\colon Z_{h,0}\to K_h(0)$
introduced in Section~\ref{sec:edge_gnn}, we set $K=3$.

We train the network in single precision using
\textsf{PyTorch}~2.13.0+xpu~(\textit{cf}.\ \cite{PaszkeEtAl2019})
on the integrated \textsf{Intel Arc Graphics} GPU of an
\textsf{Intel Core Ultra 9 185H} processor.
We use 64-bit \textsf{Python}~3.14.7 on \textsf{Windows} and
set the random seed to $0$ in both
\textsf{NumPy}~2.5.2~(\textit{cf}.\ \cite{HarrisEtAl2020})~and~\mbox{\textsf{PyTorch}}.~In~each~epoch, we shuffle the fixed training instances separately
on each of the four triangulations and group them into batches
of eight. Then, we process the resulting $500$ batches~in~random~order.

We minimize the empirical counterpart of the normalized primal-dual
gap loss~\eqref{eq:normalized_gap_loss} using the
\textsf{AdamW}~\hspace{-0.1mm}optimizer~\hspace{-0.1mm}(\textit{cf}.\ \hspace{-0.1mm}\cite{LoshchilovHutter2019}) \hspace{-0.1mm}over \hspace{-0.1mm}$200$ \hspace{-0.1mm}epochs,
\hspace{-0.1mm}with \hspace{-0.1mm}weight \hspace{-0.1mm}decay \hspace{-0.1mm}$10^{-4}$~\hspace{-0.1mm}and~\hspace{-0.1mm}\mbox{gradient}~\hspace{-0.1mm}norm~\hspace{-0.1mm}\mbox{clipping}~\hspace{-0.1mm}at~\hspace{-0.1mm}$1$. The learning rate increases linearly to $10^{-3}$ over the first
three epochs and, subsequently, decays towards $2\cdot10^{-5}$
according to a cosine schedule (\textit{cf.}~\cite{loshchilov2017}).
After each epoch, we evaluate the empirical loss on the validation
set. For all subsequent experiments, we use the parameters
$\theta\in\Theta$ from epoch~$172$, at which the validation loss
attains its minimum of $0.04285$.

\subsection{Accuracy of the predicted warm starts}
\label{sec:exp_accuracy}

\hspace{5mm}With the trained parameters $\theta\in\Theta$ fixed,
we compare, for each discrete problem instance~$\xi\in\mathcal{P}$,
the primal-dual gap \eqref{eq:rof_gap_h} of the predicted primal-dual warm start
$\Phi_\theta(\xi)\in U_h\times K_h(0)$ with that of the constant
initialization $(\bar{g}_h,0)\in U_h\times K_h(0)$ (\textit{cf}.\ \eqref{eq:cold_start_gap}).
To this end, we report the median of the normalized primal-dual
gap $\frac{\ell_\theta(\xi)}{\ell_{\textup{mean}}(\xi)}$
(\textit{cf.}~\eqref{eq:normalized_gap_loss}) over each group
of discrete problem instances.

\subsubsection{Mesh resolution and geometry}
\label{sec:exp_mesh}

\hspace{5mm}At each of the $19$ resolutions $n\in\{20,26,\ldots,128\}$,
we consider the structured triangulation~and one perturbed
triangulation. On each of these triangulations $\mathcal{T}_h\in\mathbb{T}$,
we use the same $200$ noise-free images
$\widehat{g}\colon\Omega\to\mathbb{R}$ with their respective
parameters $b\in[-1,1]$, $a\in[0.5,2]$, $\sigma\in[0.02,0.2]$,
and $\alpha\in[50,500]$, drawing an independent noise vector
$Z=(Z_T)_{T\in\mathcal{T}_h}\in\mathbb{R}^{m_c}$ for each image.

\begin{figure}[htbp]
    \centering
    \includegraphics[width=\textwidth]{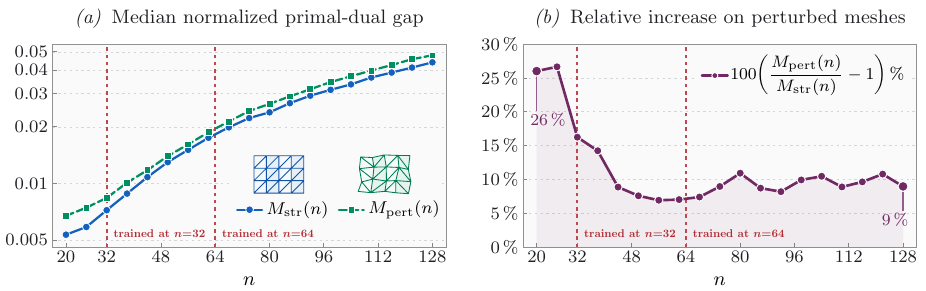}
    \caption[Dependence of the normalized primal-dual gap on mesh
resolution and geometry.]{%
\textit{(a)} Median normalized primal-dual gaps
$M_{\textup{str}}(n)$~(\textcolor[HTML]{1461BD}{$\bullet$})
and $M_{\textup{pert}}(n)$~(\textcolor[HTML]{008F60}{$\scriptstyle\blacksquare$}).
\textit{(b)} Percentage increase
$100\bigl(\tfrac{M_{\textup{pert}}(n)}{M_{\textup{str}}(n)}-1\bigr)\,\%$.
The dashed red lines mark the training resolutions.}
    \label{fig:exp_mesh}
\end{figure}

For \hspace{-0.1mm}each \hspace{-0.1mm}resolution \hspace{-0.1mm}$n\hspace{-0.15em}\in\hspace{-0.15em}\{20,26,\ldots,128\}$, \hspace{-0.1mm}let \hspace{-0.1mm}$M_{\textup{str}}(n)$ \hspace{-0.1mm}and
\hspace{-0.1mm}$M_{\textup{pert}}(n)$ \hspace{-0.1mm}denote \hspace{-0.1mm}the \hspace{-0.1mm}medians~\hspace{-0.1mm}of~\hspace{-0.1mm}the~\hspace{-0.1mm}nor\-malized
primal-dual gap $\frac{\ell_\theta(\xi_i)}{\ell_{\textup{mean}}(\xi_i)}$
over the discrete problem instances $\xi_i\hspace{-0.1em}\in\hspace{-0.1em}\mathcal{P}$,~$i\hspace{-0.1em}=\hspace{-0.1em}1,\ldots,N$,~${N\hspace{-0.1em}=\hspace{-0.1em}200}$,\linebreak
on the structured and perturbed triangulations, respectively.
As shown in Figure~\ref{fig:exp_mesh}\textit{(a)},
$M_{\textup{str}}(n)$ rises from $0.00535$ to $0.04401$ and
$M_{\textup{pert}}(n)$ from $0.00674$ to $0.04796$~as~$n$~\mbox{increases}~from~$20$~to~$128$.
The relative increase $\frac{M_{\textup{pert}}(n)}{M_{\textup{str}}(n)}-1$
shown in Figure~\ref{fig:exp_mesh}\textit{(b)} is positive
throughout, with values of approximately $26\%$ at $n=20$
and $9\%$ at $n=128$.

\subsubsection{Transfer to natural images}\vspace{-0.5mm}
\label{sec:exp_set12}

\hspace{5mm}We test how well the edge-based graph
network trained on synthetic images generalizes to the twelve
grayscale images of \textsf{Set12}~(\textit{cf}.\ \cite{zhang2017}).
For each image, let $\widehat{g}\colon\Omega\to[0,1]$ denote
the piecewise bilinear interpolant of the pixel values scaled
by $\frac{1}{255}$, with constant extrapolation~in~each coordinate direction. On each structured triangulation $\mathcal{T}_h\in\mathbb{T}$
with $n\in\{32,64,128\}$,~we~approximate $\Pi_h\widehat{g}$
by $\widehat{g}_h\in\mathcal{L}^0(\mathcal{T}_h)$ using the
composite barycenter rule on $36$ congruent subtriangles~per~element.\linebreak
For each image, resolution $n\in\{32,64,128\}$, and noise parameter
$\sigma\in\{0.05,0.1,0.2\}$, we independently draw a noise vector
$Z\coloneqq(Z_T)_{T\in\mathcal{T}_h}\in\mathbb{R}^{m_c}$ as described
in Subsection~\ref{sec:experiment-setup} and define the discrete
noisy image $g_h\in\mathcal{L}^0(\mathcal{T}_h)$ by
$g_h|_T\coloneqq\widehat{g}_h|_T+\sigma Z_T$
for all $T\in\mathcal{T}_h$.
We use the same $g_h$ for all three fidelity parameters
$\alpha\in\{50,150,500\}$, yielding $324$ discrete problem
instances $\xi\in\mathcal{P}$.

For each $\sigma\in\{0.05,0.1,0.2\}$, the median normalized primal-dual gap increases
with $n$ at fixed $\alpha$ and decreases with $\alpha$ at fixed $n$
(\textit{cf}.\ Table~\ref{tab:exp_set12}). It also decreases with $\sigma$~except~at~$(n,\alpha)=(32,500)$.\enlargethispage{5mm}

\begingroup
\setlength{\intextsep}{8pt plus 1pt minus 2pt}
\setlength{\abovecaptionskip}{5pt}

\begin{table}[H]
    \centering
    \small
    \setlength{\tabcolsep}{2pt}
    \begin{tabular*}{\linewidth}{@{\extracolsep{\fill}}r*{9}{c}@{}}
        \toprule
        & \multicolumn{3}{c}{$\sigma=0.05$}
        & \multicolumn{3}{c}{$\sigma=0.1$}
        & \multicolumn{3}{c}{$\sigma=0.2$}\\
        \cmidrule(lr){2-4}\cmidrule(lr){5-7}\cmidrule(lr){8-10}
        $n$ & $\alpha=50$ & $\alpha=150$ & $\alpha=500$
            & $\alpha=50$ & $\alpha=150$ & $\alpha=500$
            & $\alpha=50$ & $\alpha=150$ & $\alpha=500$\\
        \midrule
         32 & 0.06069 & 0.02597 & 0.00501
            & 0.05282 & 0.02231 & 0.00463
            & 0.03466 & 0.01465 & 0.00488\\
         64 & 0.17546 & 0.09065 & 0.01308
            & 0.14951 & 0.07856 & 0.01163
            & 0.08589 & 0.05327 & 0.00733\\
        128 & 0.42623 & 0.30796 & 0.04631
            & 0.34472 & 0.25259 & 0.04153
            & 0.19193 & 0.14006 & 0.02817\\
        \bottomrule
    \end{tabular*}
    \caption{Median of $\smash{\frac{\ell_\theta(\xi)}{\ell_{\textup{mean}}(\xi)}}$
    over the twelve \textsf{Set12} images for each combination
    of $n$, $\sigma$, and $\alpha$.}
    \label{tab:exp_set12}
\end{table}

For \hspace{-0.125mm}every \hspace{-0.125mm}$w_h\hspace{-0.175em}\in\hspace{-0.175em}\mathcal{L}^0(\mathcal{T}_h)$, \hspace{-0.125mm}we \hspace{-0.125mm}define \hspace{-0.125mm}the \hspace{-0.125mm}\emph{peak
\hspace{-0.125mm}signal-to-noise \hspace{-0.125mm}ratio \hspace{-0.125mm}(PSNR)} \hspace{-0.125mm}relative \hspace{-0.1mm}to \hspace{-0.125mm}${\widehat{g}_h\hspace{-0.175em}\in\hspace{-0.175em}\mathcal{L}^0(\mathcal{T}_h)}$~\hspace{-0.125mm}by
\[
    \mathtt{PSNR}(w_h,\widehat{g}_h)
    \coloneqq 10\smash{\log_{10}\!\left(
        \tfrac{\vert\Omega\vert}{\|w_h-\widehat{g}_h\|_\Omega^2}
    \right)}\,\mathrm{dB}
    \quad\text{if } w_h\ne\widehat{g}_h\,,
    \qquad
     \mathtt{PSNR}(\widehat{g}_h,\widehat{g}_h)
    \coloneqq+\infty\,.
\]

For $n=64$, $\sigma=0.1$, and $\alpha=150$, we compute reference
solutions $(u_h^\varepsilon(\xi),z_h^\varepsilon(\xi))\in U_h\times Z_{h,0}$ of the
Huber-regularized discrete TV-minimization problem (\textit{cf}.\ Subsection~\ref{subsec:discrete_tv-min}) with $\varepsilon=\frac{1}{n}$.
We initialize the Armijo-SSN method using the semi-implicit
$L^2$-gradient flow (GF) described in
Subsection~\ref{sec:exp_solver_performance}, omitting the
application of $P_h^{\smash{(K)}}$ to the reconstructed dual flux.
The median PSNRs of $\Pi_h v_\theta(\xi)$ and $\Pi_h u_h^\varepsilon(\xi)$ over the twelve \textsf{Set12} images are $18.49\,\mathrm{dB}$~and~$18.53\,\mathrm{dB}$,~respectively.

As shown in Figure~\ref{fig:results_n64}, the absolute difference
$\vert\Pi_h(v_\theta-u_h^\varepsilon)\vert$ is largest near the
interfaces of the piecewise constant image (first row $\alpha=225$).
For the smooth image (second row, $\alpha=468$), it is smaller and more
evenly distributed.
For the \emph{Cameraman} image (last row, $\alpha=500$), both projected
images capture the photographer's silhouette and the legs
of the tripod. Differences between the projected flux magnitudes
are particularly apparent in the background.

\begin{figure}[H]
    \centering
    \includegraphics[width=\linewidth]{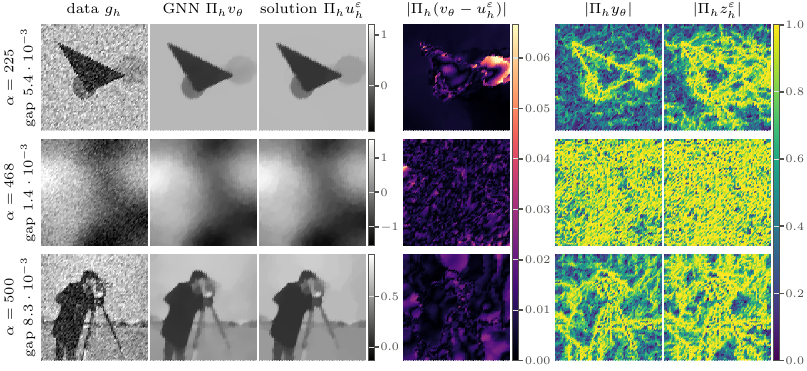}
    \caption{Predictions and Huber-regularized reference solutions
at $n=64$ for two synthetic images (rounded values of $\alpha$)
and \emph{Cameraman} from \textsf{Set12}.
Here, ``gap'' denotes $\ell_\theta(\xi)/\ell_{\textup{mean}}(\xi)$.}
    \label{fig:results_n64}
\end{figure}

\subsection{Warm starts for iterative solvers}
\label{sec:exp_solver_performance}

\hspace{5mm}We now investigate how the choice of the initial
primal-dual pair affects the iteration counts and total computation
times of the Armijo-SSN and Chambolle--Pock methods for the
Huber-regularized discrete TV-minimization problem (\textit{cf}.\ Subsection~\ref{subsec:discrete_tv-min}).
We set $\varepsilon=\frac{1}{n}$ and consider $50$, $50$, and $30$
discrete problem instances $\xi\in\mathcal{P}$ with synthetic
images on the structured triangulations $\mathcal{T}_h\hspace{-0.1em}\in\hspace{-0.1em}\mathbb{T}$
with $n\hspace{-0.1em}\in\hspace{-0.1em} \{32,64,128\}$, respectively.
For both methods, we compare~the~following~eight~choi\-ces of the
initial primal-dual pair $(v_h^0,y_h^0)\hspace{-0.1em}\in\hspace{-0.1em} U_h\times Z_{h,0}$ on the same
discrete problem~\mbox{instances}~$\xi\hspace{-0.1em}\in\hspace{-0.1em}\mathcal{P}$:
\begin{itemize}[noitemsep,topsep=2pt,leftmargin=*]
    \item For \emph{Mean} and \emph{Data}, we use
    $(v_h^0,y_h^0)=(\bar g_h,0)$ and $(v_h^0,y_h^0)=(\Pi_{U_h} g_h,0)$, respectively,
    where $\Pi_{U_h}\colon L^2(\Omega)\to U_h$ denotes
    the (global) $L^2$-orthogonal projection onto $U_h$;
    \item For \emph{GNN}, we use 
    $(v_h^0,y_h^0)=\Phi_\theta(\xi)=(v_\theta(\xi),y_\theta(\xi))$ with the
    trained parameters $\theta\in\Theta$.
    For \emph{Primal only} and \emph{Dual only}, we use
    $(v_h^0,y_h^0)=(v_\theta(\xi),0)$ and $(v_h^0,y_h^0)=(\bar g_h,y_\theta(\xi))$,
    respectively;
    \item For \hspace{-0.15mm}the \hspace{-0.15mm}remaining \hspace{-0.15mm}three \hspace{-0.15mm}initializations, \hspace{-0.15mm}we \hspace{-0.15mm}adapt \hspace{-0.15mm}the
    \hspace{-0.15mm}semi-implicit \hspace{-0.15mm}$L^2$-\hspace{-0.15mm}GF~\hspace{-0.15mm}of~\hspace{-0.15mm}\mbox{\cite[\hspace{-0.15mm}Alg.~\hspace{-0.15mm}3.4]{BartelsKaltenbach2026a}}~\hspace{-0.15mm}to~\hspace{-0.15mm}the~\hspace{-0.15mm}discrete \hspace{-0.1mm}primal
    \hspace{-0.1mm}energy~\hspace{-0.1mm}functional~\hspace{-0.1mm}\eqref{eq:rof_primal_h} \hspace{-0.1mm}with \hspace{-0.1mm}initial \hspace{-0.1mm}value
    \hspace{-0.1mm}$\bar g_h$, \hspace{-0.1mm}step \hspace{-0.1mm}size~\hspace{-0.1mm}$\tau\hspace{-0.1em}=\hspace{-0.1em}1$,~\hspace{-0.1mm}and~\hspace{-0.1mm}at~\hspace{-0.1mm}most~\hspace{-0.1mm}$1\,000$~\hspace{-0.1mm}steps.
    We apply the feasibility map $P_h^{\smash{(K)}}$ to the reconstructed
dual flux for gap evaluation~and~initia\-lization.
\hspace{-0.1mm}\emph{GF} \hspace{-0.1mm}stops \hspace{-0.1mm}once \hspace{-0.1mm}the \hspace{-0.1mm}SSN \hspace{-0.1mm}residual \hspace{-0.1mm}norm, \hspace{-0.1mm}evaluated \hspace{-0.1mm}before
\hspace{-0.1mm}this~\hspace{-0.1mm}\mbox{correction},~\hspace{-0.1mm}falls~\hspace{-0.1mm}\mbox{below}~\hspace{-0.1mm}$0.1s_h$.
\emph{GF-gap} stops once the unregularized discrete
primal-dual gap is at most~$\ell_\theta(\xi)$.~From~step~$51$~onward, we declare \emph{GF-gap} unavailable
if the \emph{GF} stopping criterion has been met and the gap
still exceeds both $\ell_\theta(\xi)$ and $99.9\%$ of its value
$20$ steps earlier.
For \emph{GF-time}, we divide the median \emph{GNN}
initialization time by the median time per GF step
(five~measurements~each) and round down to an integer,
taking at least one step.
\end{itemize} 

As shown in Table~\ref{tab:solver_initial_quality}, at all three
resolutions $n\in \{32,64,128\}$, \emph{GNN} yields a smaller median normalized initial
primal-dual gap than \emph{Primal only}, \emph{Dual only}, and
\emph{GF-time}, while \emph{GF} yields the smallest median among
all eight initializations.

\begin{table}[H]
    \centering
    \small
    \begin{tabular}{@{}lrrr@{}}
        \toprule
        $I$ & $n=32$ & $n=64$ & $n=128$\\
        \midrule
        Mean        & 1.00000 & 1.00000 & 1.00000\\
        Data        & 1.51928 & 3.41065 & 2.52070\\
        GNN         & 0.00860 & 0.02447 & 0.04131\\
        Primal only & 0.51098 & 0.54476 & 0.30851\\
        Dual only   & 0.49947 & 0.49439 & 0.73511\\
        GF          & \textbf{0.00063} & \textbf{0.00052}
                    & \textbf{0.00015}\\
        GF-gap      & 0.00785 & 0.02009 & 0.03046\\
        GF-time     & 0.06743 & 0.28126 & 0.66790\\
        \bottomrule
    \end{tabular}\vspace{2.5mm}
    \caption{Median normalized initial primal-dual gap
$\smash{\frac{\eta_{\textup{gap},h}^2(v_h^0,y_h^0;\xi_i)}
{\ell_{\textup{mean}}(\xi_i)}}$ for each initialization
$I\in\mathcal{I}$ and resolution $n$.
At $n=64$, \emph{GF-gap} was available for $49$ of the
$50$ discrete problem instances.}
    \label{tab:solver_initial_quality}
\end{table}

For a fixed method $M\hspace{-0.1em}\in\hspace{-0.1em}\mathcal{M}\hspace{-0.1em}\coloneqq\hspace{-0.1em}\{\textup{Armijo-SSN},
\textup{Chambolle--Pock}\}$ and resolution $n\hspace{-0.1em}\in\hspace{-0.1em}\{32,64,128\}$,
let $\xi_1,\ldots,\xi_N\in\mathcal{P}$ denote the corresponding
discrete problem instances.
For each initialization $I\in\mathcal{I}\coloneqq\{\textup{Mean},\textup{Data},
\mathrm{GNN},\textup{Primal only},\textup{Dual only},
\mathrm{GF},\textup{GF-gap},\textup{GF-time}\}$, we define
\begin{align}
    \mathcal{C}_{I,M}\coloneqq
    \bigl\{i\in\{1,\ldots,N\}\mid
    M\text{ converges for }\xi_i
    \text{ with initialization }I\bigr\}\,.
\end{align}
For each $i\in\{1,\ldots,N\}$ and initialization
$I\in\mathcal{I}$ available for $\xi_i\in \mathcal{P}$, let
$t_{\mathtt{init},i}^{I,M}$ and $t_{\mathtt{solve},i}^{I,M}$
denote the \emph{initialization} and \emph{solver times}, respectively. Then, we define the \emph{total computation time} and, whenever
$\mathcal{C}_{I,M}\cap\mathcal{C}_{\textup{GNN},M}\ne\emptyset$,
the \emph{median paired speedup} of \emph{GNN} relative to $I$, respectively, by
\begin{align}
    t_{\mathtt{total},i}^{I,M}
    &\coloneqq t_{\mathtt{init},i}^{I,M}
    +t_{\mathtt{solve},i}^{I,M}\,,
    \label{eq:solver_total_time}\\
    S_{I/\mathrm{GNN}}^{M}
    &\coloneqq
    \operatorname*{median}_{i\in\mathcal{C}_{I,M}
    \cap\mathcal{C}_{\mathrm{GNN},M}}
    \smash{\Bigl\{\tfrac{t_{\mathtt{total},i}^{I,M}}
    {t_{\mathtt{total},i}^{\mathrm{GNN},M}}\Bigr\}}\,,
    \label{eq:solver_paired_speedup}
\end{align}
where $S_{I/\mathrm{GNN}}^{M}>1$ indicates a speedup
for \emph{GNN}.
All timings exclude mesh generation and the assembly of
operators depending only on the triangulation.

\subsubsection{The Armijo-SSN method}
\label{sec:exp_armijo_ssn}

\hspace{5mm}For $M=\textup{Armijo-SSN}$, we choose the proximity parameters
$(\gamma_1,\gamma_2)=(10,1)$~in~\eqref{eq:prox_newton_residual},
set $\mathtt{J}_{\smash{\operatorname{prox}_{\gamma_1\phi_\varepsilon}}}(t)
\coloneqq\smash{\tfrac{\varepsilon}{\gamma_1+\varepsilon}\mathbbone
+\tfrac{\gamma_1}{\gamma_1+\varepsilon}
\tfrac{t\otimes t}{\vert t\vert^2}}$
in~\eqref{eq:crrt-B} for $\vert t\vert=\gamma_1+\varepsilon$,
and perform at most $300$ SSN steps with an Armijo line search
(reduction factor $\tfrac{1}{2}$,
sufficient decrease parameter $10^{-4}$, and at most
$40$ reductions per SSN step),
stopping as soon as
$\|\mathtt{F}_h^\varepsilon(v_h^k,y_h^k)\|_\Omega
\leq 10^{-10}s_h$~for~some~$k\in \mathbb{N}_0$.~\enlargethispage{5mm}

On the system described in Subsection~\ref{sec:experiment-setup},
we run the SSN iteration on the CPU, solve the SSN systems
using \textsf{SuperLU}~(\textit{cf}.\ \cite{DemmelEtAl1999})
with \textsf{COLAMD} ordering via
\textsf{SciPy}~1.18.1~(\textit{cf}.\ \cite{VirtanenEtAl2020}),
include both network inference on the integrated GPU and the
application of the feasibility map $P_h^{\smash{(K)}}$ in
$t_{\mathtt{init},i}^{I,M}$ for
$I\in\{\textup{GNN},\textup{Primal only},\textup{Dual only}\}$,
and exclude separate gap evaluations from the timings
(the threshold $\ell_\theta(\xi_i)$ for \emph{GF-gap} is
provided in advance).

Motivated by~\eqref{eq:ssn_residual_gap}, we first consider
the normalized initial SSN residual norm
$\frac{\|\mathtt{F}_h^\varepsilon(v_h^0,y_h^0)\|_\Omega}{s_h}$,
whose medians over all $N$ discrete problem instances at
$n=32,64,128$ are $25.87$, $34.83$, and $31.58$ for \emph{Data}
and $0.72$, $1.09$, and $1.68$ for \emph{GNN}, respectively.
As shown in Table~\ref{tab:solver_armijo},~the~\mbox{Armijo-SSN} method converges on $13$ of the $130$ discrete problem instances
with \emph{Data} and on $129$ with \emph{GNN}.\vspace{1.5mm}

\begin{table}[H]
    \centering
    \small
    \setlength{\tabcolsep}{3.5pt}
    \begin{tabular}{@{}l*{3}{rrr}@{}}
        \toprule
        & \multicolumn{3}{c}{$n=32$}
        & \multicolumn{3}{c}{$n=64$}
        & \multicolumn{3}{c}{$n=128$}\\
        \cmidrule(lr){2-4}\cmidrule(lr){5-7}\cmidrule(lr){8-10}
        $I$ & Conv. & Iter. & $t$
            & Conv. & Iter. & $t$
            & Conv. & Iter. & $t$\\
        \midrule
        Mean        & 50/50 & 66 & 1.469
                    & 50/50 & 93 & 8.430
                    & 30/30 & 168.5 & 90.163\\
        Data        & 13/50 & 33 & 0.946
                    & 0/50 & -- & --
                    & 0/30 & -- & --\\
        GNN         & 50/50 & 14 & \textbf{0.365}
                    & 50/50 & 32.5 & \textbf{2.996}
                    & 29/30 & 82 & 44.448\\
        Primal only & 46/50 & 26 & 0.633
                    & 43/50 & 51 & 4.823
                    & 13/30 & 113 & 57.245\\
        Dual only   & 50/50 & 30.5 & 0.741
                    & 50/50 & 54 & 5.132
                    & 30/30 & 102 & 52.718\\
        GF          & 50/50 & \textbf{8} & 1.050
                    & 50/50 & \textbf{14} & 5.922
                    & 30/30 & \textbf{36.5} & 53.116\\
        GF-gap      & 50/50 & 13 & 0.406
                    & 47/50 & 28 & 3.002
                    & 30/30 & 76 & \textbf{36.652}\\
        GF-time     & 50/50 & 17 & 0.446
                    & 49/50 & 45 & 4.394
                    & 29/30 & 125 & 60.993\\
        \bottomrule
    \end{tabular}\vspace{1.5mm}
    \caption{\textit{Armijo-SSN method.} Convergence counts
    $\frac{\vert\mathcal{C}_{I,M}\vert}{N}$ (\textit{Conv.}), median numbers
    of~SSN~steps (\textit{Iter.}), and median total computation times
    $t$ in seconds. Both medians are taken over
    $i\in\mathcal{C}_{I,M}$.
    At $n=64$, one \emph{GF-gap} initialization was unavailable
    and the line search failed~in~two~\mbox{\emph{GF-gap}}~runs.}
    \label{tab:solver_armijo}
\end{table}

The \hspace{-0.1mm}only \hspace{-0.1mm}unsuccessful \hspace{-0.1mm}run \hspace{-0.1mm}with \hspace{-0.1mm}\emph{GNN} \hspace{-0.1mm}occurs \hspace{-0.1mm}at \hspace{-0.1mm}$n\hspace{-0.1em}=\hspace{-0.1em}128$
\hspace{-0.1mm}and \hspace{-0.1mm}terminates \hspace{-0.1mm}with \hspace{-0.1mm}a \hspace{-0.1mm}line-search~\hspace{-0.1mm}\mbox{failure}.
For \emph{Data}, the line search fails in $116$ of the $117$
unsuccessful runs, while the remaining run reaches the iteration
limit.
At $n=128$, replacing the zero flux in \emph{Primal only}
by $y_\theta(\xi)$ while keeping the primal prediction
$v_\theta(\xi)$ fixed increases the number of converged runs
from $13$ to $29$ out of $30$.

For \hspace{-0.1mm}$n\hspace{-0.1em}=\hspace{-0.1em}32,64,128$, \hspace{-0.1mm}the \hspace{-0.1mm}median \hspace{-0.1mm}paired \hspace{-0.1mm}speedups
\hspace{-0.1mm}$S_{\textup{Mean}/\textup{GNN}}^{M}$ \hspace{-0.1mm}are \hspace{-0.1mm}$3.78$, \hspace{-0.1mm}$2.63$,
\hspace{-0.1mm}and \hspace{-0.1mm}$2.19$,~\hspace{-0.1mm}\mbox{respectively}, with corresponding values of
$2.75$, $1.97$, and $1.36$ for
$S_{\textup{GF}/\textup{GNN}}^{M}$.
Although \emph{GF} yields a lower median number of SSN steps
than \emph{GNN} at all three resolutions, \emph{GNN} is faster
overall on all $50$ discrete problem instances at each of the
two coarser resolutions and on $25$ of the $29$ discrete problem
instances at $n=128$ for which both initializations yield
convergence.
As~shown~in~\mbox{Table}~\ref{tab:solver_gf_budget}, \emph{GF-gap}
reaches the threshold $\ell_\theta(\xi_i)$ after a median of
only $10$, $8$, and $5$ GF steps at $n=32,64,128$,
respectively.
At $n=128$, despite its considerably shorter median initialization
time, \emph{GNN} is faster overall than \emph{GF-gap} on only
$7$ of the $29$ discrete problem instances $\xi_i$ with
$i\in\mathcal{C}_{\textup{GNN},M}\cap\mathcal{C}_{\textup{GF-gap},M}$.\vspace{1.5mm}

\begin{table}[H]
    \centering
    \small
    \begin{tabular}{@{}lrrr@{\qquad}rrr@{}}
        \toprule
        & \multicolumn{3}{c}{GF steps}
        & \multicolumn{3}{c}{$t_{\mathtt{init},i}^{I,M}$ [s]}\\
        \cmidrule(lr){2-4}\cmidrule(lr){5-7}
        $I$ & $n=32$ & $n=64$ & $n=128$
            & $n=32$ & $n=64$ & $n=128$\\
        \midrule
        GNN     & --   & --    & --
                & \textbf{0.024} & \textbf{0.061} & \textbf{0.208}\\
        GF      & 79.5 & 113.5 & 147
                & 0.847 & 4.569 & 33.830\\
        GF-gap  & 10   & 8     & 5
                & 0.111 & 0.347 & 1.445\\
        GF-time & 4    & 2     & 1
                & 0.050 & 0.105 & 0.356\\
        \bottomrule
    \end{tabular}\vspace{1.5mm}
    \caption{\textit{Armijo-SSN method.} Median GF step counts
and median initialization times over all discrete problem
instances for which initialization $I$ is available.}
    \label{tab:solver_gf_budget}
\end{table}

The \emph{globalization phase} comprises all SSN steps up to
and including the last damped~step~and has length zero if
all steps are full.
As shown in Figure~\ref{fig:ssn-globalization}\textit{(a)}
and~\textit{(b)}, \emph{GNN} reduces both the median length
of the globalization phase and the median number of
backtracking steps compared with \emph{Mean}.
At $n=64$, for instance, the former decreases from $88.5$ to $28$ and the latter~from~$513$~to~$72.5$.
The median number of subsequent full SSN steps, however,
differs~only~at~$n=32$ ($5$~for~\emph{Mean}~and $5.5$ for
\emph{GNN}) and equals $4$ for both initializations at $n=64,128$.

For \hspace{-0.1mm}each \hspace{-0.1mm}discrete \hspace{-0.1mm}problem \hspace{-0.1mm}instance \hspace{-0.1mm}$\xi_i\hspace{-0.1em}\in\hspace{-0.1em}\mathcal{P}$,
\hspace{-0.1mm}we \hspace{-0.1mm}compute \hspace{-0.1mm}a \hspace{-0.1mm}reference \hspace{-0.1mm}pair \hspace{-0.1mm}in~\hspace{-0.1mm}a~\hspace{-0.1mm}separate~\hspace{-0.1mm}\mbox{Armijo-SSN} run
with residual tolerance $10^{-11}s_h$, initialized as in
\emph{GF} without applying $P_h^{\smash{(K)}}$.
For $(v_h,y_h)\in U_h\times Z_{h,0}$, we select the outer
branch in~\eqref{eq:crrt-B} on $T\hspace{-0.1em}\in\hspace{-0.1em}\mathcal{T}_h$ if and~only~if~${\vert\nabla_h v_h\hspace{-0.1em}+\hspace{-0.1em}\gamma_1\Pi_h y_h\vert\hspace{-0.1em}\geq\hspace{-0.1em}\gamma_1\hspace{-0.1em}+\hspace{-0.1em}\varepsilon}$~on~$T$.
We define the \emph{branch agreement} as the fraction of
triangles on which the initial and reference pairs select
the same branch.
As shown in Figure~\ref{fig:ssn-globalization}\textit{(c)},
the median branch agreement is higher for \emph{GNN}
than for \emph{Mean} at all three resolutions.

\begin{figure}[H]
    \centering
    \definecolor{ssnMean}{HTML}{96A2AC}
    \definecolor{ssnGNN}{HTML}{186799}
    \resizebox{\linewidth}{!}{%
    \begin{tikzpicture}[x=1pt,y=1pt,inner sep=0pt,font=\scriptsize]
        \newcommand{\ssnpanel}[4]{%
            \begin{scope}[xshift=#1pt]
                \node[font=\footnotesize\itshape] at (70,88) {#2};

                \foreach \res/\meanval/\gnnval
                    [count=\idx from 0] in {#4}{
                    \pgfmathsetmacro{\cx}{24+46*\idx}
                    \foreach \dx/\val/\clr in {
                        -10.8/\meanval/ssnMean,
                         10.8/\gnnval/ssnGNN}{
                        \pgfmathsetmacro{\barht}{72*(\val/#3)}
                        \fill[\clr]
                            (\cx+\dx-8.5,0)
                            rectangle
                            (\cx+\dx+8.5,\barht);
                        \node[anchor=south]
                            at (\cx+\dx,\barht+2.5) {$\val$};
                    }
                    \node[anchor=north] at (\cx,-4) {$n=\res$};
                }
                \draw[black!65,line width=.35pt] (1,0) -- (139,0);
            \end{scope}
        }
        \ssnpanel{0}{(a) Globalization steps}{165}{
            32/59.5/9,
            64/88.5/28,
            128/164.5/79
        }
        \ssnpanel{154}{(b) Backtracks}{1066}{
            32/327.5/15,
            64/513/72.5,
            128/1066/289
        }
        \ssnpanel{308}{(c) Branch agreement}{1}{
            32/0.688/0.901,
            64/0.756/0.837,
            128/0.659/0.743
        }
    \end{tikzpicture}%
    }
    \caption[Armijo-SSN method. Comparison of Mean and GNN.]{%
    \textit{Armijo-SSN method.} Length of the globalization
    phase \textit{(a)}, number of backtracking steps \textit{(b)},
    and branch agreement \textit{(c)} for
    \emph{Mean}~(\textcolor{ssnMean}{\rule[.05ex]{1ex}{1ex}})
    and \emph{GNN}~(\textcolor{ssnGNN}{\rule[.05ex]{1ex}{1ex}}).
    Medians are taken over $i\in\mathcal{C}_{I,M}$ in
    \textit{(a)} and \textit{(b)} and over all $N$ discrete
    problem instances in~\textit{(c)}.}\vspace{-1.5mm}
    \label{fig:ssn-globalization}
\end{figure}
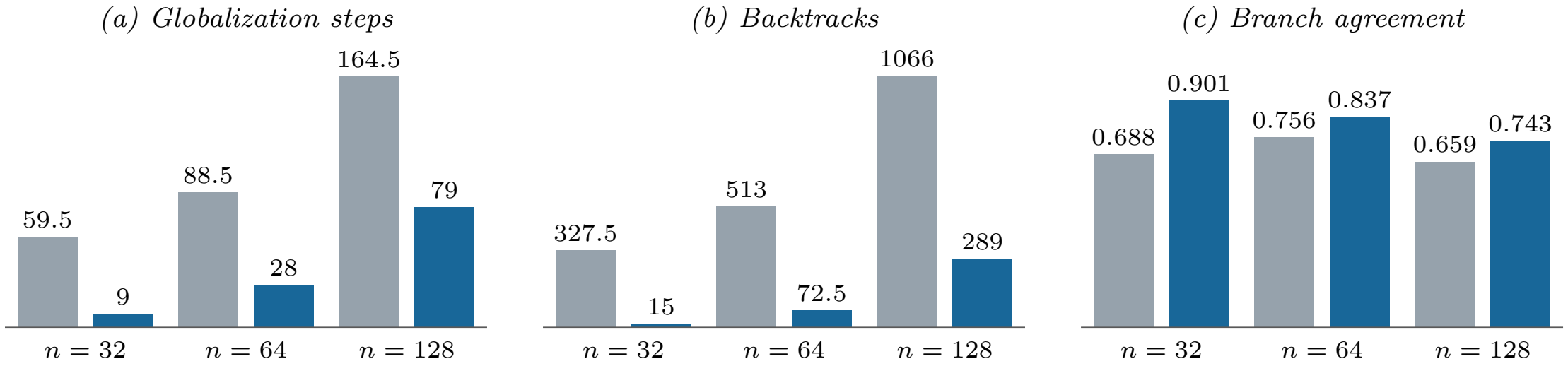

\subsubsection{The Chambolle--Pock method}
\label{sec:exp_chambolle_pock}\vspace{-0.5mm}\enlargethispage{2.5mm}

\hspace{5mm}For \hspace{-0.1mm}$M\hspace{-0.15em}=\hspace{-0.15em}\textup{Chambolle--Pock}$~\hspace{-0.1mm}(\textit{cf}.\ \hspace{-0.1mm}\cite{ChambollePock2011}),
\hspace{-0.1mm}we \hspace{-0.1mm}follow \hspace{-0.1mm}\cite[\hspace{-0.1mm}Alg.~\hspace{-0.1mm}6]{ChambollePock2016}, \hspace{-0.1mm}starting \hspace{-0.1mm}from
 \hspace{-0.1mm}$(v_h^0,p_h^0)\hspace{-0.15em}\in\hspace{-0.15em} U_h\hspace{-0.15em}\times\hspace{-0.15em}(\mathcal{L}^0(\mathcal{T}_h))^2$
with $p_h^0\coloneqq\Pi_h y_h^0$ and using primal and dual
step sizes $\frac{s_h}{L_h}$ and $\frac{0.99}{s_hL_h}$,
respectively, where $L_h$ is $1.01$ times the computed
$L^2$-operator norm of $\nabla_h$ on $U_h$.
For each discrete problem instance $\xi_i\in\mathcal{P}$,
we factorize the primal update matrix once on the CPU using
\textsf{SuperLU} via \textsf{SciPy} and allow at most
$50\,000$ iterations.
At initialization and, subsequently, every $10$ iterations~for~$n=32,64$~or~every~$50$\linebreak for $n=128$, we apply $P_h^{\smash{(K)}}$
to the dual flux reconstructed from $(v_h,p_h)$
via~\eqref{eq:exp_flux_reconstruction}~and~stop~if~the Huber-regularized discrete primal-dual gap \eqref{eq:rof_gap_h} of the resulting admissible primal-dual pair $(v_h,y_h)\in U_h\times K_h(0)$~satisfies\vspace{-1mm}
\begin{align}\label{eq:exp_huber_stop}
    \eta_{\textup{gap},h,\varepsilon}^2(v_h,y_h)
    \leq 10^{-6}\ell_{\textup{mean}}(\xi_i)\,.
\end{align}

\begin{table}[H]
    \centering
    \small
    \begin{tabular}{@{}lrrr@{}}
        \toprule
        $I$ & $n=32$ & $n=64$ & $n=128$\\
        \midrule
        Mean        & 1585 & 3755 & 7675\\
        Data        & 1600 & 3775 & 7675\\
        GNN         & 1820 & 4970 & 9225\\
        Primal only & 1580 & 3775 & 7650\\
        Dual only   & 1820 & 4955 & 9225\\
        GF          & \textbf{375} & \textbf{1160} & \textbf{1675}\\
        GF-gap      & 2065 & 6860 & 18875\\
        GF-time     & 2145 & 6960 & 12975\\
        \bottomrule
    \end{tabular}\vspace{1.5mm}
    \caption{\textit{Chambolle--Pock method.} Median iteration
    counts over all $i\in\mathcal{C}_{I,M}$.}
    \label{tab:solver_cp}
\end{table}

All runs converge ($129$ for \emph{GF-gap} and $130$ for
each other initialization).
At each resolution, \emph{GNN} yields a smaller median
normalized initial gap but a higher median iteration count
than \emph{Mean} (\textit{cf}.\ Tables~\ref{tab:solver_initial_quality}
and~\ref{tab:solver_cp}).
For $p_h^0\in\{0,\Pi_h y_\theta(\xi_i)\}$, replacing
$\bar g_h$ by $v_\theta(\xi_i)$ changes the latter by at most
$25$, whereas for $v_h^0\in\{\bar g_h,v_\theta(\xi_i)\}$,
replacing $0$ by $\Pi_h y_\theta(\xi_i)$ increases it by
$235$ to $1575$.

\subsubsection{Time to reach a common primal-dual gap tolerance}
\label{sec:exp_common_gap}

\hspace{5mm}For \hspace{-0.1mm}the \hspace{-0.1mm}two \hspace{-0.1mm}primal-dual \hspace{-0.1mm}methods \hspace{-0.1mm}$M\hspace{-0.15em}\in\hspace{-0.15em}\mathcal{M}$ \hspace{-0.1mm}and
\hspace{-0.1mm}the \hspace{-0.1mm}purely \hspace{-0.1mm}primal \hspace{-0.1mm}SSN \hspace{-0.1mm}method~\hspace{-0.1mm}in~\hspace{-0.1mm}\mbox{Subsection}~\hspace{-0.1mm}\ref{sec:exp_primal_ssn},
we compare the total computation times for \emph{Mean} and
\emph{GNN} at the common gap tolerance~\eqref{eq:exp_huber_stop}.
For the first $50$ discrete problem instances $\xi_i\in\mathcal{P}$
from the test set on the structured triangulation
$\mathcal{T}_h\in\mathbb{T}$ with $n=64$ (seed~$0$), we check
the Huber-regularized discrete primal-dual gap \eqref{eq:rof_gap_h} at initialization and,
subsequently, after each accepted SSN step or every $10$
Chambolle--Pock~iterations.
This stopping criterion, which replaces the residual test for
Armijo-SSN, certifies that the sum of the primal and dual
energy errors is at most $10^{-6}\ell_{\textup{mean}}(\xi_i)$
(\textit{cf}.\ Theorem~\ref{thm:discrete_primal-dual_gap_identity}).

For $M=\textup{Armijo-SSN}$, let $\widetilde{y}_h\in Z_{h,0}$
denote the current discrete dual flux.~For~$M=\textup{Chambolle--}$ $\textup{Pock}$, we reconstruct
$\widetilde{y}_h\in Z_{h,0}$ from the current iterate
$(v_h,p_h)\in U_h\times(\mathcal{L}^0(\mathcal{T}_h))^2$~by~setting
\begin{align}\label{eq:exp_flux_reconstruction}
    (\widetilde{y}_h\cdot n_E)|_E
    \coloneqq \bigl(p_h|_T+\tfrac{\alpha}{2}
    (\Pi_h v_h-g_h)|_T(x_E-x_T)\bigr)\cdot n_E
    \quad\text{for all } E\in\mathcal{E}_h^{\textup{int}}\,,
\end{align}
where $x_E$ denotes the midpoint of $E$ and $T\in\mathcal{T}_h$
the adjacent triangle with $\sigma_{T,E}=1$. In both methods,
we use $P_h^{\smash{(K)}}(\widetilde{y}_h)\in K_h(0)$ only for gap evaluation.

We \hspace{-0.1mm}alternate \hspace{-0.1mm}the \hspace{-0.1mm}order \hspace{-0.1mm}of \hspace{-0.1mm}\emph{Mean} \hspace{-0.1mm}and \hspace{-0.1mm}\emph{GNN} \hspace{-0.1mm}between
\hspace{-0.1mm}consecutive \hspace{-0.1mm}discrete \hspace{-0.1mm}problem \hspace{-0.1mm}instances~\hspace{-0.1mm}${\xi_i \hspace{-0.1em}\in\hspace{-0.1em} \mathcal{P}}$, using single precision
for network inference (two threads) and double precision for
all solver iterations and gap evaluations.
For each discrete problem instance $\xi_i\in \mathcal{P}$, the total computation
time $t_{\mathtt{total},i}^{I,M}$ includes the initialization time
(zero for \emph{Mean} since $\bar g_h$ is available from normalization
and the median of five measurements for \emph{GNN}), all gap
evaluations, and, for $M=\textup{Chambolle--Pock}$, one assembly
and factorization of the primal update matrix.\vspace{1.5mm}

\begin{table}[H]
    \centering
    \small
    \setlength{\tabcolsep}{3.8pt}
    \begin{tabular}{@{}l*{4}{rr}@{}}
        \toprule
        & \multicolumn{2}{c}{Converged}
        & \multicolumn{2}{c}{Iterations}
        & \multicolumn{2}{c}{Total time [s]}
        & \multicolumn{2}{c}{Paired comparison}\\
        \cmidrule(lr){2-3}\cmidrule(lr){4-5}
        \cmidrule(lr){6-7}\cmidrule(l){8-9}
        Method & Mean & GNN & Mean & GNN & Mean & GNN
            & $S_{\textup{Mean}/\textup{GNN}}^{M}$ & GNN faster\\
        \midrule
        Armijo-SSN      & 50/50 & 50/50
                        & 88 & \textbf{27.5}
                        & 4.27 & \textbf{1.77}
                        & 2.19 & 49/50\\
        Chambolle--Pock & 50/50 & 50/50
                        & \textbf{3755} & 4970
                        & \textbf{6.15} & 8.04
                        & 0.76 & 7/50\\
        Primal SSN      & 1/50 & 1/50
                        & -- & -- & -- & -- & -- & --\\
        \bottomrule
    \end{tabular}\vspace{1.5mm}
    
    \caption{Convergence counts at the common gap tolerance~\eqref{eq:exp_huber_stop}
    ($n=64$). For every $M\in\mathcal{M}$, we also report median
    iteration counts, total computation times, and paired speedups.~For~the purely primal SSN method, \emph{GNN} uses
$v_\theta(\xi_i)$ alone, and both initializations yield
convergence~only~for~$\xi_2$.}
    \label{tab:exp_common_gap}
\end{table}

Compared with \emph{Mean}, \emph{GNN} reduces the median
iteration count from $88$ to $27.5$~for~\mbox{Armijo-SSN} but
increases it from $3755$ to $4970$ for Chambolle--Pock
(\textit{cf}.\ Table~\ref{tab:exp_common_gap}).
As shown in Figure~\ref{fig:exp_common_pairs}, \emph{GNN} is
faster on $49$ of the $50$ discrete problem instances for
Armijo-SSN and on only $7$~for~\mbox{Chambolle--Pock}.
The sole exception for Armijo-SSN is $\xi_2$, for which both
starts require one SSN step and about $0.042\,\mathrm{s}$ of
solver time, while the \emph{GNN} initialization takes an
additional $0.274\,\mathrm{s}$.~For~the~first~$26$~and  remaining $24$ discrete problem
instances, processed in separate blocks under~\mbox{varying}~\mbox{system}~load, the median paired speedups are $2.15$ and $2.26$ for
Armijo-SSN and $0.74$ and $0.78$ for Chambolle--Pock,
respectively.\vspace{1.5mm}\enlargethispage{5mm}

\begin{figure}[H]
    \centering
\definecolor{pgArmijo}{HTML}{1461BD}%
\definecolor{pgCP}{HTML}{008F60}%
\begingroup
\definecolor{pgGuide}{HTML}{752E68}%
\definecolor{pgPaper}{HTML}{F6F7F9}%
\definecolor{pgInk}{HTML}{242526}%
\definecolor{pgLink}{HTML}{9FAEBA}%
\pgfplotstableread[row sep=\\]{
     i  armijo        chambolle \\
     1  2.3992408581  0.7084006924 \\
     2  0.1327184646  0.3348351990 \\
     3  2.3736108115  0.5832263166 \\
     4  2.3723534371  0.8552721518 \\
     5  2.2306927524  0.4982051084 \\
     6  5.8053097634  1.0709332597 \\
     7  2.5686929857  0.8177747168 \\
     8  1.7262789254  0.8390607776 \\
     9  4.0721468997  0.9408988404 \\
    10  3.4156720218  0.8086008269 \\
    11  2.6268938628  0.8387918405 \\
    12  1.7515068226  0.5638571229 \\
    13  1.7662921168  0.4067694868 \\
    14  1.9441436341  0.8638403917 \\
    15  3.8446950913  0.9406248927 \\
    16  3.6140524400  0.8126317508 \\
    17  1.6995120700  0.8613648298 \\
    18  2.1535419382  0.4453448290 \\
    19  2.6377551825  0.7654795845 \\
    20  1.6363228593  0.6608048145 \\
    21  1.3791604313  0.7022145547 \\
    22  2.0554565822  0.7535981720 \\
    23  1.7233587899  0.6693300802 \\
    24  2.1431309935  0.7171313550 \\
    25  1.6799347710  0.4869748565 \\
    26  1.4517910677  0.5509686459 \\
    27  3.7974619487  0.7836716527 \\
    28  1.4512001323  0.2923413180 \\
    29  1.6938060651  1.1135447385 \\
    30  2.5789570397  1.1726203816 \\
    31  2.0790521554  0.5080381425 \\
    32  2.6192404145  1.1181941653 \\
    33  2.6564116734  0.8725359577 \\
    34  3.2536726305  0.7951859466 \\
    35  1.9123382687  0.4301123640 \\
    36  3.9279349421  1.4625678071 \\
    37  2.1117538621  0.7062417415 \\
    38  1.5630806287  0.4015554079 \\
    39  3.4585903168  2.0807609539 \\
    40  3.7987914399  1.0313809713 \\
    41  1.8273806150  0.7224662222 \\
    42  1.2186158824  0.2851582903 \\
    43  2.2877568640  0.2872975546 \\
    44  2.0924807400  0.5314349120 \\
    45  1.4336596179  0.9663431243 \\
    46  1.5835654083  0.5790537090 \\
    47  3.2746263212  0.9437937347 \\
    48  5.2986223043  0.8760035716 \\
    49  2.5526899545  0.7832899648 \\
    50  2.2379413111  0.7574972640 \\
}\pairedTimesTable
\begin{tikzpicture}
  \begin{axis}[
    scale only axis,
    width=\dimexpr\linewidth-75pt\relax, height=.2\linewidth,
    xmin=.1, xmax=50.9, xtick={1,5,10,15,20,25,30,35,40,45,50},
    ymode=log, log basis y=2, ymin=.1, ymax=10,
    ytick={.125,.25,.5,1,2,4,8}, minor y tick num=0,
    yticklabels={$1/8$,$1/4$,$1/2$,$1$,$2$,$4$,$8$},
    xlabel={$i$},
    ylabel={$t_{\mathtt{total},i}^{\textup{Mean},M}/
              t_{\mathtt{total},i}^{\textup{GNN},M}$},
    ylabel style={font=\small,text=pgInk,inner sep=1pt},
    xlabel style={font=\small,text=pgInk,inner sep=0pt},
    axis lines*=left, tick align=outside, major tick length=1.6pt,
    tick style={black!50,thin},axis line style={black!40,thin},
    tick label style={font=\footnotesize,text=pgInk,inner sep=1.9pt},
    axis background/.style={fill=white}, clip=false,
  ]
    \fill[pgArmijo!4] (axis cs:.1,1) rectangle (axis cs:50.9,10);
    \fill[pgPaper] (axis cs:.1,.1) rectangle (axis cs:50.9,1);
    \pgfplotsinvokeforeach{.25,.5,2,4}{%
      \draw[black!16,line width=.3pt,dash pattern=on 1.1pt off 1.45pt]
        (axis cs:.1,#1) -- (axis cs:50.9,#1);}
    \pgfplotsinvokeforeach{0,...,49}{%
      \pgfplotstablegetelem{#1}{i}\of\pairedTimesTable
      \let\pairX\pgfplotsretval
      \pgfplotstablegetelem{#1}{armijo}\of\pairedTimesTable
      \let\pairA\pgfplotsretval
      \pgfplotstablegetelem{#1}{chambolle}\of\pairedTimesTable
      \let\pairB\pgfplotsretval
      \edef\drawTimePair{\noexpand\draw[pgLink,line width=.72pt]
            (axis cs:\pairX,\pairA)--(axis cs:\pairX,\pairB);}%
      \drawTimePair
    }
    \draw[pgGuide,line width=.75pt,dash pattern=on 3pt off 1.9pt]
        (axis cs:.1,1) -- (axis cs:50.9,1);
    \addplot[only marks,mark=*,mark size=1.95pt,
       mark options={solid,draw=black!88,line width=.35pt,fill=pgArmijo}]
        table[x=i,y=armijo]{\pairedTimesTable};
    \addplot[only marks,mark=square*,mark size=1.7pt,
       mark options={solid,draw=black!88,line width=.35pt,fill=pgCP}]
        table[x=i,y=chambolle]{\pairedTimesTable};
    \node[font=\footnotesize\itshape,text=pgGuide,inner sep=0pt] at (axis cs:25.5,6.65) {GNN faster};
    \node[font=\footnotesize\itshape,text=pgGuide,inner sep=0pt] at (axis cs:25.5,.152) {Mean faster};
    \node[anchor=west,font=\footnotesize,text=pgArmijo!80!black,inner sep=0pt]
        at (axis cs:2.85,.141) {$\xi_2$};
    \coordinate (pgTop) at (axis cs:50.9,10);
    \coordinate (pgBot) at (axis cs:50.9,.1);
    \coordinate (pgA) at (axis cs:50.9,2.192117);
    \coordinate (pgB) at (axis cs:50.9,.761488);
  \end{axis}
  \begin{scope}[font=\footnotesize,inner sep=0pt]
    \fill[pgPaper] ([xshift=3pt]pgTop) rectangle ([xshift=36pt]pgBot);
    \node[text=pgInk,font=\footnotesize\itshape] at ([xshift=19.5pt,yshift=-7.5pt]pgTop) {Median};
    \filldraw[fill=pgArmijo,draw=black!88,line width=.35pt]
        ([xshift=10pt]pgA) circle[radius=1.95pt];
    \node[anchor=west,text=pgArmijo!85!black] at ([xshift=15pt]pgA) {$\mathbf{2.19}$};
    \filldraw[fill=pgCP,draw=black!88,line width=.35pt]
        ([xshift=8.3pt,yshift=-1.7pt]pgB) rectangle ([xshift=11.7pt,yshift=1.7pt]pgB);
    \node[anchor=west,text=pgCP!80!black] at ([xshift=15pt]pgB) {$\mathbf{0.76}$};
  \end{scope}
\end{tikzpicture}%
\endgroup%
\vspace{1.5mm}
    \caption[Total time ratios at the common gap tolerance for $n=64$.]{%
    Total time ratios
    $\frac{t_{\mathtt{total},i}^{\textup{Mean},M}}{t_{\mathtt{total},i}^{\textup{GNN},M}}$
    for Armijo-SSN~(\tikz[baseline=-.5ex]{%
        \filldraw[fill=pgArmijo,draw=black!88,line width=.35pt]
        (0,0) circle[radius=1.95pt];})
    and Chambolle--Pock~(\tikz[baseline=-.5ex]{%
        \filldraw[fill=pgCP,draw=black!88,line width=.35pt]
        (-1.7pt,-1.7pt) rectangle (1.7pt,1.7pt);})
    at the common gap tolerance~\eqref{eq:exp_huber_stop} ($n=64$).
    Each segment corresponds to one discrete problem instance
    $\xi_i\in\mathcal{P}$.}
    \label{fig:exp_common_pairs}
\end{figure}
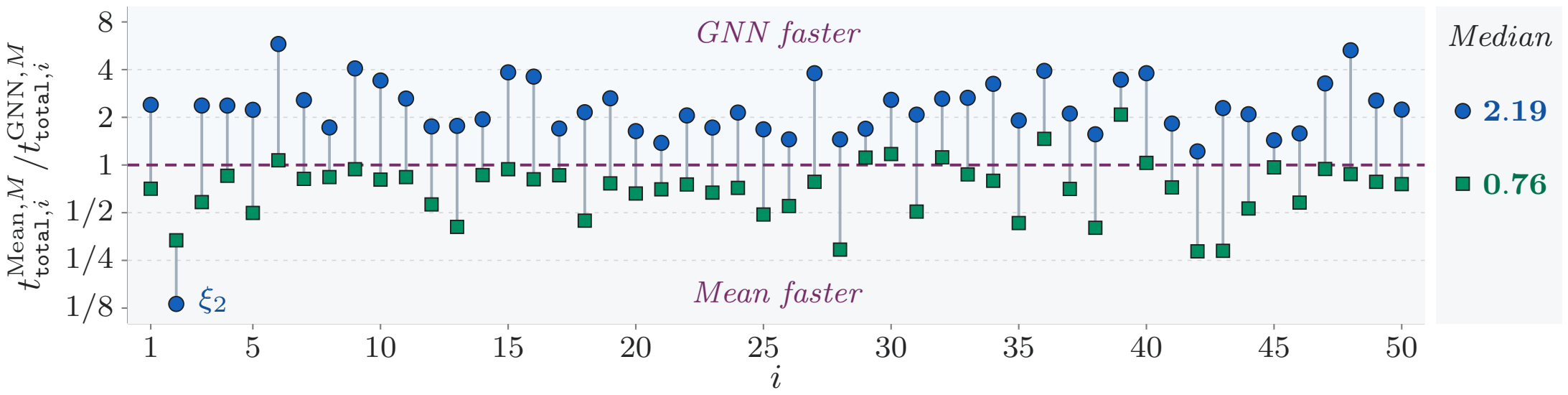

\subsubsection{A purely primal semi-smooth Newton method}
\label{sec:exp_primal_ssn}

\hspace{5mm}Finally, we investigate whether the primal prediction
$v_\theta(\xi_i)\in U_h$ provides an effective warm start for
a purely primal SSN method.
To this end, for the discrete primal energy functional~\eqref{eq:rof_primal_h},
we follow~\cite[Alg.~7.1]{BartelsKaltenbach2026b} and apply
the SSN method directly to its Fr\'echet derivative
$\mathrm{D}I_h^\varepsilon\colon U_h\to U_h^*$, which admits
a Newton derivative $\mathtt{J}_{\mathrm{D}I_h^\varepsilon}\colon
U_h\to\mathcal{L}(U_h;U_h^*)$ defined for every
$v_h,\delta v_h,w_h\in U_h$ by
\begin{align*}
    \langle\mathtt{J}_{\mathrm{D}I_h^\varepsilon}(v_h)
    \delta v_h,w_h\rangle_{U_h}
    \coloneqq
    (\mathtt{J}_{\mathrm{D}\phi_\varepsilon}(\nabla_h v_h)
    \nabla_h\delta v_h,\nabla_h w_h)_\Omega
    +\alpha(\Pi_h\delta v_h,\Pi_h w_h)_\Omega\,,
\end{align*}
where $\mathrm{D}\phi_\varepsilon\colon \mathbb{R}^2\to \mathbb{R}^2$ and its Newton derivative $\mathtt{J}_{\mathrm{D}\phi_\varepsilon}\colon \mathbb{R}^2\to \mathbb{R}^{2\times 2}$, for every $t\in\mathbb{R}^2$, are~given~via
\begin{align*}
    \mathrm{D}\phi_\varepsilon(t)
    &=\tfrac{t}{\max\{\varepsilon,|t|\}}\,,\qquad
    \mathtt{J}_{\mathrm{D}\phi_\varepsilon}(t)
    \coloneqq\begin{cases}
        \tfrac{1}{\varepsilon}\mathbbone
        &\text{if } |t|<\varepsilon\,,\\
        \tfrac{1}{|t|}\bigl(\mathbbone-\tfrac{t\otimes t}{|t|^2}\bigr)
        &\text{if } |t|\geq\varepsilon\,.
    \end{cases}
\end{align*}
In doing so, we employ as initial iterate $v_h^0=\bar g_h$ (\emph{Mean}) or
$v_h^0=v_\theta(\xi_i)$ (\emph{GNN}, primal~readout~only),
omitting the preliminary GF  in~\cite[Sec.~4]{BartelsKaltenbach2026a}.
Solely to evaluate the discrete primal-dual~gap~in~\eqref{eq:exp_huber_stop}, we
reconstruct 
$y_h\coloneqq \smash{P_h^{\smash{(K)}}}(\widetilde{y}_h)\in K_h(0)$, where $\widetilde{y}_h\in Z_{h,0}$
is defined by~\eqref{eq:exp_flux_reconstruction}~with~$p_h=\mathrm{D}\phi_\varepsilon(\nabla_h v_h^k)$. 
We allow at most $300$ full SSN steps, terminating the SSN iteration
if the direct solver fails, the update direction is nonfinite,
or the relative Euclidean residual of the linear system
exceeds $10^{-7}$.

With either initialization, the method converges only for
$\xi_2$ (\textit{cf}.\ Table~\ref{tab:exp_common_gap}), where a single SSN
step suffices since
$\max\{|\nabla_h v_h^0|,|\nabla_h u_h^\varepsilon|\}<\varepsilon$
on every triangle.
In each of the remaining $98$ runs, the relative linear residual
exceeds $10^{-7}$ after three to six accepted SSN steps and
the last accepted iterate satisfies
$I_h^\varepsilon(v_h^k)>3\cdot10^4\,\ell_{\textup{mean}}(\xi_i)$.
Since, due to weak duality, $D_h^\varepsilon(y_h)\leq
I_h^\varepsilon(\bar g_h)=\ell_{\textup{mean}}(\xi_i)$ for all
$y_h\in K_h(0)$, no admissible discrete flux can satisfy
\eqref{eq:exp_huber_stop} at these iterates.
Repeating all $100$ runs with the relaxed linear tolerance
$10^{-4}$ again yields convergence only for $\xi_2$.

Although the observed failures alone do not imply singularity,
the primal SSN system can be inconsistent.
Indeed, let $r_h\in U_h$ be as in the proof of
Proposition~\ref{prop:gap-no-newton} and choose $c>0$~such~that $\varepsilon<\sqrt{2}c<\varepsilon+\gamma_1$.
Testing the primal SSN system at $c r_h$ with $r_h$ yields~the~\mbox{contradiction}~${0=-\sqrt{2}|T_-|}$, whereas the primal-dual
Newton derivative \eqref{eq:crrt-J} at $(c r_h,0)$ is invertible
by~\eqref{eq:crrt-B} and~\eqref{eq:crrt-ND}.

\section{Conclusion}
\label{sec:conclusion}

\hspace{5mm}In this paper, we have shown how to learn
primal-dual warm starts for the discrete TV-mini\-mization
problem without reference solutions.
To this end, we train the edge-based graph neural network by minimizing
the empirical mean of the normalized primal-dual~gaps.~By~Theorem~\ref{thm:discrete_primal-dual_gap_identity},
the pointwise loss equals the sum of the primal and dual
energy errors and, thus, bounds each of them from above.
This \emph{constant-free error identity} provides a computable
\emph{a posteriori} error certificate for each prediction,
even for previously unseen discrete problem instances.
For the Huber-regularized \hspace{-0.1mm}problem, \hspace{-0.1mm}the \hspace{-0.1mm}unregularized \hspace{-0.1mm}primal-dual \hspace{-0.1mm}gap 
\hspace{-0.1mm}and \hspace{-0.1mm}the \hspace{-0.1mm}Huber \hspace{-0.1mm}parameter \hspace{-0.1mm}control \hspace{-0.1mm}the \hspace{-0.1mm}initial\linebreak SSN \hspace{-0.1mm}residual
\hspace{-0.1mm}with \hspace{-0.1mm}a \hspace{-0.1mm}mesh-independent \hspace{-0.1mm}constant \hspace{-0.1mm}for \hspace{-0.1mm}fixed \hspace{-0.1mm}proximity~\hspace{-0.1mm}\mbox{parameters}~\hspace{-0.1mm}(\textit{cf}.~\hspace{-0.1mm}\mbox{Proposition}~\hspace{-0.1mm}\ref{prop:ssn_residual_gap}).
The two-triangle counterexample in
Proposition~\ref{prop:gap-no-newton} shows, however, that the
first unstabilized SSN system can be inconsistent even for
arbitrarily small primal-dual gaps and SSN residuals.

In our numerical experiments
(\textit{cf}.\ Subsection~\ref{sec:exp_solver_performance}), the learned
primal-dual warm starts accelerate the Armijo-SSN method
primarily by shortening its globalization phase, whereas they
increase the median iteration count of the Chambolle--Pock
method at all three tested resolutions.~Thus, the computational
benefit of a learned warm start seems to depend~on~the~iterative~solver. 

\section*{Code availability}

\hspace{5mm}The \textsf{Python} implementation, trained network parameters,
and data for reproducing the experiments in
Section~\ref{sec:numerical-experiments} are archived on
\textsf{Zenodo}~\cite{KaltenbachSchreiber2026}
(version~v1.0.0, \mbox{DOI:~\href{https://doi.org/10.5281/zenodo.25484046}{10.5281/zenodo.25484046}}).
The repository is available at
\mbox{\href{https://github.com/alexkaltenbach/neural-warm-starts-tv}{https://github.com/alexkaltenbach/neural-warm-starts-tv}}.

    {\setlength{\bibsep}{0pt plus 0.0ex}\small

		\bibliographystyle{aomplain}
		\bibliography{references} 
		
	}

\section{Regularity of the Newton derivative}
\label{app:newton_regularity}\vspace{-1mm}

\hspace{5mm}In this appendix, we characterize the kernel of the Newton
derivative~\eqref{eq:crrt-J} (in the sense of
\cite[Def.~2.1]{ChenNashedQi2000}) of the SSN residual
\eqref{eq:prox_newton_residual} for arbitrary $d\in\mathbb{N}$
and fixed $\alpha,\varepsilon,\gamma_1,\gamma_2>0$.

The Newton derivative $ \mathtt{J}_{\smash{\operatorname{prox}_{\gamma_1\phi_\varepsilon}}}\colon\mathbb{R}^d \to \mathbb{R}^{d\times d}$ of the proximity
operator $\operatorname{prox}_{\gamma_1\phi_\varepsilon}\colon \mathbb{R}^d\to \mathbb{R}^d$, for every $t\in\mathbb{R}^d$, is given via
\begin{align}\label{eq:crrt-B}
    \mathtt{J}_{\operatorname{prox}_{\gamma_1\phi_\varepsilon}}(t)
    \in
    \begin{cases}
        \bigl\{\tfrac{\varepsilon}{\gamma_1+\varepsilon}\mathbbone\bigr\}
            & \text{ if }|t|<\gamma_1+\varepsilon\,,\\
        \tfrac{\varepsilon}{\gamma_1+\varepsilon}\mathbbone
        +\bigl[0,\tfrac{\gamma_1}{\gamma_1+\varepsilon}\bigr]\,
         \tfrac{t\otimes t}{|t|^2}
            & \text{ if } |t|=\gamma_1+\varepsilon\,,\\
        \bigl\{\mathbbone-\tfrac{\gamma_1}{|t|}
        \bigl(\mathbbone-\tfrac{t\otimes t}{|t|^2}\bigr)\bigr\}
            & \text{ if } |t|>\gamma_1+\varepsilon\,,
    \end{cases}
\end{align}
where, in the case 
$|t|=\gamma_1+\varepsilon$,
we fix an arbitrary convex combination of the~two~limiting~Jacobians.

Due to \eqref{eq:crrt-B}, the fixed points of the Newton derivative $\mathtt{J}_{\operatorname{prox}_{\gamma_1\phi_\varepsilon}}(t)\in \mathbb{R}^{d\times d}$ for some $t\in \mathbb{R}^d$
form the space $\{0\}$ if $|t|<\gamma_1+\varepsilon$ and
$\operatorname{span}\{t\}$ if $|t|>\gamma_1+\varepsilon$.
The following proposition relates this property to
the invertibility of the Newton derivative~\eqref{eq:crrt-J}.

\begin{proposition}[Regularity criterion for the Newton derivative]
\label{prop:crrt-J-regularity}
    Let $(v_h,y_h)\in U_h\times Z_{h,0}$ and set
$a_h\coloneqq\nabla_h v_h+\gamma_1\Pi_h y_h
\in(\mathcal{L}^0(\mathcal{T}_h))^d$. For any element-wise
    choice in~\eqref{eq:crrt-B}, the kernel of
    $\mathtt{J}_{\mathtt{F}_h^\varepsilon}(v_h,y_h)$ consists of all pairs
    $(w_h,0)$ with $w_h\in U_h$ satisfying
    \begin{align}\label{eq:crrt-ND}
        \Pi_h w_h=0
        \qquad\text{and}\qquad
        \mathtt{J}_{\operatorname{prox}_{\gamma_1\phi_\varepsilon}}(a_h)
        \nabla_h w_h=\nabla_h w_h\,.
    \end{align}
    In particular, $\mathtt{J}_{\mathtt{F}_h^\varepsilon}(v_h,y_h)$ is
    invertible if and only if $w_h=0$ is the only solution
    of~\eqref{eq:crrt-ND}.
\end{proposition}

\begin{proof}

    To begin with, let $(w_h,r_h)\in \ker\mathtt{J}_{\mathtt{F}_h^\varepsilon}(v_h,y_h)$ be fixed, but arbitrary.
    Due to \eqref{eq:crrt-B}, for every $T\in \mathcal{T}_h$, 
    $\mathtt{J}_{\operatorname{prox}_{\gamma_1\phi_\varepsilon}}(a_h)|_T\in \mathbb{R}^{d\times d}$ is symmetric with eigenvalues in $[\frac{\varepsilon}{\gamma_1+\varepsilon},1]$~and,~thus,~invertible.
    Moreover, using~\eqref{eq:crrt-J} and multiplying the first component by $[\mathtt{J}_{\operatorname{prox}_{\gamma_1\phi_\varepsilon}}(a_h)]^{-1}\in (\mathcal{L}^0(\mathcal{T}_h))^{d\times d}$, we can rewrite
$\mathtt{J}_{\mathtt{F}_h^\varepsilon}(v_h,y_h)(w_h,r_h)=0$ in $(\mathcal{L}^0(\mathcal{T}_h))^d\times \mathcal{L}^0(\mathcal{T}_h)$ as
\begin{subequations}
\begin{alignat}{2}\label{prop:crrt-J-regularity.1}
    \gamma_1\Pi_h r_h
    &=\bigl([\mathtt{J}_{\operatorname{prox}_{\gamma_1\phi_\varepsilon}}
        (a_h)]^{-1}-\mathbbone\bigr)\nabla_h w_h&&\quad\text{ a.e.\ in }\Omega\,,\\\label{prop:crrt-J-regularity.2}
    \operatorname{div}r_h&=\alpha\Pi_h w_h&&\quad\text{ a.e.\ in }\Omega\,.
\end{alignat}
\end{subequations}
Since $[\mathtt{J}_{\operatorname{prox}_{\gamma_1\phi_\varepsilon}}(a_h)]^{-1}
-\mathbbone\succeq0$ a.e.~in~$\Omega$ by \eqref{eq:crrt-B}, 
identity \eqref{prop:crrt-J-regularity.1} yields
$\nabla_h w_h\cdot\Pi_h r_h\geq0$ a.e.\ in  $\Omega$. Therefore, using the discrete
integration-by-parts formula~\eqref{eq:discrete_integration_by_parts}
and identity~\eqref{prop:crrt-J-regularity.2},~we~obtain
\begin{align*}
    0\leq(\nabla_h w_h,\Pi_h r_h)_\Omega
    =-(\Pi_h w_h,\operatorname{div}r_h)_\Omega
    =-\alpha\|\Pi_h w_h\|_\Omega^2\leq0\,,
\end{align*}
\textit{i.e.}, we have that $\Pi_h w_h=0$ a.e.\ in  $\Omega$ and $\nabla_h w_h\cdot\Pi_h r_h=0$ a.e.\ in  $\Omega$. The latter, together with $[\mathtt{J}_{\operatorname{prox}_{\gamma_1\phi_\varepsilon}}(a_h)]^{-1}
-\mathbbone\succeq0$ a.e.\ in  $\Omega$ in \eqref{prop:crrt-J-regularity.1}, in turn, yields $\Pi_h r_h=0$ a.e.\ in $\Omega$ and, thus, $r_h=0$ a.e.\ in $\Omega$ due to $\operatorname{div}r_h=\alpha\Pi_h w_h=0$ a.e.\ in $\Omega$, as well as the gradient condition in~\eqref{eq:crrt-ND}. 
Conversely, for every $w_h\in U_h$
satisfying~\eqref{eq:crrt-ND}, both rows of~\eqref{eq:crrt-J}
vanish in the direction $(w_h,0)$.\enlargethispage{2.5mm}

    Finally, counting element-edge incidences yields
$(d+1)\,\#\mathcal{T}_h
=2\,\#\mathcal{E}_h^{\textup{int}}
+\#(\mathcal{E}_h\setminus\mathcal{E}_h^{\textup{int}})
=\#\mathcal{E}_h+\#\mathcal{E}_h^{\textup{int}}$.
Consequently, we have that $\dim(U_h\times Z_{h,0})=(d+1)\,\#\mathcal{T}_h
=\dim\big((\mathcal{L}^0(\mathcal{T}_h))^d
\times\mathcal{L}^0(\mathcal{T}_h)\big)$, so that the Newton derivative
in~\eqref{eq:crrt-J} is invertible if and only if it is injective.
\end{proof}

\begin{remark}[Constant primal starts]\label{rem:crrt-constant-starts}
    Let $(v_h,y_h)\in U_h\times K_h(0)$ with $v_h$ constant and  set $a_h\coloneqq\nabla_h v_h+\gamma_1\Pi_h y_h
\in(\mathcal{L}^0(\mathcal{T}_h))^d$.
    Since $|a_h|\leq\gamma_1
    <\gamma_1+\varepsilon$ a.e.\ in $\Omega$, from~\eqref{eq:crrt-B},  it follows 
    that $\mathtt{J}_{\operatorname{prox}_{\gamma_1\phi_\varepsilon}}
        (a_h)=\tfrac{\varepsilon}{\gamma_1+\varepsilon}\mathbbone$ a.e.\ in $\Omega$.
    Therefore, for a fixed mesh and fixed parameters, all such starts,
    including \emph{Mean} and \emph{Dual only}, yield the same
    initial Newton derivative, which is invertible (since~\eqref{eq:crrt-ND} implies
    $\nabla_h w_h=0$ a.e.\ in $\Omega$ and, thus, $w_h=\Pi_h w_h=0$ a.e.\ in $\Omega$).
\end{remark}

\end{document}